\documentclass[10pt,twocolumn,letterpaper]{article}

\usepackage[pagenumbers]{cvpr} %

\usepackage{colortbl}
\usepackage{multicol}
\usepackage{float}
\usepackage{siunitx}
\usepackage{pgfplots,pgfplotstable}
\usepgfplotslibrary{colormaps}
\pgfplotsset{compat=1.18}
\usepackage{styles}         %
\usepackage{styles_tables}  %

\makeatletter
\@ifpackageloaded{lineno}{%
  \@ifpackagelater{lineno}{2026/02/11}{%
    \@ifpackagelater{lineno}{2026/03/08}{}{%
      \IfFormatAtLeastTF{2025-06-01}{%
        \RemoveFromHook{build/column/before}[lineno]
        \AddToHook{build/column/after}[lineno]{%
          \setbox\@outputbox\vbox to\ht\@outputbox{%
            \boxmaxdepth\@maxdepth
            \protected@write\@auxout{}{%
              \string\def\string\@LN@column{\if@firstcolumn1\else2\fi}%
            }%
            \unvbox\@outputbox
          }%
        }%
      }{}%
    }%
  }{}%
}{}%
\makeatother
\newcommand{\NSITESRAW}{3777}          %
\newcommand{\NSITES}{\num{\NSITESRAW}\xspace}
\newcommand{\NSITESDISTRAW}{1811}      %
\newcommand{\NSITESDIST}{\num{\NSITESDISTRAW}\xspace}

\newcommand{\NSITESSCOREDRAW}{3761}    %
\newcommand{\NSITESSCORED}{\num{\NSITESSCOREDRAW}\xspace}

\newcommand{\NSITESLONGRAW}{3547}      %
\newcommand{\NSITESLONG}{\num{\NSITESLONGRAW}\xspace}
\newcommand{\KNNBANKMIN}{1.01\xspace}  %
\newcommand{\KNNBANKMAX}{1.08\xspace}  %
\newcommand{\NSITESFOLDZEROTRAINRAW}{3053}  \newcommand{\NSITESFOLDZEROTRAIN}{\num{\NSITESFOLDZEROTRAINRAW}\xspace} %
\newcommand{\NSITESSTOPPEDRAW}{38}          \newcommand{\NSITESSTOPPED}{\num{\NSITESSTOPPEDRAW}\xspace}   %
\newcommand{\NSITESDISFORVALRAW}{372}       \newcommand{\NSITESDISFORVAL}{\num{\NSITESDISFORVALRAW}\xspace} %
\newcommand{\NSITESDISFORVALLEAKRAW}{181}   \newcommand{\NSITESDISFORVALLEAK}{\num{\NSITESDISFORVALLEAKRAW}\xspace} %
\newcommand{\PCTSITESDIST}{\fpeval{round(100*\NSITESDISTRAW/\NSITESRAW,0)}\%\xspace}               %
\newcommand{\NSITESTWOYEARRAW}{3533}        \newcommand{\NSITESTWOYEAR}{\num{\NSITESTWOYEARRAW}\xspace}
\newcommand{\NDISTRAW}{2409}           %
\newcommand{\NDIST}{\num{\NDISTRAW}\xspace}
\newcommand{\NDISTSCOREDRAW}{2380}     %
\newcommand{\NDISTSCORED}{\num{\NDISTSCOREDRAW}\xspace}
\newcommand{\NDISTSTOPPEDRAW}{12}         %
\newcommand{\NDISTSTOPPED}{\num{\NDISTSTOPPEDRAW}\xspace}
\newcommand{\NDISTLONGRAW}{2020}       %
\newcommand{\NDISTLONG}{\num{\NDISTLONGRAW}\xspace}
\newcommand{\NDISTLONGWINDRAW}{268}     \newcommand{\NDISTLONGSALVAGERAW}{450}
\newcommand{\NDISTLONGEXCL}{\num{\fpeval{\NDISTSCOREDRAW-\NDISTLONGRAW}}\xspace}                     %
\newcommand{\NDISTLONGEXCLWIND}{\num{\fpeval{\NDISTSCOREDWINDRAW-\NDISTLONGWINDRAW}}\xspace}          %
\newcommand{\NDISTLONGEXCLSALVAGE}{\num{\fpeval{\NDISTSCOREDSALVAGERAW-\NDISTLONGSALVAGERAW}}\xspace} %
\newcommand{\PCTLONGEXCLWINDSALVAGE}{\fpeval{round(100*(\NDISTSCOREDWINDRAW-\NDISTLONGWINDRAW+\NDISTSCOREDSALVAGERAW-\NDISTLONGSALVAGERAW)/(\NDISTSCOREDRAW-\NDISTLONGRAW),1)}\%\xspace} %
\newcommand{\PCTSCOREDWIND}{\fpeval{round(100*\NDISTSCOREDWINDRAW/\NDISTSCOREDRAW,1)}\%\xspace}         %
\newcommand{\PCTLONGWIND}{\fpeval{round(100*\NDISTLONGWINDRAW/\NDISTLONGRAW,1)}\%\xspace}                %
\newcommand{\PCTSCOREDSALVAGE}{\fpeval{round(100*\NDISTSCOREDSALVAGERAW/\NDISTSCOREDRAW,1)}\%\xspace}   %
\newcommand{\PCTLONGSALVAGE}{\fpeval{round(100*\NDISTLONGSALVAGERAW/\NDISTLONGRAW,1)}\%\xspace}          %
\newcommand{\NDISTSCOREDPOINT}{\num{\fpeval{\NDISTSCOREDRAW-\NDISTSCOREDBIOTICRAW}}\xspace}
\newcommand{\NDISTDISFORVALWILDFIRERAW}{10} \newcommand{\NDISTDISFORVALWILDFIRE}{\num{\NDISTDISFORVALWILDFIRERAW}\xspace}
\newcommand{\NDISTCLEARCUTRAW}{573}  
\newcommand{\NDISTTHINNINGRAW}{231}  \newcommand{\NDISTTHINNING}{\num{\NDISTTHINNINGRAW}\xspace}
\newcommand{\NDISTSALVAGERAW}{595}   
\newcommand{\NDISTWILDFIRERAW}{300}  \newcommand{\NDISTWILDFIRE}{\num{\NDISTWILDFIRERAW}\xspace}
\newcommand{\NDISTWINDRAW}{427}      
\newcommand{\NDISTBIOTICRAW}{283}    \newcommand{\NDISTBIOTIC}{\num{\NDISTBIOTICRAW}\xspace}   %

\newcommand{\NDISTSCOREDSALVAGERAW}{589}   
  
\newcommand{\NDISTSCOREDWINDRAW}{425}      
\newcommand{\NDISTSCOREDBIOTICRAW}{281}    
\newcommand{\NSITESEFDACAMPAIGNRAW}{2615}  %
\newcommand{\NSITESEFDACAMPAIGN}{\num{\NSITESEFDACAMPAIGNRAW}\xspace}

\newcommand{\NCLASSES}{six\xspace}

\newcommand{\YEARFIRSTRAW}{2015}       \newcommand{\YEARFIRST}{\YEARFIRSTRAW\xspace}
\newcommand{\YEARLASTRAW}{2024}        \newcommand{\YEARLAST}{\YEARLASTRAW\xspace}
     
\newcommand{\NOBSSTWORAW}{1508929}     \newcommand{\NOBSSTWO}{\num{\NOBSSTWORAW}\xspace}
\newcommand{\NOBSSONERAW}{4963073}

\newcommand{\NOBSSTWOLABRAW}{1490845}  
\newcommand{\NOBSSONELABRAW}{4903699}  

\newcommand{\NOBSSTWOMIO}{\num[round-mode=places,round-precision=1]{\fpeval{\NOBSSTWORAW/1000000}}\xspace}
\newcommand{\NOBSSONEMIO}{\num[round-mode=places,round-precision=1]{\fpeval{\NOBSSONERAW/1000000}}\xspace}
\newcommand{\NOBSLABMIO}{\num[round-mode=places,round-precision=1]{\fpeval{(\NOBSSTWOLABRAW+\NOBSSONELABRAW)/1000000}}\xspace}
\newcommand{\NOBSLABPCT}{\fpeval{round(100*(\NOBSSTWOLABRAW+\NOBSSONELABRAW)/(\NOBSSTWORAW+\NOBSSONERAW),1)}\%\xspace}
\newcommand{\NOBSPERDIST}{\num{\fpeval{round((\NOBSSTWORAW+\NOBSSONERAW)/\NDISTRAW,-2)}}\xspace}
\newcommand{\NACQSTWORAW}{3643452}     \newcommand{\NACQSTWO}{\num{\NACQSTWORAW}\xspace}
\newcommand{\NACQSTWOMIO}{\num[round-mode=places,round-precision=1]{\fpeval{\NACQSTWORAW/1000000}}\xspace}
\newcommand{\NDUPLOCRAW}{45}           \newcommand{\NDUPLOC}{\num{\NDUPLOCRAW}\xspace}
\newcommand{\NDUPCONFLICTRAW}{32}      \newcommand{\NDUPCONFLICT}{\num{\NDUPCONFLICTRAW}\xspace}
\newcommand{\NDISTCHANGEDRAW}{760}     \newcommand{\NDISTCHANGED}{\num{\NDISTCHANGEDRAW}\xspace}
\newcommand{\NDISTCHANGEDPCT}{\fpeval{round(100*\NDISTCHANGEDRAW/\NDISTRAW,0)}\%\xspace}
\newcommand{\NDISTEARLIERRAW}{600}     \newcommand{\NDISTEARLIER}{\num{\NDISTEARLIERRAW}\xspace}
\newcommand{\NDAYSEARLIERMEDRAW}{25}   \newcommand{\NDAYSEARLIERMED}{\NDAYSEARLIERMEDRAW\xspace}   %
\newcommand{\NDISTLATERRAW}{60}        \newcommand{\NDISTLATER}{\num{\NDISTLATERRAW}\xspace}
\newcommand{\NDISTRECODEDRAW}{100}     \newcommand{\NDISTRECODED}{\num{\NDISTRECODEDRAW}\xspace}
\newcommand{\NDISTADDEDRAW}{58}        \newcommand{\NDISTADDED}{\num{\NDISTADDEDRAW}\xspace}
\newcommand{\NSITESEXTDISFORRAW}{116}       \newcommand{\NSITESEXTDISFOR}{\num{\NSITESEXTDISFORRAW}\xspace}
\newcommand{\NSITESSHORTERDISFORRAW}{1337}  \newcommand{\NSITESSHORTERDISFOR}{\num{\NSITESSHORTERDISFORRAW}\xspace}
\newcommand{\NSITESARCHIVEHISTRAW}{65}      \newcommand{\NSITESARCHIVEHIST}{\num{\NSITESARCHIVEHISTRAW}\xspace}
\newcommand{\NSITESSHORTHISTRAW}{36}        \newcommand{\NSITESSHORTHIST}{\num{\NSITESSHORTHISTRAW}\xspace}
\newcommand{\NDAYSSHORTHISTMEDRAW}{55}      \newcommand{\NDAYSSHORTHISTMED}{\NDAYSSHORTHISTMEDRAW\xspace}
\newcommand{\NSITESSHORTHISTREANNOTRAW}{20} \newcommand{\NSITESSHORTHISTREANNOT}{\num{\NSITESSHORTHISTREANNOTRAW}\xspace}
\newcommand{\NSITESSHORTAFTERRAW}{4}        \newcommand{\NSITESSHORTAFTER}{\num{\NSITESSHORTAFTERRAW}\xspace}
\newcommand{\NSITESCOVEREDMINRAW}{3523}  
\newcommand{\PCTSITESCOVERED}{\fpeval{trunc(100*\NSITESCOVEREDMINRAW/\NSITESRAW,0)}\%\xspace}
\newcommand{\NDISTPEAKYEARSRAW}{1981}    
\newcommand{\PCTDISTPEAKYEARS}{\fpeval{round(100*\NDISTPEAKYEARSRAW/\NDISTRAW,0)}\%\xspace}
\newcommand{\NSITESDISFORRAW}{3822}    \newcommand{\NSITESDISFOR}{\num{\NSITESDISFORRAW}\xspace}
\newcommand{\NDISTDISFORRAW}{2495}     \newcommand{\NDISTDISFOR}{\num{\NDISTDISFORRAW}\xspace}   %
\newcommand{\NCODESDISTDISFORRAW}{15}  \newcommand{\NCODESDISTDISFOR}{\NCODESDISTDISFORRAW\xspace} %
\newcommand{\NACQSTWODISFORRAW}{3218190}
\newcommand{\NACQSTWODISFORMIO}{\num[round-mode=places,round-precision=1]{\fpeval{\NACQSTWODISFORRAW/1000000}}\xspace}

\newcommand{\contactmark}{{\fontfamily{mvs}\fontencoding{U}\fontseries{m}\fontshape{n}\selectfont\char66}}

\usepackage[skip=5pt]{caption} %
\definecolor{cvprblue}{rgb}{0.21,0.49,0.74}
\usepackage[pagebackref,breaklinks,colorlinks,allcolors=cvprblue]{hyperref}

\title{
\brandicon\,\brandletter{\BENCHMARK}: \brandletter{O}nline \brandletter{D}etection and \brandletter{A}ttribution of Forest \brandletter{Di}sturbances
}

\author{
\textsuperscript{$\ast$}Yohann Perron\textsuperscript{1,2} \quad 
\textsuperscript{$\ast$}\textsuperscript{\contactmark}Damien Robert\textsuperscript{1} \quad 
Jonas Viehweger\textsuperscript{3,4} \\ 
Manuela Hirschmugl\textsuperscript{3,4} \quad 
Loic Landrieu\textsuperscript{2} \quad 
Jan Dirk Wegner\textsuperscript{1}
\\
\textsuperscript{1}University of Zurich \quad 
\textsuperscript{2}Ecole Nationale des Ponts et Chaussées \\
\textsuperscript{3}Karl-Franzens-Universität Graz \quad 
\textsuperscript{4}Joanneum Research
}

\begin{document}
\twocolumn[{%
\renewcommand\twocolumn[1][]{#1}%
\maketitle
\noindent
\captionsetup{type=figure}%
\begin{minipage}[b]{3.95in}
    \includegraphics[width=\linewidth]{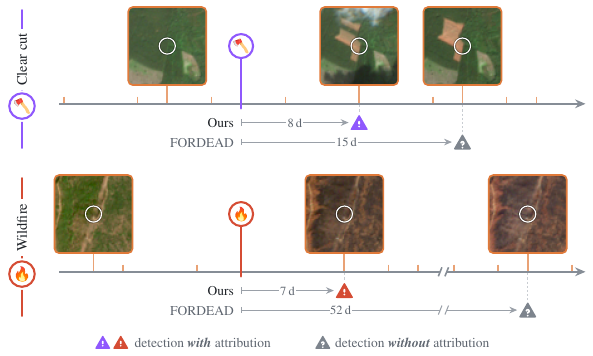}%
    \subcaption{Online forest disturbance detection and attribution.}\label{fig:teaser-a}
\end{minipage}\hfill
\begin{minipage}[b]{2.75in}
    \begin{tikzpicture}[x=1in, y=-1in]
\definecolor{c1F2328}{HTML}{1F2328}
\definecolor{c3A82BE}{HTML}{3A82BE}
\definecolor{c4A93D0}{HTML}{4A93D0}
\definecolor{c5F5E59}{HTML}{5F5E59}
\definecolor{c5F6670}{HTML}{5F6670}
\definecolor{c868D96}{HTML}{868D96}
\definecolor{c8C8B85}{HTML}{8C8B85}
\definecolor{cA7ADB4}{HTML}{A7ADB4}
\definecolor{cB9BCC1}{HTML}{B9BCC1}
\definecolor{cFFFFFF}{HTML}{FFFFFF}
\path[use as bounding box] (0,0) rectangle (2.75,2.367);
\path[draw=cB9BCC1, line width=0.5pt] (0.270,0.060) -- (0.270,0.926) -- (2.190,0.926);
\path[draw=cB9BCC1, line width=0.5pt] (0.270,0.926) -- (0.240,0.926);
\node[anchor=east, inner sep=0, text=c868D96, font=\fontsize{6}{7.2}\selectfont] at (0.220,0.926) {60};
\path[draw=cB9BCC1, line width=0.5pt] (0.270,0.503) -- (0.240,0.503);
\node[anchor=east, inner sep=0, text=c868D96, font=\fontsize{6}{7.2}\selectfont] at (0.220,0.503) {70};
\path[draw=cB9BCC1, line width=0.5pt] (0.270,0.080) -- (0.240,0.080);
\node[anchor=east, inner sep=0, text=c868D96, font=\fontsize{6}{7.2}\selectfont] at (0.220,0.080) {80};
\node[rotate=90, inner sep=0, text=c1F2328, font=\fontsize{6.5}{7.8}\selectfont] at (0.045,0.503) {Detection F1};
\path[draw=cB9BCC1, line width=0.5pt] (0.270,0.926) -- (0.270,0.956);
\node[anchor=center, inner sep=0, text=c868D96, font=\fontsize{6}{7.2}\selectfont] at (0.270,1.011) {0};
\path[draw=cB9BCC1, line width=0.5pt] (0.533,0.926) -- (0.533,0.956);
\node[anchor=center, inner sep=0, text=c868D96, font=\fontsize{6}{7.2}\selectfont] at (0.533,1.011) {1 wk};
\path[draw=cB9BCC1, line width=0.5pt] (0.814,0.926) -- (0.814,0.956);
\node[anchor=center, inner sep=0, text=c868D96, font=\fontsize{6}{7.2}\selectfont] at (0.814,1.011) {1 mo};
\path[draw=cB9BCC1, line width=0.5pt] (1.213,0.926) -- (1.213,0.956);
\node[anchor=center, inner sep=0, text=c868D96, font=\fontsize{6}{7.2}\selectfont] at (1.213,1.011) {3 mo};
\path[draw=cB9BCC1, line width=0.5pt] (1.604,0.926) -- (1.604,0.956);
\node[anchor=center, inner sep=0, text=c868D96, font=\fontsize{6}{7.2}\selectfont] at (1.604,1.011) {6 mo};
\path[draw=cB9BCC1, line width=0.5pt] (2.170,0.926) -- (2.170,0.956);
\node[anchor=center, inner sep=0, text=c868D96, font=\fontsize{6}{7.2}\selectfont] at (2.170,1.011) {1 yr};
\path[draw=cB9BCC1, line width=0.5pt] (0.270,1.236) -- (0.270,2.102) -- (2.190,2.102);
\path[draw=cB9BCC1, line width=0.5pt] (0.270,1.996) -- (0.240,1.996);
\node[anchor=east, inner sep=0, text=c868D96, font=\fontsize{6}{7.2}\selectfont] at (0.220,1.996) {20};
\path[draw=cB9BCC1, line width=0.5pt] (0.270,1.784) -- (0.240,1.784);
\node[anchor=east, inner sep=0, text=c868D96, font=\fontsize{6}{7.2}\selectfont] at (0.220,1.784) {40};
\path[draw=cB9BCC1, line width=0.5pt] (0.270,1.573) -- (0.240,1.573);
\node[anchor=east, inner sep=0, text=c868D96, font=\fontsize{6}{7.2}\selectfont] at (0.220,1.573) {60};
\path[draw=cB9BCC1, line width=0.5pt] (0.270,1.361) -- (0.240,1.361);
\node[anchor=east, inner sep=0, text=c868D96, font=\fontsize{6}{7.2}\selectfont] at (0.220,1.361) {80};
\node[rotate=90, inner sep=0, text=c1F2328, font=\fontsize{6.5}{7.8}\selectfont] at (0.045,1.679) {Attribution mF1};
\path[draw=cB9BCC1, line width=0.5pt] (0.270,2.102) -- (0.270,2.132);
\node[anchor=center, inner sep=0, text=c868D96, font=\fontsize{6}{7.2}\selectfont] at (0.270,2.187) {0};
\path[draw=cB9BCC1, line width=0.5pt] (0.533,2.102) -- (0.533,2.132);
\node[anchor=center, inner sep=0, text=c868D96, font=\fontsize{6}{7.2}\selectfont] at (0.533,2.187) {1 wk};
\path[draw=cB9BCC1, line width=0.5pt] (0.814,2.102) -- (0.814,2.132);
\node[anchor=center, inner sep=0, text=c868D96, font=\fontsize{6}{7.2}\selectfont] at (0.814,2.187) {1 mo};
\path[draw=cB9BCC1, line width=0.5pt] (1.213,2.102) -- (1.213,2.132);
\node[anchor=center, inner sep=0, text=c868D96, font=\fontsize{6}{7.2}\selectfont] at (1.213,2.187) {3 mo};
\path[draw=cB9BCC1, line width=0.5pt] (1.604,2.102) -- (1.604,2.132);
\node[anchor=center, inner sep=0, text=c868D96, font=\fontsize{6}{7.2}\selectfont] at (1.604,2.187) {6 mo};
\path[draw=cB9BCC1, line width=0.5pt] (2.170,2.102) -- (2.170,2.132);
\node[anchor=center, inner sep=0, text=c868D96, font=\fontsize{6}{7.2}\selectfont] at (2.170,2.187) {1 yr};
\node[anchor=center, inner sep=0, text=c1F2328, font=\fontsize{6.5}{7.8}\selectfont] at (1.220,2.322) {Days from disturbance to detection};
\path[draw=cA7ADB4, line width=0.45pt] (0.628,0.474) -- (0.628,0.518);
\path[draw=cA7ADB4, line width=0.45pt] (0.973,0.474) -- (0.973,0.518);
\path[draw=cA7ADB4, line width=0.45pt] (0.628,0.496) -- (0.973,0.496);
\node[anchor=west, inner sep=0, text=c5F6670, font=\fontsize{6}{7.2}\selectfont] at (1.008,0.496) {\itshape 3.8$\times$ faster};
\path[draw=cA7ADB4, line width=0.45pt] (1.677,0.321) -- (1.721,0.321);
\path[draw=cA7ADB4, line width=0.45pt] (1.677,0.672) -- (1.721,0.672);
\path[draw=cA7ADB4, line width=0.45pt] (1.699,0.321) -- (1.699,0.672);
\node[anchor=west, inner sep=0, text=c5F6670, font=\fontsize{6}{7.2}\selectfont] at (1.734,0.496) {\itshape +8.3 F1};
\path[draw=c4A93D0, line width=0.8pt] (0.270,0.321) -- (1.579,0.321);
\path[fill=c4A93D0, rounded corners=1.2pt] (0.270,0.283) rectangle (1.102,0.358);
\path[draw=cFFFFFF, line width=0.9pt] (0.628,0.291) -- (0.628,0.350);
\node[anchor=center, inner sep=0, text=c3A82BE, font=\fontsize{5.5}{6.6}\selectfont] at (0.628,0.238) {13\,d};
\node[anchor=west, inner sep=0, text=c3A82BE, font=\fontsize{7}{8.4}\selectfont] at (2.240,0.321) {Ours};
\path[draw=c8C8B85, line width=0.8pt] (0.551,0.672) -- (1.639,0.672);
\path[fill=c8C8B85, rounded corners=1.2pt] (0.655,0.634) rectangle (1.264,0.709);
\path[draw=cFFFFFF, line width=0.9pt] (0.973,0.642) -- (0.973,0.701);
\node[anchor=center, inner sep=0, text=c5F5E59, font=\fontsize{5.5}{6.6}\selectfont] at (0.973,0.754) {50\,d};
\node[anchor=west, inner sep=0, text=c5F5E59, font=\fontsize{7}{8.4}\selectfont] at (2.240,0.672) {FORDEAD};
\path[draw=cA7ADB4, line width=0.45pt] (0.584,1.671) -- (0.584,1.715);
\path[draw=cA7ADB4, line width=0.45pt] (1.771,1.671) -- (1.771,1.715);
\path[draw=cA7ADB4, line width=0.45pt] (0.584,1.693) -- (0.963,1.693);
\path[draw=cA7ADB4, line width=0.45pt] (1.393,1.693) -- (1.771,1.693);
\node[anchor=center, inner sep=0, text=c5F6670, font=\fontsize{6}{7.2}\selectfont] at (1.178,1.693) {\itshape 23$\times$ faster};
\path[draw=cA7ADB4, line width=0.45pt] (2.141,1.495) -- (2.185,1.495);
\path[draw=cA7ADB4, line width=0.45pt] (2.141,1.891) -- (2.185,1.891);
\path[draw=cA7ADB4, line width=0.45pt] (2.163,1.495) -- (2.163,1.891);
\node[anchor=east, inner sep=0, text=c5F6670, font=\fontsize{6}{7.2}\selectfont] at (2.128,1.594) {\itshape +37.5 mF1};
\path[draw=c4A93D0, line width=0.8pt] (0.270,1.495) -- (1.303,1.495);
\path[fill=c4A93D0, rounded corners=1.2pt] (0.410,1.457) rectangle (0.899,1.532);
\path[draw=cFFFFFF, line width=0.9pt] (0.584,1.465) -- (0.584,1.524);
\node[anchor=center, inner sep=0, text=c3A82BE, font=\fontsize{5.5}{6.6}\selectfont] at (0.584,1.412) {10\,d};
\node[anchor=west, inner sep=0, text=c3A82BE, font=\fontsize{7}{8.4}\selectfont] at (2.240,1.495) {Ours};
\path[draw=c8C8B85, line width=0.8pt] (1.279,1.891) -- (2.103,1.891);
\path[fill=c8C8B85, rounded corners=1.2pt] (1.580,1.854) rectangle (1.941,1.929);
\path[draw=cFFFFFF, line width=0.9pt] (1.771,1.862) -- (1.771,1.921);
\node[anchor=center, inner sep=0, text=c5F5E59, font=\fontsize{5.5}{6.6}\selectfont] at (1.771,1.974) {228\,d};
\node[anchor=west, inner sep=0, text=c5F5E59, font=\fontsize{7}{8.4}\selectfont] at (2.240,1.891) {EFDA};
\node[anchor=west, inner sep=0, text=c868D96, font=\fontsize{5.5}{6.6}\selectfont] at (2.240,1.580) {\itshape (6 classes)};
\node[anchor=west, inner sep=0, text=c868D96, font=\fontsize{5.5}{6.6}\selectfont] at (2.240,1.976) {\itshape (3 classes)};
\end{tikzpicture}%
%
    \subcaption{Improvement against existing models.}\label{fig:teaser-b}
\end{minipage}
\caption{
\textbf{\BENCHMARK benchmark and proposed models.}
\subref{fig:teaser-a} We process satellite image streams to detect forest disturbances (\textit{detection}) and name their causes as fast as possible (\textit{attribution}).
We propose a new benchmark and models for this task.
\subref{fig:teaser-b} Our best model is faster and more accurate than all existing near real-time detection models, while outperforming annual attribution maps.
}
\label{fig:teaser}

\vspace{.6em}
}]
{\let\thefootnote\relax\footnotetext{$^\ast$Equal contribution. \quad\contactmark\,Contact: \href{mailto:damien.robert@uzh.ch}{\texttt{damien.robert@uzh.ch}}}}
\begin{abstract}
Rapidly detecting forest disturbances and identifying their causes is essential for timely and appropriate intervention.
However, the scarcity of expert annotations limits the development and evaluation of models capable of performing both tasks.
We introduce \BENCHMARK, the first open benchmark for joint online detection and attribution of forest disturbances, assembling \NOBSSONEMIO~M Sentinel-1 and \NOBSSTWOMIO~M Sentinel-2 images into expert-annotated, multi-year time series monitoring \NSITES sites across Europe for \NCLASSES disturbance classes.
This spatio-temporal task also provides a challenging and practical testbed for geospatial foundation models (GFMs), allowing us to assess their pretrained representations through both learned and nonparametric probes.
We further propose a simple recurrent monitoring pipeline that processes satellite images as they arrive and issues attributed disturbance alerts.
Our best models outperform all tested baselines, detecting disturbances earlier and more accurately than near real-time detectors while also identifying their causes.
The data, including exact coordinates,  code, and  model weights, will be available at \url{https://embed2scale.github.io/odadi}.
\end{abstract}
\section{Introduction}
\label{sec:intro}

Forests support biodiversity and provide essential ecosystem services, including climate regulation and timber production~\cite{pan2011large,brockerhoff2017forest}.
They are also subject to disturbances caused by logging, storms, wildfires, and insect outbreaks, with climate change further altering the frequency and severity of natural disturbances~\cite{seidl2024planned,patacca2023significant,senf2018synchronized,senf2020excess}.
Responding effectively requires both rapid detection, for instance to locate storm damage before pests can spread or assess wildfire extent within days~\cite{fassnacht2024practitionersrequirements}, and accurate identification of disturbance causes, or \emph{agents}, to guide interventions~\cite{slagter2023monitoring}.

In practice, existing monitoring approaches rarely combine timely \emph{detection} of disturbances with \emph{attribution} of their causes.
Annual maps identify disturbances and their agents, but are produced months after the events~\cite{hansen2013global,vianasoto2025efda,senf2021storm,sebald2021human}.
Conversely, \emph{near real-time} (NRT) systems process observations as they arrive, providing timely alerts but generally without identifying their causes~\cite{vanderwoude2026raddeuropealerting,pickens2025distalertrapid}.
Joint online detection and attribution, if reliable, would thus allow forest managers to respond both rapidly and appropriately.

Two main challenges hinder this goal. First, classical NRT detectors rely on pixel-wise spectral indices or radar backscatter time series~\cite{zhu2014ccdc,verbesselt2012bfastmonitor,reiche2021radd,dutrieux2024nrt}, without exploiting the spatial context often needed to distinguish disturbance agents~\cite{sebald2021human}.
Second, existing NRT attribution methods remain limited to specific regions and agent types~\cite{slagter2023monitoring,liao2026nrtagentschina} as precisely dated and attributed expert annotations are rare and costly to acquire.
Geospatial foundation models (GFMs), pretrained on large unlabeled EO archives~\cite{cong2022satmae,jakubik2023foundation}, offer a potential solution: their rich and generalizable spatial representations could enable accurate attribution with limited supervision~\cite{marsocci2026pangaea,viehweger2026disfor}.
Yet, to our knowledge, no open benchmark provides labeled training data for joint online detection and attribution, preventing systematic development and evaluation of such approaches.

In this paper, we introduce \BENCHMARK, an open benchmark for \textbf{O}nline \textbf{D}etection and \textbf{A}ttribution of forest \textbf{Di}sturbances, built on the expert annotations of \DISFOR~\cite{viehweger2026disfor}.
We assemble \NOBSSONEMIO~M Sentinel-1 (S1)~\cite{torres2012sentinel1} and \NOBSSTWOMIO~M Sentinel-2 (S2)~\cite{drusch2012sentinel2} images into \NSITES  expert-annotated multi-year time series observing distinct sites across Europe, for \NCLASSES disturbance classes.
We then introduce metrics for evaluating the timeliness and accuracy of attributed alerts.
Furthermore, we propose a simple recurrent pipeline tailored to online monitoring that processes images as they arrive, using either a learned image encoder or a frozen GFM.

Together with a nonparametric $k$-nearest-neighbor probe, this benchmark provides a lightweight testbed for evaluating pretrained geospatial representations on a challenging spatio-temporal task, revealing substantial differences between GFMs
and showing that pretrained representations do not always outperform raw spectral bands.
Beyond benchmarking, our best models detect disturbances earlier and more accurately than established NRT detectors~\cite{reiche2021radd,deboissieu2024fordead,pickens2025distalertrapid,opera2026dists1}, while also identifying their causes (\cref{fig:teaser}).
Our main contributions are:
\begin{itemize}
    \item \textbf{\BENCHMARK benchmark:} the first open benchmark for joint online detection and attribution of forest disturbances.
    \item \textbf{Forest monitoring:} a lightweight pipeline that combines faster and more accurate detection than all tested NRT detectors with online attribution.
    \item \textbf{GFM evaluation:} an application-driven testbed, with a nonparametric kNN probe, to assess pretrained representations on a spatio-temporally dense task.
\end{itemize}

\section{Related Work}
\label{sec:related}

\paragraph{Forest disturbance monitoring.}
Annual disturbance maps detect canopy loss from yearly satellite observations, globally~\cite{hansen2013global} or over Europe~\cite{vianasoto2025efda,vianasoto2026deeplearningbased}, from changes in spectral reflectance, backscatter or canopy height~\cite{turubanova2023canopy,schwartz2026formspotdecade}.
Agent attribution is typically derived \textit{a posteriori} from such detection maps, classifying each disturbed area from its spectral change, shape and landscape context~\cite{curtis2018drivers,sebald2021human,senf2021storm,seidl2024planned,sims2025drivers,vianasoto2025efda}.
By contrast, NRT approaches aim to detect disturbances \textit{as early as possible} in satellite image streams.
They test each new observation of a pixel against a model of its past, with continuous change detection~\cite{zhu2014ccdc,zhu2020cold,ye2021sccd}, structural-break tests~\cite{verbesselt2012bfastmonitor}, control charts~\cite{brooks2014ewma,puhm2020kalman}, or vegetation-index anomalies~\cite{deboissieu2024fordead}, many of them implemented in the \texttt{nrt} package~\cite{dutrieux2024nrt}.
Operational alert systems deploy such models over the tropics~\cite{hansen2016gladlhumid,reiche2021radd}, Europe~\cite{mermoz2024sufosatclearcuts,vanderwoude2026raddeuropealerting} and worldwide~\cite{pickens2025distalertrapid}, on optical or radar image streams, and report faster detections combining both~\cite{reiche2015multifuse,reiche2018dryforest}.
But fundamentally, these approaches rely on heuristics on spectral features and flag disturbances without attribution.
Deep learning appears in annual products~\cite{vianasoto2026deeplearningbased} or in detectors focused on one type of disturbance, sensor, and region~\cite{schiller2026barkbeetlenrtgermany}.
To our knowledge, NRT attribution has only been addressed as a second stage after tropical forest loss alerts~\cite{slagter2023monitoring,rapid2026tropical} or for wildfire, logging and stress in China~\cite{liao2026nrtagentschina}.
Our models instead detect and attribute in one pass, at each S1/S2 image, for harvest and natural agents.

\paragraph{Benchmarking disturbance monitoring.}
Training and comparing such models requires disturbances that are both dated and attributed, and metrics for both tasks.
European reference sources include windthrow inventories~\cite{forzieri2020forwind}, insect and disease records~\cite{forzieri2023defidinsect}, and wildfire reports~\cite{jrc2025effis}.
Complementary datasets provide annual probability samples designed for area estimation~\cite{senf2026aeuropean,olofsson2014good}, and the closest machine-learning dataset is tropical and binary~\cite{karaman2023bradds1ts}.
Comparisons of detectors~\cite{cohen2017similar,liang2025comprehensive,bright2026comparing,schiller2026barkbeetlenrtgermany} and timeliness frameworks~\cite{tang2019near,bullock2022timeliness} focus on detection, and the recent JRC challenge~\cite{jrc2026nrtchallenge} makes attribution optional but withholds its reference data.
\BENCHMARK builds on the dated and attributed annotations of \DISFOR~\cite{viehweger2026disfor} and scores detection and attribution together, under one causal protocol, on open data.

\paragraph{Geospatial foundation models.} GFMs learn representations from large datasets~\cite{wang2023ssl4eos12,plekhanova2025ssl4eco}, through self-supervised~\cite{cong2022satmae,reed2023scalemae,manas2021seco,jakubik2023foundation} or supervised objectives~\cite{bastani2023satlas}.
Recent models can merge sensors~\cite{fuller2023croma,xiong2024neural,astruc2024omnisat,tseng2025galileo,jakubik2025terramind} or any combination of modalities, resolutions and dates~\cite{waldmann2025panopticon,astruc2025anysat,perron2026universat,de2026atomizer,herzog2026olmoearth}.
Embedding products such as AlphaEarth~\cite{brown2025alphaearth} and TESSERA~\cite{feng2026tessera} release precomputed per-pixel representations~\cite{fang2026embeddingproducts}, a compact alternative to raw imagery~\cite{gomes2025lossy}, but only yearly.
Yet these GFMs are typically evaluated offline, on image classification and dense prediction benchmarks~\cite{lacoste2023geobench,fibaek2024phileo,marsocci2026pangaea} that use one label per input, even when the input is a time series~\cite{russwurm2020breizhcrops,garnot2021utae}. They find that GFMs do not consistently outperform supervised models~\cite{marsocci2026pangaea}.
None of these settings asks for a decision at each new image from past images only, as online action detection does in video~\cite{degeest2016online}: \BENCHMARK provides this temporally dense and causal test of pretrained representations.

\section{\BENCHMARK Benchmark}
\label{sec:data}

\BENCHMARK addresses forest disturbance monitoring as an online event detection and classification problem from asynchronous satellite image streams.
We describe the dataset in \cref{sec:annotations} and evaluation protocol in \cref{sec:metrics}, with further details and differences from \DISFOR in the Appendix.

\subsection{Dataset}
\label{sec:annotations}
\label{sec:observations}

We build on the expert annotations of \DISFOR~\cite{viehweger2026disfor}, which we refine and extend with new S1 and S2 observations.

\paragraph{Annotations.}
The \DISFOR annotations come from experts inspecting Sentinel-2 time series.
Unlike yearly disturbance maps~\cite{hansen2013global,vianasoto2025efda} and reference samples~\cite{senf2026aeuropean}, these annotations are provided at individual geolocated pixels and specify both the timing and agent of each disturbance.
To suit online monitoring, we conducted an extensive expert revision, merging duplicate locations, resolving conflicting labels, and re-examining disturbance dates, notably with previously excluded snow-covered images.
This process revised \NDISTCHANGED annotations (\NDISTCHANGEDPCT of all disturbances), mostly by moving them earlier.
The resulting \BENCHMARK dataset comprises \NSITES locations across Europe, with densely annotated time series covering \NDIST  disturbances from \YEARFIRST to \YEARLAST.

\paragraph{Classes.}
We remap \DISFOR labels into \NCLASSES disturbance classes:
\classtag{ClearCut}{Clear cut} (whole-stand harvest),
\classtag{Thinning}{Thinning} (partial harvest),
\classtag{Salvage}{Salvage} (harvest after a natural disturbance),
\classtag{Wildfire}{Wildfire},
\classtag{Wind}{Wind} (windthrow),
and
\classtag{Biotic}{Biotic} (insect-driven decline, mostly bark beetles).
Undisturbed and regrowing forests are assigned the \classtag{None}{No disturbance} class, for which no alert should be raised.
All disturbances are annotated with a single date, except for biotic disturbances, which can span several months.

\paragraph{Image streams.}
For each location, we provide time series of Sentinel-1 (S1) radar and Sentinel-2 (S2) optical images of \PATCHPX (\PATCHKM), centered on the annotated pixel, replacing the S2-only $32\times32$\,px originally gathered by \DISFOR.
These patches capture the spatial context needed for attribution and are compatible with pretrained GFMs~\cite{cong2022satmae,jakubik2023foundation,fuller2023croma}.
We filter cloudy S2 observations using Sen2Cor~\cite{main2017sen2cor} and align S1 images with the S2 grid to facilitate multimodal learning~\cite{sialelli2026machine}.
Each stream starts at least \CONTEXTBEFORE before the first disturbance and ends at least \CONTEXTAFTER after the last, subject to data availability, to support model calibration and delayed detection.
In total, \BENCHMARK contains \NOBSSONEMIO~M S1 and \NOBSSTWOMIO~M S2 images, of which \NOBSLABMIO~M (\NOBSLABPCT) are associated with a supervision label. The dataset spans nearly a decade of European seasonal, phenological, and climatic variability.
Disturbances are particularly rare, with approximately one event per \NOBSPERDIST images (0.04\%).

\paragraph{Cross-validation.}
We replace the original 90\%-10\% train-validation split of \DISFOR with \NFOLDS-fold spatial cross-validation, ensuring that each location is evaluated exactly once.
We group locations with overlapping image patches or belonging to the same disturbance event into the same fold to prevent spatial and event-level leakage.
The folds are then balanced across disturbance classes and observation counts to improve the robustness of evaluation.

\subsection{Metrics}
\label{sec:metrics}
\begin{figure*}[t]
    \centering
    \begingroup \input{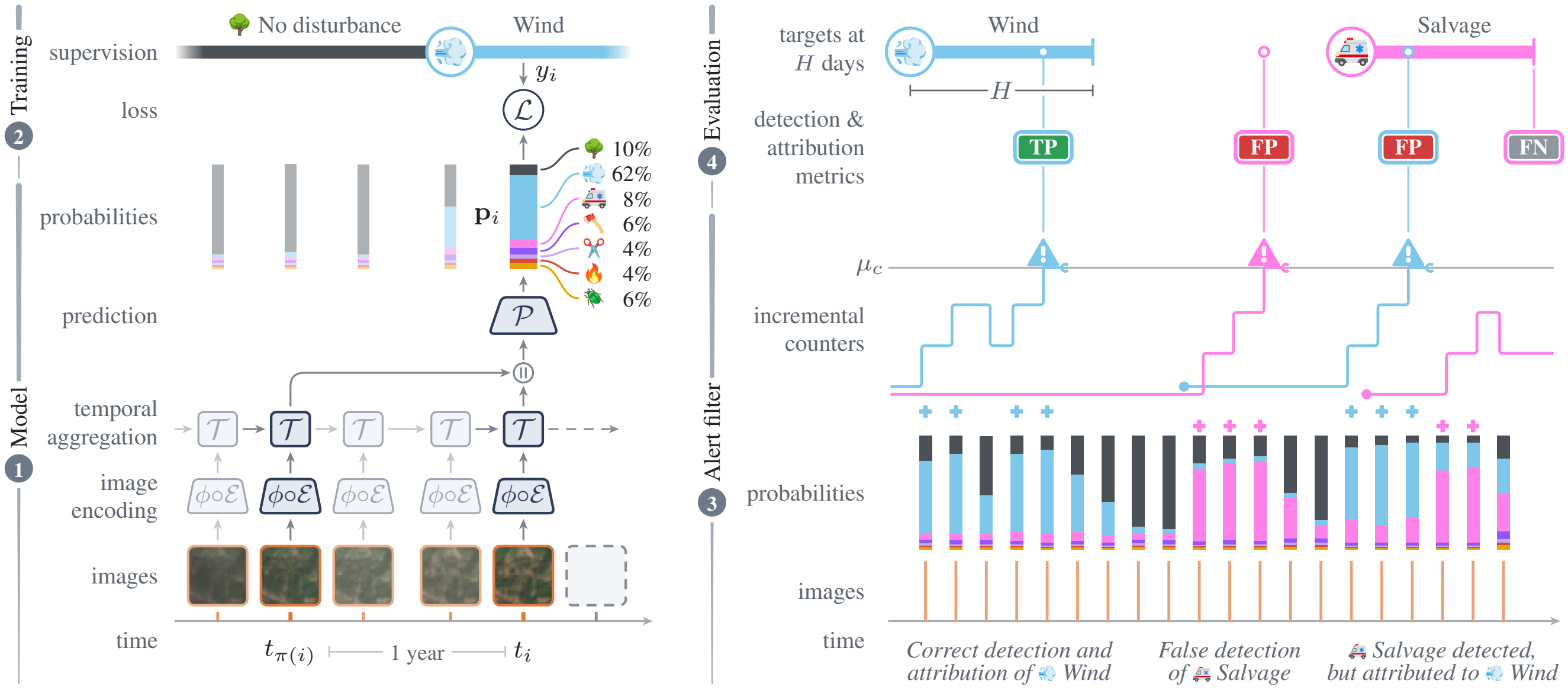}\endgroup
    \caption{\textbf{From satellite image streams to attributed alerts.} \pipepart{1}~\textit{Model}: 
given a stream of satellite images, each new observation is embedded by an image encoder $\mathcal{E}$ and a projection $\phi$, from which an RNN $\mathcal{T}$ updates its state. A head $\mathcal{P}$ combines the current state at $t_i$ with the state one year earlier at $t_{\pi(i)}$, to predict the per-agent probabilities of disturbance $\mathbf{p}_i$.
\pipepart{2}~\textit{Training}: we train our model with cross-entropy $\mathcal{L}$ against the class $y_i$ of the most recent disturbance within a year.
\pipepart{3}~\textit{Alert filter}: a filter converts noisy predictions $\mathbf{p}_i$ into confident alerts by counting high-probability predictions of each class across time.
\pipepart{4}~\textit{Evaluation}: alerts must be accurate and fast: they are scored as correct (TP), false (FP) or missed (FN), for timely detection and attribution, within $H$ days of each disturbance.}
    \label{fig:pipeline}
\end{figure*}

Near real-time (NRT) monitoring must be both accurate and timely~\cite{tang2019near,bullock2022timeliness}.
We therefore introduce metrics that match alerts to annotated disturbances within specific time windows, and derive F1 scores and a detection lag from these.

\paragraph{Matching window.} Each disturbance $d$ has a start date $t^{\text{start}}_d$ and an end date $t^{\text{end}}_d$, equal for single-date disturbances. At horizon $H$, an alert can match $d$ if it is issued within
\begin{equation}
\label{eq:window}
W_d(H) = \left[\max\left(t^{\text{start}}_d - \WINDOWBRAW\,\text{days},\; t^{\text{prev}}_d\right),\; t^{\text{end}}_d + H\right],
\end{equation}
where $t^{\text{prev}}_d$ is the date of the last cloud-free S2 image before $t^{\text{start}}_d$ according to our cloud filter. The window opens before the annotated start because experts date a disturbance on the first cloud-free S2 image where they are confident of it: it may have occurred at any time since the previous one, and S1 may observe it earlier. Alerts in this early part (at most \WINDOWB) have a negative lag. It closes $H$ days after the end of $d$, covering the whole segment of a Biotic disturbance.

\paragraph{Matching.} We process the alerts of a location in chronological order and match each one to the earliest unmatched disturbance with a compatible window.
Each matched pair is a true positive (TP), unmatched alerts are false positives (FP), and unmatched disturbances false negatives (FN). A disturbance is matched at most once, so a second alert in its window is an FP unless it matches another disturbance. The exception is a Biotic segment, which can trigger several alerts: subsequent alerts within its window are first matched to other disturbances when possible and otherwise ignored (neither TP nor FP). Detection matches class-agnostic alerts to all disturbances. Attribution repeats the matching for each class, with only the alerts and disturbances of that class: a wrong-class alert is an FP for its own class and never blocks a later alert of the correct class.

\paragraph{Scores.} We pool TP, FP and FN over the \NFOLDS folds and \NCLASSES classes, and report the detection F1 and the attribution macro F1 at two months (@60d) and one year (@1y) horizons, for NRT use and for comparison with yearly maps. 
The detection lag is the median number of days from the start of a disturbance to its matched detection alert, at the \HORIZONLONG horizon, excluding Biotic segments, whose start is gradual. \Cref{fig:pipeline} illustrates windows, matches and errors.

\section{Method}
\label{sec:method}

We propose a method for jointly detecting and attributing forest disturbances from satellite image streams.
We first introduce our model in \cref{sec:model}, followed by its supervision in \cref{sec:supervision} and the alert generation procedure in \cref{sec:alert-filter}.

\subsection{RNN Model}
\label{sec:model}
We consider a location observed through a time series of $N$ satellite images $\mathbf{x}_1, \dots, \mathbf{x}_N$, acquired at dates $t_1 \le \dots \le t_N$.
At each date $t_i$, our goal is to predict the probability of each of $K$ disturbance agents, or the absence of disturbance (class $0$), using only observations acquired up to $t_i$.
Our model comprises three modules (\cref{fig:pipeline}): an \textbf{image encoder} $\mathcal{E}$, a \textbf{temporal aggregator} $\mathcal{T}$, and a \textbf{prediction head} $\mathcal{P}$.

\paragraph{Image encoder.}
The image encoder processes each observation independently.
Each image $\mathbf{x}_i$ is mapped to a representation $\mathcal{E}(\mathbf{x}_i)$, followed by a learned projection $\phi$ to a common $D$-dimensional image feature space: $\mathbf{f}_i = \phi(\mathcal{E}(\mathbf{x}_i)) \in \mathbb{R}^{D}$.
This accommodates both trainable encoders and frozen pretrained models, compared in \cref{sec:expe}.

\paragraph{Temporal aggregator.}
The temporal aggregator represents each new observation in the context of all preceding observations.
We adopt a recurrent architecture suited to operational monitoring: each new observation updates a compact state, with constant computational and storage cost, independent of history length.
Specifically, we use a gated recurrent unit (GRU)~\cite{cho2014gru}, which takes in the image features concatenated ($\Vert$) with a temporal encoding $\gamma$~\cite{vaswani2017attention}:
\begin{align}
\label{eq:gru}
\mathbf{h}_i &= \mathcal{T}\left(\mathbf{h}_{i-1},\, \mathbf{f}_i \mathbin{\Vert} \gamma(t_i)\right),
\qquad \mathbf{h}_0 = \mathbf{0}.
\end{align}
The temporal encoding captures both the season of acquisition and the elapsed time between consecutive observations.
The Appendix explores alternative aggregators.

\paragraph{Prediction head.}
The prediction head jointly detects disturbances and attributes them to one of $K$ agents.
To distinguish disturbances from seasonal variations, it compares the current hidden state $\mathbf{h}_i$ with the state $\mathbf{h}_{\pi(i)}$ closest to the same date in the previous year.
We use an MLP that maps their concatenation to $K+1$ logits, followed by a softmax:
\begin{align}
\label{eq:head}
\mathbf{p}_i &= \operatorname{softmax}\left(\mathcal{P}\left(\mathbf{h}_i \mathbin{\Vert} \mathbf{h}_{\pi(i)}\right)\right)\;\text{with}\\
\pi(i) &= \operatorname*{arg\,min}_{j<i} \left|t_j - \left(t_i - \HORIZONLONGRAW\,\text{days}\right)\right|,
\end{align}
where $p_{i,c}$ denotes the predicted probability of agent $c~\in~\{1..K\}$, and $p_{i,0}$ the probability of no disturbance.

\subsection{Supervision}
\label{sec:supervision}

Each annotated disturbance $d$ is associated with an agent $c_d \in \{1..K\}$ and a temporal extent: an interval $[t^{\text{start}}_d,t^{\text{end}}_d]$ for biotic disturbances, which develop gradually, or a single date $t^{\text{start}}_d = t^{\text{end}}_d$ for instantaneous disturbances such as fires or windthrows.
We construct a target sequence $\{y_i\}_{i=1}^N$ that assigns each observation date $t_i$ the agent of the most recent disturbance\ (\cref{fig:pipeline}).
A disturbance remains the target until one year after $t^{\text{end}}_d$: beyond this point, the prior-year state $\mathbf{h}_{\pi(i)}$ has also observed $d$.
Dates without an ongoing or recently ended disturbance are assigned class $0$ (no disturbance).
Formally, we define the set of eligible disturbances and the target labels as
\begin{align}
\mathcal{D}_i &= \left\{d \mid t^{\text{start}}_d \le t_i < t^{\text{end}}_d + \HORIZONLONGRAW\,\text{days}\right\},\\
\label{eq:target}
y_i &=
\begin{cases}
0 & \text{if } \mathcal{D}_i = \varnothing,\\
c_{d_i^\star} & \text{otherwise},
\end{cases}
\quad
d_i^\star = \operatorname*{arg\,max}_{d \in \mathcal{D}_i} t^{\text{start}}_d.
\end{align}
We minimize cross-entropy between predicted probabilities $\mathbf{p}_i$ and target labels $y_i$.
When a disturbance cannot be attributed, we exclude subsequent dates from supervision until another attributable disturbance occurs.%

\subsection{Alert System}
\label{sec:alert-filter}
To turn per-date predictions $\mathbf{p}_i$ into reliable \textit{alerts}, we require repeated evidence of a disturbance rather than triggering an alert from a single high probability.
Inspired by existing systems~\cite{reiche2021radd, deboissieu2024fordead}, we apply a simple confirmation filter, illustrated in \cref{fig:pipeline}.
For each disturbance class $c$, we maintain a nonnegative counter that increases by $+1$ whenever $p_{i,c}$ exceeds a threshold $\eta_c \in [0,1]$, and decreases by $-1$ otherwise.
An alert of class $c$ is issued at date $t_i$ when the counter reaches a confirmation threshold $\mu_c \in \mathbb{N}^\star$.
The counter is then reset, and held at zero for the next \HORIZONLONGRAW~days.
We apply the same procedure to the class-agnostic probability $1-p_{i,0}$, with its own thresholds, to generate detection alerts.
All models are evaluated on their resulting alerts rather than their raw probabilities (\cref{sec:metrics}).

\section{Experiments}
\label{sec:expe}

We describe the experimental setup (\cref{sec:setup}) and competing approaches (\cref{sec:competing}), compare forest disturbance detection and attribution methods (\cref{sec:results}), and use our benchmark to evaluate GFMs (\cref{sec:GFM}). We then ablate the main design choices of our RNN model (\cref{sec:ablations}).

\subsection{Experimental Setup}
\label{sec:setup}
We describe the image encoders evaluated within our pipeline, the training and calibration of our recurrent models, and the nonparametric probes used to assess the GFMs.

\paragraph{Image encoders.}
We evaluate seven pretrained EO encoders: SSL4EO-S12~\cite{wang2023ssl4eos12}, DOFA~\cite{xiong2024neural}, BetaEarth~\cite{czerkawski2026betaearth,brown2025alphaearth}, TerraMind~\cite{jakubik2025terramind}, SatMAE~\cite{cong2022satmae}, UniverSat~\cite{perron2026universat}, and OlmoEarth~\cite{herzog2026olmoearth}.
We also consider a pretrained canopy-height CNN~\cite{lang2023canopyheight} and two encoders trained from scratch on raw bands: a three-stage U-Net~\cite{ronneberger2015unet} (U-Net on raw) and an MLP on the S1 or S2 bands of the central pixel (MLP on raw), with or without three S2 indices (NDVI, NDMI, NDWI).
For pretrained encoders, we extract the central pixel or token representation and keep the encoder frozen.
The U-Net and the MLP are trained end-to-end.
Additional details on the encoders are provided in the Appendix.

\paragraph{RNN configuration.}
We use a separate projection $\phi$ for each sensor, with $D=32$, and a single-layer GRU with $256$ hidden units.
The prediction head is an MLP with two hidden layers of $128$ units for a total of $350$k learnable parameters.
The temporal encoding $\gamma$ has 16 channels with a maximal period of a year and uses absolute date.
We train for 20 epochs using AdamW with a fixed learning rate of $10^{-4}$ and weight decay of $10^{-3}$, applying stochastic weight averaging (SWA)~\cite{izmailov2018swa} over the final five epochs out of twenty.

\paragraph{Temporal sampling.}
During training, we uniformly sample 2.5-year subsequences and subsample them to 60, 140, or 200 observations for S2, S1, or S1+S2, respectively.
We compute the loss only over the final year, ensuring at least 1.5 years of preceding context.
To mitigate class imbalance, we oversample time series proportionally to the inverse square root of the frequency of their rarest class.
At validation and test time, we process each complete time series in a single recurrent pass.
We exclude alerts from evaluation during the first 1.5 years to allow the recurrent state to initialize, without changing the evaluated disturbance set.

\paragraph{Nonparametric probes.}
To assess pretrained representations independently of learned temporal aggregation, we also evaluate a kNN classifier.
For each Sentinel-2 observation, we average embeddings over the preceding 30 days and a 30-day window centered on the same date one year earlier.
Their difference is then classified using kNN.
Further implementation details are provided in the Appendix.

\paragraph{Alert calibration.}
We tune the confirmation filter of \cref{sec:alert-filter} on the training split of each fold.
For each disturbance class and each evaluated encoder, we select the probability threshold $\eta_c \in \{0.1,0.3,0.5,0.7,0.9\}$ and confirmation threshold $\mu_c \in \{1,2,4,6,10\}$ to maximize attribution mF1 at \HORIZONSHORT.
Detection thresholds are tuned separately to maximize F1 at the same horizon.
When S1 and S2 observations share a date, their counter updates are combined.

\begin{table}[!t]
    \centering
    \caption{\textbf{NRT detection and attribution.} Our models are the only NRT methods doing attribution, and our best ones detect them more accurately and earlier than baseline models and maps. Scores in \%. Lag: median days from disturbance start to alert. Bold: column best. Shading: close to the best. \textsuperscript{\dag}Annual 30\,m map. EFDA's mF1@1y covers its three classes only. \textsuperscript{\ddag}Scored on the \NSITESLONG locations with \LONGHISTORY of disturbance-free history. \textsuperscript{\S}Scored on HLS data. \frozen~Frozen pretrained encoder. More in the Appendix.
    }
    \label{tab:main_results}
    \footnotesize
    \tablenumsetup
    \setlength{\groupindent}{\frozenindent}
    \renewcommand{\arraystretch}{0.92}
    \begin{tabularx}{\columnwidth}{@{}Xl*{4}{N}L}
        \toprule
        Model & Input & \multicolumn{2}{c}{Detection F1} & \multicolumn{2}{c}{Attrib.\ mF1} & \multicolumn{1}{c}{Lag (d)} \\
        \cmidrule(lr){3-4} \cmidrule(lr){5-6} \cmidrule(l){7-7}
        & & \multicolumn{1}{c}{@60d} & \multicolumn{1}{c}{@1y} & \multicolumn{1}{c}{@60d} & \multicolumn{1}{c}{@1y} & \multicolumn{1}{c}{@1y} \\
        \midrule
        \multicolumn{7}{@{}l}{\grouplabel{Published annual maps}} \\
        \hspace{\groupindent}EFDA v2~\cite{vianasoto2025efda}\textsuperscript{\dag} & Landsat &  & \DetYr{50.7} &  & \AttYr{29.9} & \LagYr{228} \\
        \hspace{\groupindent}Hansen GFC~\cite{hansen2013global}\textsuperscript{\dag} & Landsat &  & \DetYr{63.6} &  &  & \LagYr{195} \\
        \midrule
        \multicolumn{7}{@{}l}{\grouplabel{Baseline models}} \\
        \hspace{\groupindent}RADD~\cite{reiche2021radd}\textsuperscript{\ddag} & S1 & \DetMo{4.9} & \DetYr{18.6} &  &  & \LagYr{176} \\
        \hspace{\groupindent}EWMA~\cite{brooks2014ewma}\textsuperscript{\ddag} & S1 VH & \DetMo{8.5} & \DetYr{15.7} &  &  & \LagYr{84} \\
        \hspace{\groupindent}DIST-S1~\cite{opera2026dists1} & S1 & \DetMo{14.2} & \DetYr{36.5} &  &  & \LagYr{125} \\
        \hairrule
        \hspace{\groupindent}SITS-BERT~\cite{yuan2021sitsbert} & S2 & \DetMo{6.4} & \DetYr{16.3} &  &  & \LagYr{155} \\
        \hspace{\groupindent}COLD~\cite{zhu2020cold} & S2 & \DetMo{6.5} & \DetYr{15.9} &  &  & \LagYr{203} \\
        \hspace{\groupindent}CUSUM~\cite{dutrieux2024nrt}\textsuperscript{\ddag} & S2 NDMI & \DetMo{12.5} & \DetYr{20.9} &  &  & \LagYr{72} \\
        \hspace{\groupindent}MOSUM~\cite{dutrieux2024nrt}\textsuperscript{\ddag} & S2 NBR & \DetMo{17.8} & \DetYr{28.6} &  &  & \LagYr{65} \\
        \hspace{\groupindent}DIST-HLS~\cite{pickens2025distalertrapid}\textsuperscript{\S} & HLS & \DetMo{31.8} & \DetYr{57.0} &  &  & \LagYr{82} \\
        \hspace{\groupindent}S-CCD~\cite{ye2021sccd}\textsuperscript{\ddag} & S2 & \DetMo{32.5} & \DetYr{43.9} &  &  & \LagYr{35} \\
        \hspace{\groupindent}IQR~\cite{dutrieux2024nrt}\textsuperscript{\ddag} & S2 NBR & \DetMo{35.9} & \DetYr{55.3} &  &  & \LagYr{59} \\
        \hspace{\groupindent}CCDC~\cite{zhu2014ccdc}\textsuperscript{\ddag} & S2 B12 & \DetMo{35.9} & \DetYr{52.6} &  &  & \LagYr{53} \\
        \hspace{\groupindent}FORDEAD~\cite{deboissieu2024fordead}\textsuperscript{\ddag} & S2 CRSWIR & \DetMo{45.6} & \DetYr{66.0} &  &  & \LagYr{50} \\
        \midrule
        \multicolumn{7}{@{}l}{\grouplabel{RNN-based (ours)}} \\
        \hspace{\groupindent}MLP on raw & S1 & \DetMo{19.1} & \DetYr{39.1} & \AttMo{14.1} & \AttYr{24.1} & \LagYr{125} \\
        \frozenrow{}TerraMind~\cite{jakubik2025terramind} & S1 & \DetMo{28.9} & \DetYr{46.0} & \AttMo{20.1} & \AttYr{36.2} & \LagYr{56} \\
        \frozenrow{}UniverSat~\cite{perron2026universat} & S1 & \DetMo{32.6} & \DetYr{50.7} & \AttMo{26.6} & \AttYr{39.9} & \LagYr{61} \\
        \frozenrow{}OlmoEarth~\cite{herzog2026olmoearth} & S1 & \DetMo{35.4} & \DetYr{50.5} & \AttMo{28.0} & \AttYr{39.7} & \LagYr{41} \\
        \hairrule
        \frozenrow{}TerraMind~\cite{jakubik2025terramind} & S1+S2 & \DetMo{51.1} & \DetYr{64.8} & \AttMo{44.7} & \AttYr{56.4} & \LagYr{27} \\
        \frozenrow{}UniverSat~\cite{perron2026universat} & S1+S2 & \DetMo{58.6} & \DetYr{70.5} & \AttMo{55.7} & \AttYr{64.8} & \LagYr{15} \\
        \frozenrow{}OlmoEarth~\cite{herzog2026olmoearth} & S1+S2 & \DetMo{57.5} & \DetYr{69.6} & \AttMo{55.5} & \AttYr{64.6} & \LagYr{21} \\
        \hairrule
        \frozenrow{}SSL4EO-S12~\cite{wang2023ssl4eos12} & S2 & \DetMo{21.4} & \DetYr{40.5} & \AttMo{16.3} & \AttYr{30.1} & \LagYr{80} \\
        \hspace{\groupindent}U-Net on raw~\cite{ronneberger2015unet} & S2 & \DetMo{25.1} & \DetYr{52.6} & \AttMo{6.2} & \AttYr{16.9} & \LagYr{98} \\
        \frozenrow{}DOFA~\cite{xiong2024neural} & S2 & \DetMo{41.7} & \DetYr{59.5} & \AttMo{35.2} & \AttYr{50.4} & \LagYr{47} \\
        \frozenrow{}BetaEarth~\cite{czerkawski2026betaearth,brown2025alphaearth} & S2 & \DetMo{48.8} & \DetYr{65.0} & \AttMo{39.8} & \AttYr{55.0} & \LagYr{32} \\
        \frozenrow{}TerraMind~\cite{jakubik2025terramind} & S2 & \DetMo{51.4} & \DetYr{68.3} & \AttMo{47.4} & \AttYr{60.1} & \LagYr{22} \\
        \hspace{\groupindent}MLP on raw & S2 & \DetMo{53.0} & \DetYr{70.4} & \AttMo{45.8} & \AttYr{60.6} & \LagYr{30} \\
        \frozenrow{}GCHM~\cite{lang2023canopyheight} & S2 & \DetMo{53.5} & \DetYr{71.7} & \AttMo{49.0} & \AttYr{63.8} & \LagYr{20} \\
        \frozenrow{}SatMAE~\cite{cong2022satmae} & S2 & \DetMo{57.2} & \DetYr{73.3} & \AttMo{52.6} & \AttYr{63.8} & \LagYr{15} \\
        \frozenrow{}OlmoEarth~\cite{herzog2026olmoearth} & S2 & \DetMo{57.2} & \DetYr{71.6} & \AttMo{56.9} & \AttYr{67.6} & \LagYr{10} \\
        \frozenrow{}UniverSat~\cite{perron2026universat} & S2 & \DetMo{58.6} & \DetYr{74.3} & \AttMo{56.5} & \AttYr{67.4} & \LagYr{13} \\
        \bottomrule
    \end{tabularx}
\end{table}

\subsection{Competing Methods}
\label{sec:competing}

We compare our approach against 12 existing NRT detectors and two published annual disturbance products.
We describe their calibration, evaluation cohorts, and the adjustments needed for comparison under our protocol.

\paragraph{NRT baselines.}
We compare against 12 existing NRT detectors~\cite{reiche2021radd,brooks2014ewma,opera2026dists1,yuan2021sitsbert,zhu2020cold,dutrieux2024nrt,pickens2025distalertrapid,ye2021sccd,zhu2014ccdc,deboissieu2024fordead}.
We tune their hyperparameters on each fold's training data using grid search to maximize binary F1 at \HORIZONSHORT, ensuring a consistent precision--recall tradeoff across methods.
For EWMA, CUSUM, MOSUM, CCDC, and IQR, implemented through the NRT library~\cite{dutrieux2024nrt}, we also optimize the input band or spectral index (NDVI, NDRE, NBR, NDMI, NDWI, MNDWI).
Search spaces are detailed in the Appendix.

\usetikzlibrary{arrows.meta}
\begin{figure}[!t]
    \centering
\begin{tikzpicture}
\definecolor{POurs}{HTML}{4A93D0}
\definecolor{POursTint}{HTML}{D9E9F6}
\definecolor{POursLabel}{HTML}{3A82BE}
\definecolor{Pfordead}{HTML}{6E6D68}
\definecolor{Psccd}{HTML}{8C8B85}
\definecolor{Pccdc}{HTML}{A3A29B}
\definecolor{PBaseTint}{HTML}{ECEBE6}
\begin{axis}[
  scale only axis, width=\columnwidth-17pt, height=0.5\columnwidth,
  xmin=0, xmax=95, ymin=0, ymax=80,
  xtick={0,20,...,80}, ytick={0,20,...,80},
  axis lines=left, axis line style={draw=THair, line width=0.5pt, -},
  tick align=outside, major tick length=2pt, tick style={draw=THair, line width=0.5pt},
  tick label style={font=\scriptsize, text=TInkTwo},
  xlabel={Median detection lag (days)}, xlabel style={font=\footnotesize, text=TInk, yshift=2pt},
  every axis y label/.style={at={(axis description cs:0,1)}, anchor=south west,
      xshift=-14pt, yshift=1pt, font=\footnotesize, text=TInk},
  ylabel={F1@1y (\%)},
  clip mode=individual, enlargelimits=false,
]
\addplot[draw=none, fill=PBaseTint, forget plot] coordinates {(0,0.00) (0,0.41) (5,2.44) (6,4.49) (10,6.78) (11.5,7.36) (15,10.27) (15,0.00)} \closedcycle;
\addplot[draw=none, fill=POursTint, forget plot] coordinates {(15,0.00) (15,63.46) (16,66.85) (17,67.33) (27,68.47) (39,69.90) (52,70.51) (95,70.51) (95,0.00)} \closedcycle;
\draw[white, line width=0.6pt] (axis cs:0,20) -- (axis cs:95,20);
\draw[white, line width=0.6pt] (axis cs:0,40) -- (axis cs:95,40);
\draw[white, line width=0.6pt] (axis cs:0,60) -- (axis cs:95,60);
\draw[white, line width=0.8pt] (axis cs:15,0) -- (axis cs:15,10.27);
\addplot[color=Pccdc, line width=0.7pt, line join=round, forget plot] coordinates {(0,0.41) (5,2.44) (6,4.49) (10,6.78) (11.5,7.36) (20,14.43) (25,20.97) (32.5,23.04) (35,27.97) (46,31.31) (53,36.09) (60,39.53) (66,43.38) (75,44.21) (78.5,45.70)};
\addplot[only marks, mark=*, mark size=1.25pt, color=Pccdc, mark options={draw=white, line width=0.35pt}, forget plot] coordinates {(0,0.41) (5,2.44) (6,4.49) (10,6.78) (11.5,7.36) (20,14.43) (25,20.97) (32.5,23.04) (35,27.97) (46,31.31) (53,36.09) (60,39.53) (66,43.38) (75,44.21) (78.5,45.70)};
\addplot[color=Psccd, line width=0.7pt, line join=round, forget plot] coordinates {(40,37.78) (43,38.37) (50,40.45) (51,40.85) (53,40.92) (55,42.61)};
\addplot[only marks, mark=*, mark size=1.25pt, color=Psccd, mark options={draw=white, line width=0.35pt}, forget plot] coordinates {(40,37.78) (43,38.37) (50,40.45) (51,40.85) (53,40.92) (55,42.61)};
\addplot[color=Pfordead, line width=0.7pt, line join=round, forget plot] coordinates {(17,22.30) (27.5,33.20) (30,34.22) (37,45.98) (40,46.04) (45,54.91) (63,57.84) (71,60.54) (75,64.31) (85,66.55) (90,67.42)};
\addplot[only marks, mark=*, mark size=1.25pt, color=Pfordead, mark options={draw=white, line width=0.35pt}, forget plot] coordinates {(17,22.30) (27.5,33.20) (30,34.22) (37,45.98) (40,46.04) (45,54.91) (63,57.84) (71,60.54) (75,64.31) (85,66.55) (90,67.42)};
\addplot[color=POurs, line width=1.1pt, line join=round, forget plot] coordinates {(15,63.46) (16,66.85) (17,67.33) (27,68.47) (39,69.90) (52,70.51)};
\addplot[only marks, mark=*, mark size=1.55pt, color=POurs, mark options={draw=white, line width=0.35pt}, forget plot] coordinates {(15,63.46) (16,66.85) (17,67.33) (27,68.47) (39,69.90) (52,70.51)};
\addplot[only marks, mark=*, mark size=3.85pt, color=white, mark options={draw=white, fill=white}, forget plot] coordinates {(16,66.85)};
\addplot[only marks, mark=o, mark size=3.3pt, mark options={draw=POurs, line width=0.75pt}, forget plot] coordinates {(16,66.85)};
\addplot[only marks, mark=*, mark size=1.55pt, color=POurs, mark options={draw=white, line width=0.35pt}, forget plot] coordinates {(16,66.85)};
\addplot[only marks, mark=*, mark size=3.85pt, color=white, mark options={draw=white, fill=white}, forget plot] coordinates {(71,60.53)};
\addplot[only marks, mark=o, mark size=3.3pt, mark options={draw=Pfordead, line width=0.75pt}, forget plot] coordinates {(71,60.53)};
\addplot[only marks, mark=*, mark size=1.25pt, color=Pfordead, mark options={draw=white, line width=0.35pt}, forget plot] coordinates {(71,60.53)};
\addplot[only marks, mark=*, mark size=3.85pt, color=white, mark options={draw=white, fill=white}, forget plot] coordinates {(50,40.45)};
\addplot[only marks, mark=o, mark size=3.3pt, mark options={draw=Psccd, line width=0.75pt}, forget plot] coordinates {(50,40.45)};
\addplot[only marks, mark=*, mark size=1.25pt, color=Psccd, mark options={draw=white, line width=0.35pt}, forget plot] coordinates {(50,40.45)};
\addplot[only marks, mark=*, mark size=3.85pt, color=white, mark options={draw=white, fill=white}, forget plot] coordinates {(66,43.38)};
\addplot[only marks, mark=o, mark size=3.3pt, mark options={draw=Pccdc, line width=0.75pt}, forget plot] coordinates {(66,43.38)};
\addplot[only marks, mark=*, mark size=1.25pt, color=Pccdc, mark options={draw=white, line width=0.35pt}, forget plot] coordinates {(66,43.38)};
\node[anchor=south west, font=\footnotesize, text=POursLabel, inner sep=1pt, xshift=1pt, yshift=1.5pt] at (axis cs:52,70.51) {\textbf{Ours}};
\node[anchor=north east, font=\footnotesize, text=Pfordead, inner sep=1pt, xshift=0pt, yshift=0pt] at (axis cs:94,63.00) {FORDEAD};
\node[anchor=south, font=\footnotesize, text=Psccd, inner sep=1pt, xshift=0pt, yshift=1pt] at (axis cs:51,43.20) {S-CCD};
\node[anchor=west, font=\footnotesize, text=Pccdc, inner sep=1pt, xshift=2.5pt, yshift=0pt] at (axis cs:78.5,45.70) {CCDC};
\node[anchor=south east, font=\scriptsize\itshape, text=POursLabel!80!white, inner sep=1pt, align=right] at (axis cs:93.5,2.5) {dominated by Ours};
\node[anchor=south, font=\scriptsize\itshape, text=Pccdc, inner sep=1pt, align=center] at (axis cs:7.5,12.27) {dominated\\[-1pt]by CCDC};
\node[anchor=west, font=\scriptsize\itshape, text=TMuted, inner sep=0.8pt] (bt) at (axis cs:5.0,75.6) {better};
\draw[-{Stealth[length=2.6pt, width=2.3pt, inset=0.5pt]}, line width=0.45pt, TMuted] ([xshift=-0.6pt, yshift=-1.6pt]bt.west) -- ++(-5.2pt,5.2pt);
\end{axis}
\end{tikzpicture}
\DeclareRobustCommand\ParetoRing{\tikz[baseline=-0.6ex]{\draw[TInkTwo, line width=0.75pt] (0,0) circle (3.3pt); \fill[TInkTwo] (0,0) circle (1.25pt);}}
\captionsetup{skip=0pt}
\vspace{-4mm}
\caption{
\textbf{Speed--accuracy trade-off.}
We explore alert filters parametrization for several models on fold 0 and plot their best respective lag--F1@1y configurations.
The Pareto front of our RNN UniverSat S2 dominates for lags $\ge$ 15 days: in this regime, any baseline configuration is both slower and less accurate.
}
\label{fig:pareto-front}
\end{figure}
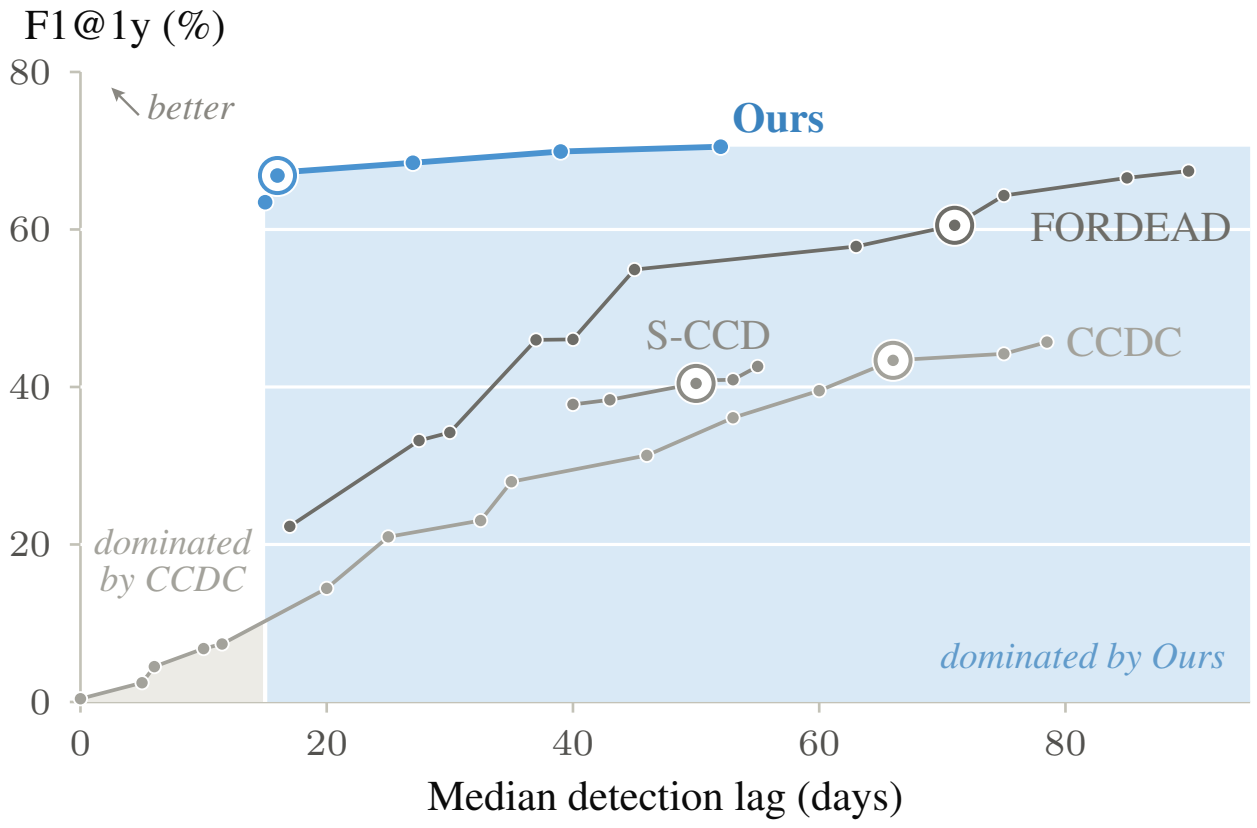
\input{figure/dense_predictions}
\paragraph{Baseline adaptation.}
Most classical detectors require an initial period of undisturbed forest observations for calibration.
Those requiring \LONGHISTORY of disturbance-free history, marked with \textsuperscript{\ddag} in \cref{tab:main_results}, are evaluated on a reduced cohort of \NSITESLONG locations and \NDISTLONG disturbances, compared with \NSITESSCORED locations and \NDISTSCORED disturbances in our standard evaluation, which requires only \WARMUP of history.
All baselines, except for DIST-S1, are evaluated only on their first alert at each location, as subsequent detections would require  recalibrating multiple years later, once the forest has recovered.

\paragraph{Annual disturbance products.}
For reference, we also evaluate two published annual maps: EFDA v2~\cite{vianasoto2025efda} and Hansen GFC~\cite{hansen2013global}.
These products primarily map stand-replacing disturbances at 30\,m resolution using Landsat imagery, whereas our benchmark targets a broader range of disturbances, including thinning and ongoing biotic damage, at \GSDRAW\,m resolution.
Their annual predictions require assumptions about alert dates and class correspondence.
We document these choices in the Appendix and report the resulting scores as indicative comparisons.

\subsection{Forest Disturbance Results}
\label{sec:results}

\paragraph{Faster and more accurate detection.}
Our RNN-based models substantially outperform classical NRT detectors in both detection accuracy and timeliness (\cref{tab:main_results}).
Using frozen UniverSat features from S2, our pipeline improves detection F1 at 60 days by 13.0 percentage points over the strongest baseline, FORDEAD, while reducing the median lag from 
50 to 13 days (47 to 5 days on the disturbances both detect).
Even on raw S2 bands, our RNN surpasses FORDEAD by +7.4 detection F1.
Our approach also achieves a better F1--latency trade-off, extending the Pareto frontier across the tested configurations (\cref{fig:pareto-front}).

\paragraph{Accurate online attribution.}
Beyond detection, our models identify the disturbance agent online, a capability absent from the evaluated classical NRT systems.
Our pipeline achieves its highest attribution mF1 using frozen OlmoEarth features from S2, reaching 56.9\% at two months and 67.6\% at one year (\cref{tab:main_results}).
This substantially exceeds the 29.9\% of the annual EFDA product, although the comparison remains indicative because EFDA uses a different class taxonomy and evaluation setting.

\paragraph{Sensor choice and spatial predictions.}
Our pipeline consistently produces earlier and more accurate alerts from S2 than from S1, despite the higher observation frequency of the latter.
With frozen OlmoEarth features, two-month detection F1 reaches 57.2\% using S2, compared with 35.4\% using S1.
Combining both sensors brings no consistent improvement over S2 alone, although this may differ in regions with poorer optical coverage.
Qualitative examples in \cref{fig:dense-predictions} show that our pipeline produces spatially coherent and semantically consistent predictions despite being supervised at individual pixels.
In particular, our S2-based predictions capture thinning missed by FORDEAD and distinguish disturbance agents, while predictions based on S1 struggle with salvage logging, windthrow, and biotic disturbances.
These examples remain qualitative, without dense ground truth.
\Cref{fig:teaser-a} shows attributed alerts on example time series, the Appendix details an inference example.

\begin{table}[!t]
    \centering
    \caption{\textbf{kNN probing of frozen representations.} Without a trained aggregator, a $k$-nearest-neighbor classifier ranks the encoders similarly to our RNN. GFM native temporal embeddings beat averages of per-image embeddings. Evaluation protocol in the Appendix. Bold: best per group. Shading: close to the best. }
    \label{tab:knn_probing}
    \footnotesize
    \tablenumsetup
    \renewcommand{\arraystretch}{0.92}
    \begin{tabularx}{\columnwidth}{@{}X*{4}{K}}
        \toprule
        Representation & \multicolumn{2}{c}{Detection F1} & \multicolumn{2}{c}{Attrib.\ mF1} \\
        \cmidrule(lr){2-3} \cmidrule(l){4-5}
        & \multicolumn{1}{c}{@60d} & \multicolumn{1}{c}{@1y} & \multicolumn{1}{c}{@60d} & \multicolumn{1}{c}{@1y} \\
        \midrule
        \multicolumn{5}{@{}l}{\grouplabel{Reference (\cref{tab:main_results})}} \\
        \hspace{\groupindent}Best RNN & 58.6\knnnogain & 74.3\knnnogain & 56.5\knnnogain & 67.4\knnnogain \\
        \midrule
        \multicolumn{5}{@{}l}{\grouplabel{Per-image embeddings, averaged over 30 days}} \\
        \hspace{\groupindent}SSL4EO-S12 & \ScoreColor{7.0}{45.7}7.0\knnnogain & \ScoreColor{19.5}{68.5}19.5\knnnogain & \ScoreColor{3.5}{38.0}3.5\knnnogain & \ScoreColor{9.9}{53.3}9.9\knnnogain \\
        \hspace{\groupindent}DOFA & \ScoreColor{9.2}{45.7}9.2\knnnogain & \ScoreColor{23.1}{68.5}23.1\knnnogain & \ScoreColor{5.4}{38.0}5.4\knnnogain & \ScoreColor{13.1}{53.3}13.1\knnnogain \\
        \hspace{\groupindent}Raw S2 bands & \ScoreColor{20.8}{45.7}20.8\knnnogain & \ScoreColor{46.0}{68.5}46.0\knnnogain & \ScoreColor{10.1}{38.0}10.1\knnnogain & \ScoreColor{19.8}{53.3}19.8\knnnogain \\
        \hspace{\groupindent}BetaEarth & \ScoreColor{24.7}{45.7}24.7\knnnogain & \ScoreColor{53.7}{68.5}53.7\knnnogain & \ScoreColor{14.4}{38.0}14.4\knnnogain & \ScoreColor{35.4}{53.3}35.4\knnnogain \\
        \hspace{\groupindent}TerraMind & \ScoreColor{28.4}{45.7}28.4\knnnogain & \ScoreColor{51.0}{68.5}51.0\knnnogain & \ScoreColor{18.8}{38.0}18.8\knnnogain & \ScoreColor{31.1}{53.3}31.1\knnnogain \\
        \hspace{\groupindent}Raw S2 bands + indices & \ScoreColor{30.5}{45.7}30.5\knnnogain & \ScoreColor{54.2}{68.5}54.2\knnnogain & \ScoreColor{17.8}{38.0}17.8\knnnogain & \ScoreColor{28.4}{53.3}28.4\knnnogain \\
        \hspace{\groupindent}SatMAE & \ScoreColor{30.6}{45.7}30.6\knnnogain & \ScoreColor{54.4}{68.5}54.4\knnnogain & \ScoreColor{18.0}{38.0}18.0\knnnogain & \ScoreColor{29.2}{53.3}29.2\knnnogain \\
        \hspace{\groupindent}GCHM & \ScoreColor{34.5}{45.7}34.5\knnnogain & \ScoreColor{56.5}{68.5}56.5\knnnogain & \ScoreColor{22.2}{38.0}22.2\knnnogain & \ScoreColor{38.8}{53.3}38.8\knnnogain \\
        \hspace{\groupindent}UniverSat & \ScoreColor{40.5}{45.7}40.5\knnnogain & \ScoreColor{65.1}{68.5}\textbf{65.1}\knnnogain & \ScoreColor{30.2}{38.0}30.2\knnnogain & \ScoreColor{48.0}{53.3}48.0\knnnogain \\
        \hspace{\groupindent}OlmoEarth & \ScoreColor{42.6}{45.7}\textbf{42.6}\knnnogain & \ScoreColor{62.3}{68.5}62.3\knnnogain & \ScoreColor{33.8}{38.0}\textbf{33.8}\knnnogain & \ScoreColor{49.3}{53.3}\textbf{49.3}\knnnogain \\
        \midrule
        \multicolumn{5}{@{}l}{\grouplabel{Temporal embeddings (+ gain over per-image)}} \\
        \hspace{\groupindent}UniverSat & \ScoreColor{42.1}{45.7}42.1\knngain{1.6} & \ScoreColor{68.5}{68.5}\textbf{68.5}\knngain{3.4} & \ScoreColor{31.5}{38.0}31.5\knngain{1.3} & \ScoreColor{49.0}{53.3}49.0\knngain{1.0} \\
        \hspace{\groupindent}OlmoEarth & \ScoreColor{45.7}{45.7}\textbf{45.7}\knngain{3.1} & \ScoreColor{64.5}{68.5}64.5\knngain{2.2} & \ScoreColor{38.0}{38.0}\textbf{38.0}\knngain{4.2} & \ScoreColor{53.3}{53.3}\textbf{53.3}\knngain{4.0} \\
        \bottomrule
        \end{tabularx}
\end{table}

\subsection{GFM Benchmark}
\label{sec:GFM}
Beyond forest monitoring, \BENCHMARK offers a challenging task for evaluating GFMs.
To minimize the influence of downstream architecture and training choices, we propose a standardized kNN probe that evaluates frozen representations without learning additional parameters.

\paragraph{Agreement with learned probing.}
The kNN and recurrent probes yield remarkably consistent GFM rankings (\cref{tab:knn_probing,tab:main_results}).
Both rank UniverSat and OlmoEarth highest, and SSL4EO-S12 and DOFA lowest.
Among the seven GFMs, rankings differ by at most one position, except for one-year attribution (two positions).
This agreement supports kNN as a simple, reproducible evaluation protocol for \BENCHMARK.
Moreover, using the native temporal encoders of UniverSat and OlmoEarth instead of averaging image embeddings improves all kNN metrics.

\paragraph{Pretraining helps, but not always.}
Frozen OlmoEarth features improve over MLP on raw S2 mostly in attribution, by 11.1 points of mF1 at two months against 4.2 points of detection F1, and cut the median lag from 30 to 10 days, whereas a U-Net trained from scratch yields far worse results (6.2\% mF1).
Yet several GFMs underperform raw spectral features.
For detection, MLP on raw (S2) outperforms SSL4EO-S12, DOFA, BetaEarth, and TerraMind at both horizons with our recurrent pipeline, as do bands augmented with spectral indices under kNN probing (\cref{tab:main_results,tab:knn_probing}).
Attribution rankings differ, suggesting that representations effective for detecting changes are not necessarily best suited to identifying their causes.

\subsection{Ablations}
\label{sec:ablations}
We ablate our main design choices on fold 0 (\cref{tab:ablation}), using the variability of the reference GRU across 10 random seeds to contextualize performance differences.
\begin{itemize}
    \item\textbf{Yearly context.}
Removing the previous-year hidden state from the prediction head substantially reduces attribution mF1, while leaving detection performance nearly unchanged.
This confirms the importance of seasonal comparisons for distinguishing disturbance agents.

\item\textbf{Temporal aggregator.}
We compare our GRU with a long short-term memory (LSTM) network~\cite{hochreiter1997lstm} and the Polynomial Mixer (PoM)~\cite{picard24pom}.
LSTM performs like GRU. PoM improves one-year detection F1 but lowers two-month detection F1 and attribution mF1 at both horizons, and increases lag.

\item\textbf{Spatial context.}
We vary UniverSat's patch size from the default $64\times64$ to $32\times32$ and $128\times128$ pixels.
Smaller patches mainly hurt attribution, reducing two-month mF1 by 1.1 percentage points. Larger patches slightly improve metrics, within the variability of the reference model.

\item\textbf{Spatial generalization.}
To assess spatial generalization under center-pixel supervision, we predict at random offsets of 8 or 24~px.
Results suggest reasonable robustness to 8~px shifts and a slight drop in attribution at 24~px.

\item\textbf{Alert confirmation.}
We remove either the alert counter, keeping a tuned probability threshold for each class, or the whole alert filter, replaced by a fixed decision rule (0.5 for detection, argmax for attribution).
Our reference model already had $\mu_c=1$, so removing the counter only affects attribution.
However, removing the filter altogether significantly hurts detection and attribution.

\end{itemize}

\begin{table}[!t]
    \centering
\caption{%
\textbf{Ablations.} 
We compare to a reference RNN-UniverSat-S2 on fold 0 (mean\,$\pm$\,std of 10 seeds).
\textcolor{TBetter}{Green}, \textcolor{TWorse}{red}: better, worse by over one std; \textbf{bold}: over two.
\textit{Retrained}: we train the model once.
\textit{Inference}: mean of the inference on the 10 seed models.}
    \label{tab:ablation}
    \footnotesize
    \tablenumsetup\ablsetup
    \renewcommand{\arraystretch}{0.92}
    \AblSeedStd{1.20}{1.44}{1.09}{1.39}{1.91}
    \setlength{\groupindent}{\frozenindent}
    \begin{tabularx}{\columnwidth}{>{\hspace{-\tabcolsep}}X*{4}{V}D}
        \toprule
        Variant & \multicolumn{2}{c}{Detection F1} & \multicolumn{2}{c}{Attrib.\ mF1} & \multicolumn{1}{c}{Lag (d)} \\
        \cmidrule(lr){2-3} \cmidrule(lr){4-5} \cmidrule(l){6-6}
        & \multicolumn{1}{c}{@60d} & \multicolumn{1}{c}{@1y} & \multicolumn{1}{c}{@60d} & \multicolumn{1}{c}{@1y} & \multicolumn{1}{c}{@1y} \\
        \midrule
        \AblRefSeeds{Reference (10 seeds)}{52.85}{69.43}{57.71}{67.68}{23.9}
        \ablrule
        \AblRow{\ablfrom{ret}No previous-year state}{51.99}{70.10}{54.22}{65.10}{24}
        \ablrule
        \AblRow{LSTM aggregator~\cite{hochreiter1997lstm}}{51.22}{69.06}{56.78}{67.91}{25}
        \AblRow{PoM aggregator~\cite{picard24pom}}{49.88}{73.92}{56.11}{66.84}{35}
        \ablrule
        \AblRow{Input 32\texttimes32\,px}{54.10}{69.10}{56.61}{66.87}{25}
        \AblRow{\ablto{ret}Input 128\texttimes128\,px}{53.83}{70.41}{58.27}{68.50}{25}
        \ablrule
        \AblRow{\ablfrom{inf}8\,px off center}{52.73}{69.42}{57.19}{67.46}{23.15}
        \AblRow{24\,px off center}{53.07}{68.99}{56.62}{65.91}{22.70}
        \ablrule
        \AblRow{No alert counter}{52.85}{69.43}{55.98}{65.19}{23.90}
        \AblRow{\ablto{inf}No alert filter}{43.75}{62.51}{46.75}{55.54}{24.40}
        \bottomrule
    \end{tabularx}%
    \ablbracket{ret}{\textit{retrained}}%
    \ablbracket{inf}{\textit{inference}}%
\end{table}

\section{Conclusion}
\label{sec:conclusion}

We introduced \BENCHMARK, the first open benchmark for joint online detection and attribution of forest disturbances, addressing a critical need for timely and actionable forest monitoring.
We proposed a simple deep-learning pipeline that detected disturbances earlier and more accurately than all NRT detectors tested, while also identifying their causes.
\BENCHMARK also provides a challenging, lightweight testbed for GFM representations; we recommend two-month kNN attribution mF1 as a standard score.
While \BENCHMARK supports the development and evaluation of forest disturbance monitoring models, our sampling over-represents disturbed forests, potentially affecting model calibration and introducing biases in performance estimates. Our metrics should therefore not be interpreted as \emph{map-level} performance estimates~\cite{olofsson2014good} (see Appendix).
We hope this work brings online forest disturbance monitoring to the attention of the computer vision and Earth observation communities, and fosters further research on real-time forest monitoring.

\section*{Acknowledgments}
This project is funded by the EU Horizon Europe program under Grant Agreement No 101131841 (Embed2Scale). Additional funding for Embed2Scale has been provided by the Swiss State Secretariat for Education, Research and Innovation (SERI) and UK Research and Innovation (UKRI).

\section*{LLM Usage Statement}
We used LLMs from Anthropic (Opus 5.5), OpenAI (Sol 6/6.1) and DeepSeek (DeepSeek 4.1 Flash) to help implement and run experiments, reformulate ideas, create figures and proofread the paper. They did not contribute to the ideas, design and analysis of the paper.
The authors retain full responsibility for the submitted content.

{
    \small
    \bibliographystyle{ieeenat_fullname}
    \bibliography{main}
}

\newcommand{\AppendixSetup}{%
  \setcounter{section}{0}
  \setcounter{figure}{0}
  \setcounter{table}{0}
  \renewcommand*{\theHsection}{appendix.\the\value{section}}
  \renewcommand*{\theHfigure}{appendix.\the\value{figure}}
  \renewcommand*{\theHtable}{appendix.\the\value{table}}
  \renewcommand\thefigure{A\arabic{figure}}
  \renewcommand\thetable{A\arabic{table}}
  \renewcommand{\theHfigure}{A\arabic{figure}}
  \renewcommand{\theHtable}{A\arabic{table}}
  \renewcommand\thesection{\Alph{section}}
}

\AppendixSetup
\clearpage
\setcounter{page}{1}
\maketitlesupplementary

\begingroup
\makeatletter
\def\numberline#1\hskip -1em.{\hb@xt@\@tempdima{#1.\hfil}}%
\patchcmd{\l@section}{\addvspace{1.0em \@plus\p@}}{\addvspace{0.2em \@plus\p@}}{}{}%
\setcounter{tocdepth}{-1}%
\tableofcontents
\endgroup
\addtocontents{toc}{\protect\setcounter{tocdepth}{2}}

\section{Benchmark Details}
\label{sec:suppl-dataset}
This section extends the main paper's benchmark description. We compare \BENCHMARK with \DISFOR (\cref{sec:suppl-disfor}), then document the annotations (\cref{sec:suppl-annotations}), the class mapping (\cref{sec:suppl-label-codes}) and the spatial distribution of the locations (\cref{sec:suppl-locations}). We describe the imagery (\cref{sec:suppl-observations}) and the released forest mask (\cref{sec:suppl-forest-mask}), then the fold construction (\cref{sec:suppl-folds}) and the evaluation cohorts (\cref{sec:suppl-metrics}).

\begin{table*}[t]
\centering
\caption{\textbf{From \DISFOR to \BENCHMARK.} \DISFOR release 0.1.0 supplies expert annotations and S2 time series without a defined task or metric. \BENCHMARK adds S1, larger patches, refined annotations, an online task and protocol, and benchmarked methods. \DISFOR counts use the public release.}
\label{tab:disfor-vs-ofada}
\tablesetup
\begin{tabular*}{\textwidth}{@{}l@{\extracolsep{\fill}}p{0.30\textwidth}p{0.44\textwidth}@{}}
\toprule
 & \hdr{\DISFOR~\cite{viehweger2026disfor}} & \hdr{\BENCHMARK (ours)} \\
\midrule
\multicolumn{3}{@{}l}{\grouplabel{Annotations}} \\
Locations & \NSITESDISFOR & \NSITES, after merging \NDUPLOC duplicates \\
Disturbances & \NDISTDISFOR, in \NCODESDISTDISFOR codes & \NDIST, in \NCLASSES classes; \NDISTCHANGED re-dated or re-coded \\
\midrule
\multicolumn{3}{@{}l}{\grouplabel{Images}} \\
Sensors & S2 & S1 and S2 \\
Image size & pixel time series and $32\times32$\,px chips & \PATCHPX patches (\PATCHKM) \\
S2 bands & 10, resampled to 10\,m & 12 at native resolution, and the scene classification layer \\
S2 images & \NACQSTWODISFORMIO~M acquisitions & \NACQSTWOMIO~M acquisitions, \NOBSSTWOMIO~M with bands \\
S1 images & -- & \NOBSSONEMIO~M, VV and VH \\
Forest layers & -- & 5 tree and forest layers per patch \\
\midrule
\multicolumn{3}{@{}l}{\grouplabel{Protocol}} \\
Task & -- & online detection and attribution \\
Evaluation split & one 90/10 train/validation split & \NFOLDS-fold spatial cross-validation, no pixel shared between folds \\
Metrics & -- & detection F1, attribution macro F1, detection lag, at \HORIZONSHORT and \HORIZONLONG \\
\midrule
\multicolumn{3}{@{}l}{\grouplabel{Benchmark}} \\
Benchmarked methods & -- & 12 detection baselines, 4 published disturbance products \\
Our models & -- & online pipeline with an RNN-based, cross-attention or moment-based aggregator, on an MLP or a U-Net trained from scratch on raw bands, or on 8 frozen pretrained encoders; $k$-nearest-neighbor probe \\
\bottomrule
\end{tabular*}
\end{table*}

\subsection{Comparison with \DISFOR}
\label{sec:suppl-disfor}
\BENCHMARK is not a mere deployment of existing models on off-the-shelf \DISFOR dataset. 
In order to clarify how this work departs from the public release of \DISFOR, we compare the two in \cref{tab:disfor-vs-ofada} and further detail our benchmark construction in the following subsections.

\subsection{Annotation Process and Refinement}
\label{sec:suppl-annotations}
\DISFOR experts dated each disturbance on the S2 time series of its location, with cloudy, hazy and snowy images masked out~\cite{viehweger2026disfor}. An annotated date therefore indicates the first cloud-free S2 image on which the interpreter was confident of the change, rather than the true disturbance date. The disturbance may have occurred at any time since the preceding cloud-free image, and S1, which sees through clouds, may observe it earlier. Dates are most precise for windthrow caused by a known storm, which the experts checked against the storm date~\cite{viehweger2026disfor}.
This uncertainty is why our metrics accept alerts shortly before the annotated start (\cref{sec:suppl-metrics}).

\input{figure/re-annotation}

\input{figure/suppl_label_codes}

We refined the \DISFOR annotations in three ways. First, \NDUPLOC locations duplicated another within 5\,m, and \NDUPCONFLICT of these pairs carried conflicting annotations; we merged each pair and resolved the conflicts manually. Second, the original dates were conservative: disturbances were often dated a few cloud-free images after they had become visible. Third, because snow and haze were masked, many winter disturbances in northern Europe were dated only in spring, although they are visible on snow-covered images (\cref{fig:reannotation}). An expert interpreter therefore re-annotated the time series without masking cloudy or snowy images, focusing on disturbance timing. This changed \NDISTCHANGED of the \NDIST disturbances (\NDISTCHANGEDPCT): \NDISTEARLIER moved earlier by a median of \NDAYSEARLIERMED days, \NDISTLATER moved later, and \NDISTRECODED received a different code. The re-annotation also added \NDISTADDED disturbances. We counted these changes by pairing each disturbance with the original disturbance at the same location closest in date, up to 400 days apart. These counts include the conflicts resolved when merging duplicates.

\subsection{From \DISFOR Codes to Our Classes}
\label{sec:suppl-label-codes}
\Cref{fig:suppl-label-codes} shows how we map \DISFOR codes to \NCLASSES benchmark classes. The three salvage-logging codes, for biotic, abiotic and unspecified prior disturbances, form Salvage. Bark beetle, gypsy moth and unspecified biotic decline form Biotic because all show gradual loss of forest vitality and two are rarely annotated. Regrowth maps to no disturbance. Forestry mulching removes understory or non-forest vegetation and leaves the canopy intact, so it is outside the detection target. The three codes in our data without an agent label are generic disturbance, drought and flood. We describe their treatment below.

Generic disturbance, drought, and flood lie outside \BENCHMARK's disturbance classes. 
Because these disturbances alter the forest without a matching target class, our benchmark scoring stops immediately before the first such disturbance at each affected location. This truncates scoring at \NSITESSTOPPED locations and excludes \NDISTSTOPPED of the \NDIST benchmark disturbances. The training loss also excludes dates from the onset of an unattributable disturbance until the next disturbance in a benchmark class.

\begin{figure*}[t]
    \centering
\input{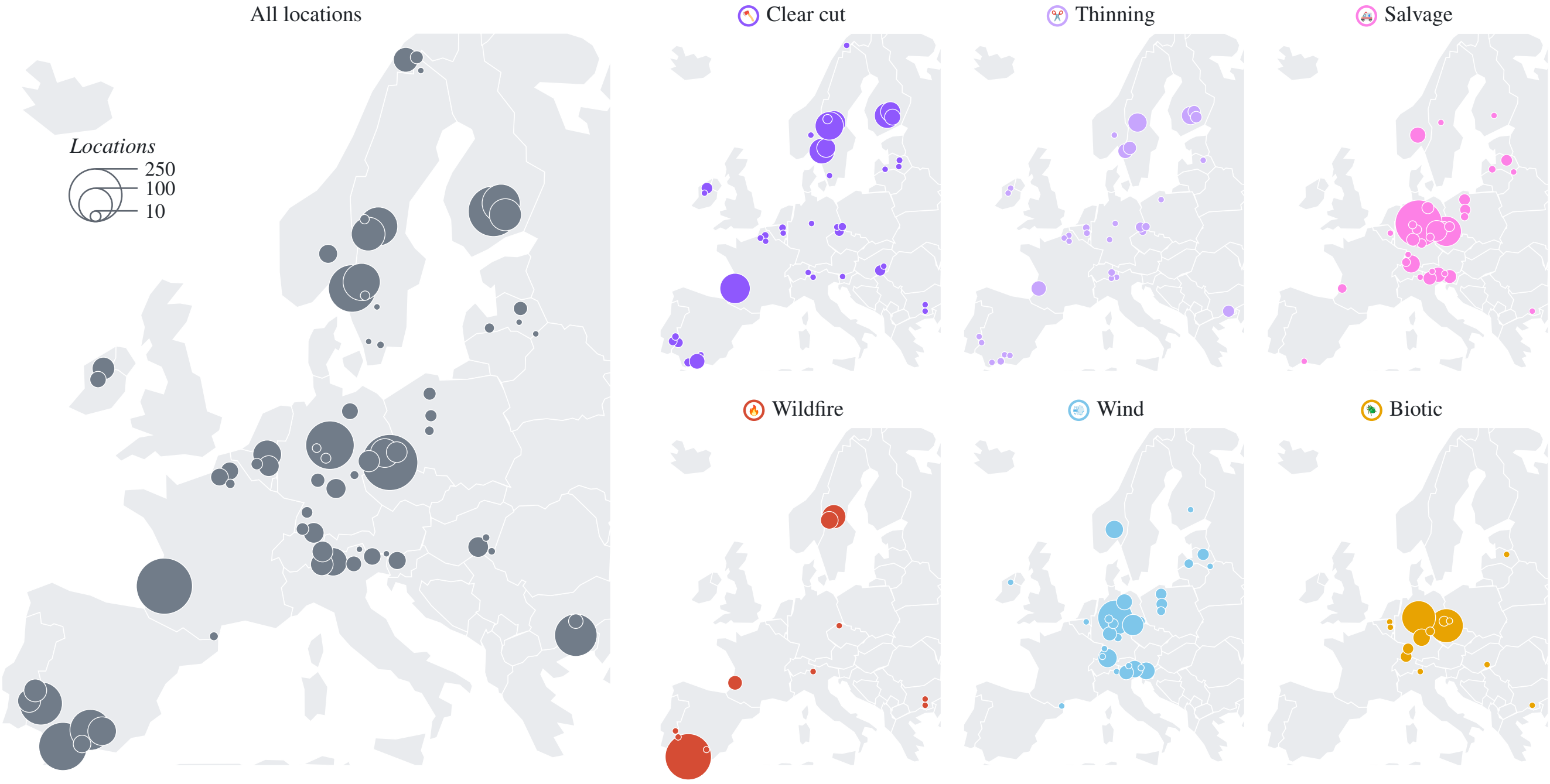}
    \caption{\textbf{Geographic distribution by disturbance class.} All \NSITES locations are shown at left, and locations with at least one event of the indicated class at right. Disc area counts nearby locations on a common scale. Wildfire is concentrated in Spain, Biotic and Salvage in Germany and Czechia, and Clear cut and Thinning in Sweden and Finland.}
    \label{fig:suppl-spatial-distribution}
\end{figure*}

\subsection{Spatial Distribution}
\label{sec:suppl-locations}
\Cref{fig:suppl-spatial-distribution} maps the \NSITES locations, which follow the three \DISFOR sampling campaigns~\cite{viehweger2026disfor}. The first sampled known wildfire, windthrow and bark beetle damage polygons in Germany, Sweden and Spain. The second sampled 13 S2 tiles across Europe's biogeographic regions, and the third sampled windthrow from 12 mapped storms. These designs cluster the locations and concentrate each class geographically. About two thirds of Wildfire disturbances come from a single fire in southern Spain. Most Biotic and Salvage disturbances occur in Germany and Czechia, and most Clear cut and Thinning disturbances occur in Sweden and Finland.

\subsection{Satellite Observations}
\label{sec:suppl-observations}
\paragraph{Sources and bands.} We obtain S2 Level-2A imagery from an academic SpatioTemporal Asset Catalog (STAC) mirror of the Copernicus Data Space Ecosystem archive. S2 patches retain native resolutions: B02, B03, B04 and B08 at 10\,m ($252\times252$\,px), B05, B06, B07, B8A, B11 and B12 at 20\,m ($126\times126$\,px), and B01 and B09 at 60\,m ($42\times42$\,px). We also retain the 20\,m scene classification layer (SCL). Each grid covers the same \PATCHKM footprint. Its side is an integer number of pixels at all resolutions, so the 20 and 60\,m grids align with the 10\,m grid by upsampling by factors of 2 and 6. We obtain Sentinel-1 (S1) ground-range-detected VV and VH backscatter from Google Earth Engine~\cite{gorelick2017google}, terrain-corrected and resampled onto the patch's 10\,m S2 grid in decibels. We keep all ascending and descending acquisitions, with a median of 4 relative orbits per location. For acquisitions from the same sensor on the same date, the data loader uses the lowest relative orbit number.

\paragraph{Cloud filter.} 
We download the SCL for every S2 acquisition covering the spatial and temporal extent of our dataset, but only download the spectral bands for observations where we consider the annotated pixel to be potentially cloud-free.
We retain spectral bands if medium- or high-probability clouds and thin cirrus cover at most 50\% of the patch, or if all $3\times3$ SCL pixels around the annotation are clear of these classes. 
For other acquisitions, we still keep the SCL alone to record the acquisition. 
Of \NACQSTWO total S2 acquisitions, \NOBSSTWO were retained as cloud-free based on our filtering rules.
The models use all of them without additional filtering.

\begin{figure*}[t]
    \centering
\input{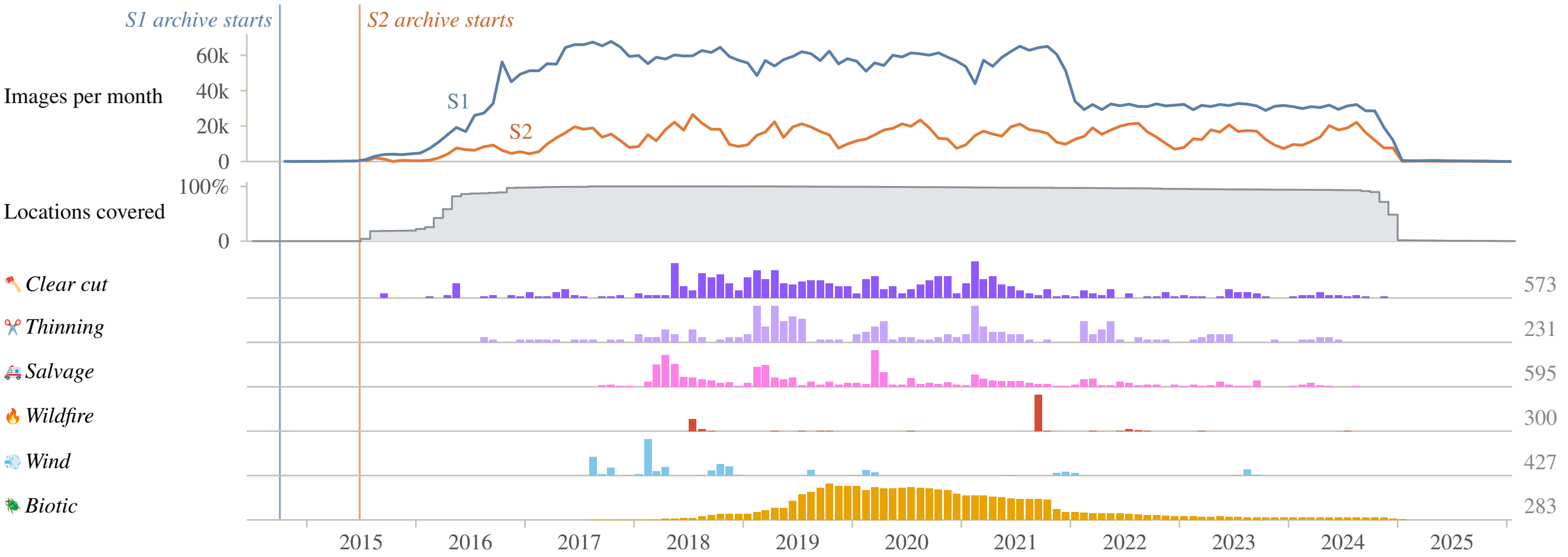}
    \caption{\textbf{Observation coverage and disturbance timing.} From 2017 to mid-2024, at least \PCTSITESCOVERED of locations have both S1 and S2 coverage, and \PCTDISTPEAKYEARS of disturbances begin in 2018--2021. Coverage is the share of \NSITES locations whose series spans each month. Disturbance rows count monthly starts, or ongoing segments for Biotic, and scale to their own peaks.}
    \label{fig:suppl-temporal-distribution}
\end{figure*}

\paragraph{History.} Where the official Sentinel archives permit, each downloaded times series spans at least \CONTEXTBEFORE before the first disturbance and \CONTEXTAFTER after the last. Disturbances before mid-2017 have shorter histories because the S1 and S2 archives begin in October 2014 and June 2015, respectively. The S2 archive limit affects \NSITESARCHIVEHIST locations. Our imagery ends at the end of 2025. In addition, \NSITESSHORTHIST locations have less S2 history than this rule asks although older images exist, by a median of \NDAYSSHORTHISTMED days: for \NSITESSHORTHISTREANNOT of them, the re-annotation shifted the first disturbance earlier after the images were downloaded. Only \NSITESSHORTAFTER locations have less than a year of imagery after the last disturbance. Compared with the \DISFOR S2 series, ours extend farther at \NSITESEXTDISFOR locations and start later or end earlier at \NSITESSHORTERDISFOR locations. \Cref{fig:suppl-temporal-distribution} shows observation and disturbance timing.

\usetikzlibrary{calc}
\begin{figure*}[t]
    \centering
\input{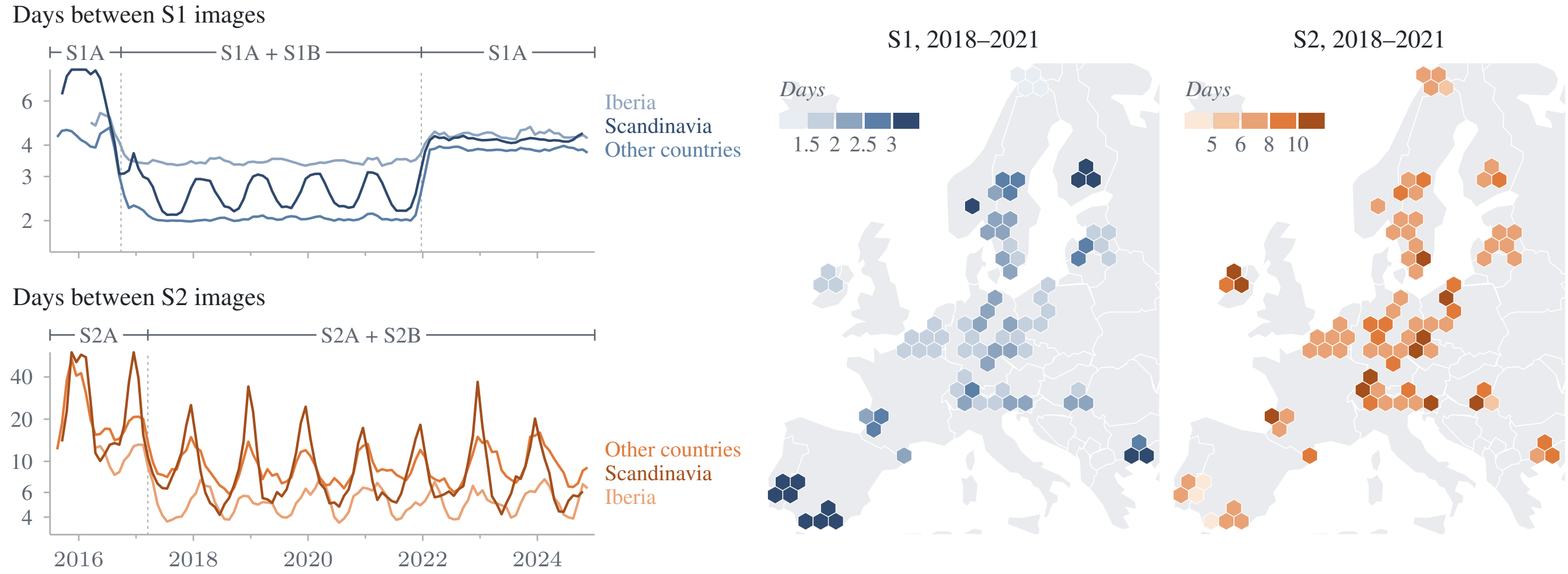}
    \caption{\textbf{Revisit intervals by region and sensor.} S2 revisits are shortest in Iberia, where the cloud filter retains most acquisitions, and long in Scandinavian winters. S1 can image through clouds and revisits Iberia least often. Left, 3-month moving means of days between images in Iberia (Spain and Portugal), Scandinavia (Norway, Sweden and Finland), and other countries. Right, means by hexagon (about 120\,km wide) in 2018--2021, when both satellites of each mission were in orbit. S2 counts clear images only.}
    \label{fig:suppl-revisits}
\end{figure*}

\paragraph{Revisits.} \Cref{fig:suppl-revisits} separates the effects of the satellite constellation, season and S2 cloud filtering. Between 2018 and 2021, both satellites of each mission were in orbit. S2 acquired images every 2.6 to 3.3 days in all three regions. The cloud filter retained bands in 64\% of acquisitions in Spain and Portugal, yielding a mean revisit of 5.1 days. In Scandinavia (Norway, Sweden and Finland), 35\% retained bands, with a revisit of 7.3 days. Elsewhere, 39\% retained bands, with a revisit of 8.5 days. Winter also reduced acquisition frequency in Scandinavia. In December, the mean interval was 11.6 days between acquisitions and 47 days between images with bands. S1 acquires through clouds, with mean revisits of 3.4 days in Spain and Portugal, 2.6 in Scandinavia and 2.0 elsewhere. The S1 revisit shortened from 4.8 to 2.4 days when Sentinel-1B images entered the archive in September 2016, then lengthened to 4.1 days after the last such image in December 2021. The S2 revisit dropped from 16.7 to 7.2 days with the first Sentinel-2B images in March 2017.

\subsection{Forest Mask}
\label{sec:suppl-forest-mask}
We provide, aligned with each $252\times252$\,px grid at each location of our dataset, static tree and forest layers aligned with its 10\,m grid: the Dominant Leaf Type 2018~\cite{eea2024dlt}, the Tree Cover Density 2012 and 2015~\cite{eea2018tcd2012,eea2018tcd2015} from the Copernicus Land Monitoring Service, and the forest masks of EFDA v2 and v3~\cite{vianasoto2025efda}. 
When making spatially dense predictions, we consider a forest mask assembled from these products: a pixel is considered forest if Dominant Leaf Type 2018 classifies it as broadleaved or coniferous, if its Tree Cover Density 2015 is at least 1\%, or if EFDA v2 marks it as forest. This union defines a treed mask rather than a land-use forest definition such as the FAO standard. 
This mask is only used to gray out non-forest pixels in our spatially-dense predictions, it never removes a location from training or scoring.

\begin{figure}[t]
    \centering
\input{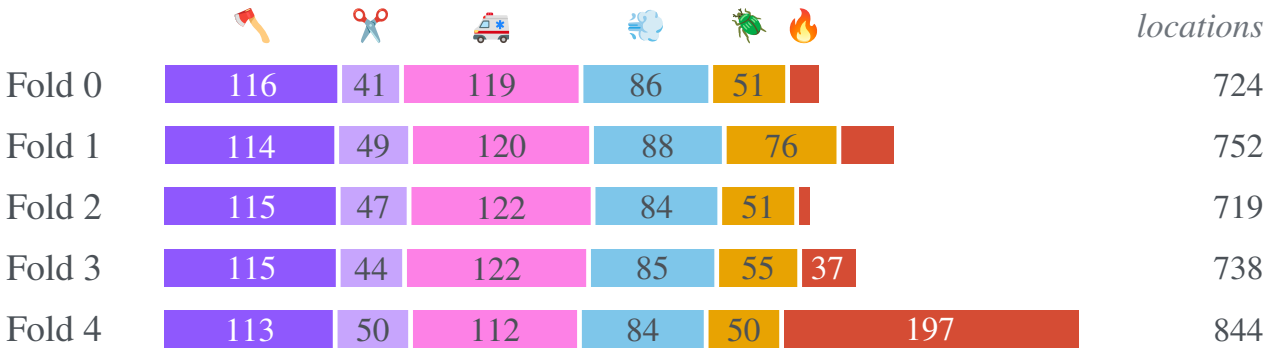}
    \caption{\textbf{Class distribution across folds.} Bars depict the disturbance-class composition of each validation fold (\NDIST total). A single fire accounts for roughly two thirds of Wildfire disturbances, and one group of neighboring locations accounts for a fifth of Biotic disturbances; neither can be divided across folds.}
    \label{fig:suppl-cv-splits}
\end{figure}

\subsection{Cross-Validation Folds}
\label{sec:suppl-folds}
We replace the single \DISFOR split with \NFOLDS cross-validation folds. 
The original split has \NSITESDISFORVAL validation locations, of which \NSITESDISFORVALLEAK overlap a training patch at our \PATCHKMRAW\,km patch size. It also includes just \NDISTDISFORVALWILDFIRE of our \NDISTWILDFIRE Wildfire disturbances, too few for a stable score.
To prevent pixel leakage and keep related events together, we form connected components by linking locations with $252\times252$\,px patches overlapping by one pixel or more, locations in the same \DISFOR damage polygon or storm, and locations within 5\,km with the same class and date. 
The latter links fires or storms recorded as multiple polygons but happening on the same date.
We then assign these groups to our 5 folds in a greedy fashion, balancing locations, disturbance counts per class and the number of groups containing each class. 
In our final 5-fold split, wildfire remains imbalanced because two thirds of the fire annotations from \DISFOR come from the same fire even in September 2021 in Southern Spain. 
Biotic also shows a slight over-represented in Fold~1, for similar reasons. 
\Cref{fig:suppl-cv-splits} shows the class distributions across our folds.

\subsection{Evaluation Cohorts}
\label{sec:suppl-metrics}

\paragraph{Evaluation cohorts.}
The default evaluator excludes locations disturbed within the first calendar year of S2 observations. The RNN exports dense predictions only after 1.5 years of context. This warm-up limits which alerts are available, but it excludes no further disturbance from scoring. However, eight of the twelve baselines require two years of undisturbed history, which removes \NDISTLONGEXCL scored disturbances, including \NDISTLONGEXCLWIND Wind and \NDISTLONGEXCLSALVAGE Salvage disturbances. These two classes account for \PCTLONGEXCLWINDSALVAGE of the removals. Their shares fall from \PCTSCOREDWIND to \PCTLONGWIND for Wind and from \PCTSCOREDSALVAGE to \PCTLONGSALVAGE for Salvage.

\paragraph{Early matching allowance.}
Early matches are detection alerts issued before the annotated onset. The default window opens at the later of the preceding cloud-free S2 observation and onset minus \WINDOWB, accounting for uncertainty in visually dated onset. \Cref{sec:suppl-sensitivity} tests how the scores depend on the cohort and on this window.

\section{Models and Baselines}
\label{sec:suppl-models}

This section further describes the implementation details of the benchmarked models. We describe our interval-based temporal aggregators (\cref{sec:sup_tagg}) and the kNN probing protocol (\cref{sec:suppl-knn}), then the image encoders (\cref{sec:suppl-encoders}) and the baselines (\cref{sec:suppl-baselines}). Finally, we detail how we score published disturbance products (\cref{sec:suppl-products}).

\subsection{Interval-Based Temporal Aggregators}
\label{sec:sup_tagg}
We evaluate two alternatives to recurrent neural network (RNN) aggregation. We first define the two observation intervals they share, then describe the moment-based and cross-attention aggregators and their training setup. \Cref{sec:suppl-results} compares them with the RNN.

\begin{figure*}[t]
    \centering
    \begingroup \input{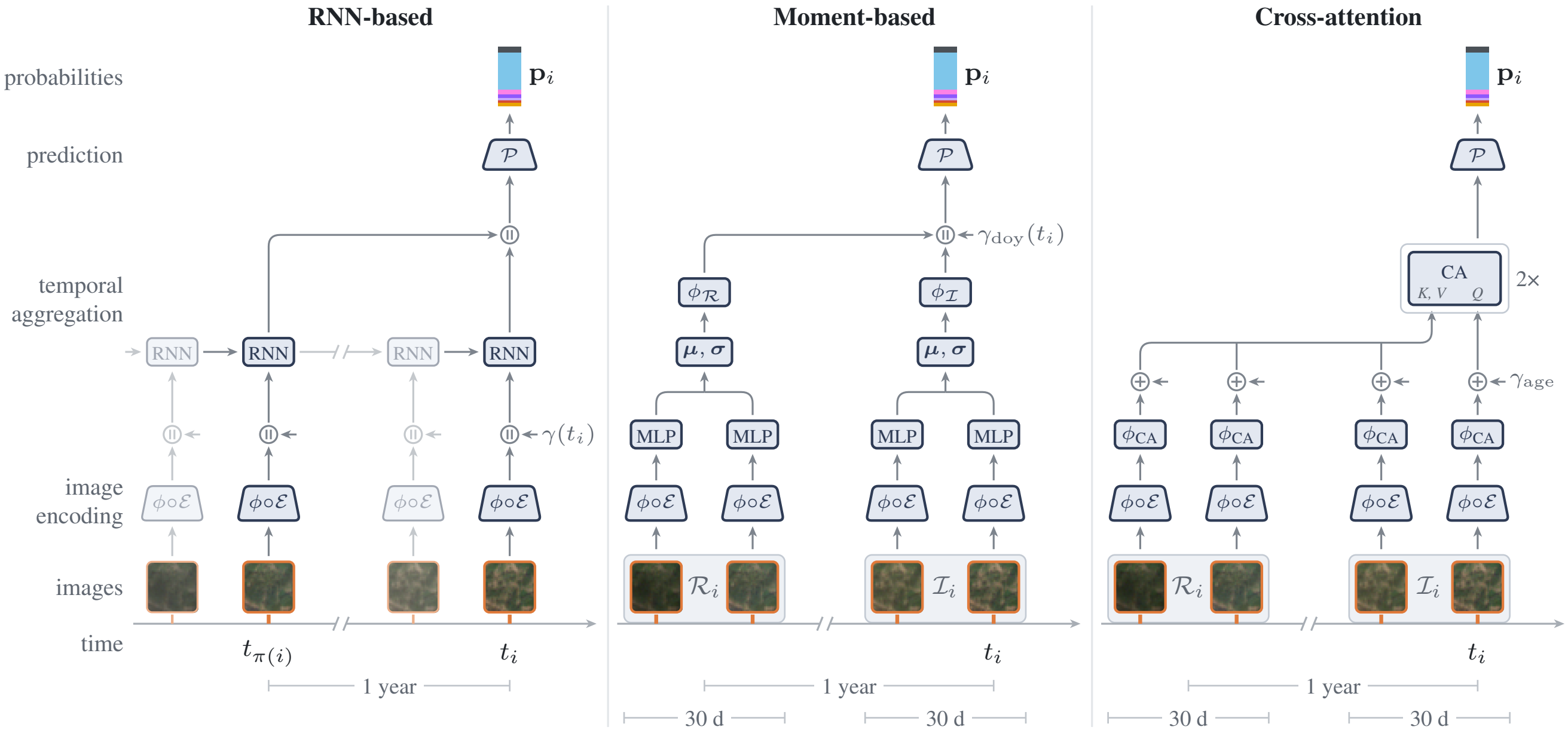}\endgroup
    \caption{\textbf{Temporal aggregators.} To predict $\mathbf{p}_i$ at $t_i$, all three compare recent observations with the same season one year earlier. The RNN updates a hidden state as observations arrive. The other models use two 30-day windows, recent $\mathcal{I}_i$ ending at $t_i$ and historical $\mathcal{R}_i$ one year earlier. The moment model compares feature means and standard deviations, while the observation at $t_i$ queries other observations in $\mathcal{I}_i \cup \mathcal{R}_i$ under cross-attention.}
    \label{fig:aggregators}
\end{figure*}

\paragraph{Observation intervals.} To encode the current observation, both interval-based models compare recent features with features from the same season one year earlier.
Inspired by DIST-ALERT~\cite{pickens2025distalertrapid}, these models collect observations from the preceding 30 days and a 30-day reference window centered one year before the query date.
At date $t_i$, the two observation sets are
\begin{equation}
\label{eq:interval-windows}
\begin{aligned}
\mathcal{I}_i &= \{j : t_i - 30 < t_j \le t_i\}, \\
\mathcal{R}_i &= \{j : |t_j - (t_i - 365)| \le 15\},
\end{aligned}
\end{equation}
with dates in days. Both intervals consist solely of observations already available at $t_i$.
We illustrate the two formulations of $\mathcal{T}$ alongside the RNN in \cref{fig:aggregators}. Both operate on image features $\mathbf{f}_j$, but their date encoding differs from the $\gamma$ used in the Method section: the moment-based model uses the day of the year, whereas the cross-attention model uses the age of each observation relative to the query date.

\paragraph{Moment-based aggregator.}
An MLP maps each observation to a 64-dimensional embedding. The aggregator pools these embeddings separately over the recent and historical intervals, computing mean and standard deviation; when several sensors are used, their statistics are concatenated.
Interval-specific linear projections $\phi_{\mathcal{I}}$ and $\phi_{\mathcal{R}}$ transform each set of statistics into a 64-dimensional embedding:
\begin{equation}
\label{eq:interval-moments}
\mathbf{h}_i = \phi_{\mathcal{I}}\big(
\boldsymbol{\mu}_{\mathcal{I}_i} \mathbin{\Vert} \boldsymbol{\sigma}_{\mathcal{I}_i}
\big) \mathbin{\Vert}
\phi_{\mathcal{R}}\big(
\boldsymbol{\mu}_{\mathcal{R}_i} \mathbin{\Vert} \boldsymbol{\sigma}_{\mathcal{R}_i}
\big),
\end{equation}
where $\boldsymbol{\mu}_{\mathcal{A}}$ and $\boldsymbol{\sigma}_{\mathcal{A}}$ denote the feature-wise mean and standard deviation over observations indexed by $\mathcal{A}$.
The prediction head takes $\mathbf{h}_i \mathbin{\Vert} \gamma_{\text{doy}}(t_i)$, where $\gamma_{\text{doy}}$ encodes the day of the year with eight sine--cosine pairs whose periods are logarithmically spaced from 15 days to one year.

\paragraph{Cross-attention aggregator.}
The aggregator compares the current observation with individual observations drawn from both intervals.
Each feature is projected to the attention width of 128 via a linear projection $\phi_{\text{CA}}$ and augmented with an age encoding relative to the query date, $\mathbf{z}_j = \phi_{\text{CA}}(\mathbf{f}_j) + \gamma_{\text{age}}(t_i - t_j)$, where $\gamma_{\text{age}}$ has 64 sine--cosine pairs with a maximum period of  two years.
We gather the observations from both intervals and all sensors into $\mathbf{Z}_i$, excluding the query observation itself, so that $\mathbf{Z}_i$ stacks $\mathbf{z}_j$ for $j \in (\mathcal{I}_i \cup \mathcal{R}_i) \setminus \{i\}$.
Two multi-head cross-attention (CA) blocks, each with 8 heads, update a query initialized from the current observation:
\begin{equation}
\label{eq:interval-attention}
\begin{aligned}
\mathbf{q}_i^{(0)} &= \phi_{\text{CA}}(\mathbf{f}_i) + \gamma_{\text{age}}(0), \\
\mathbf{q}_i^{(\ell)} &= \operatorname{CA}_{\ell}\big(\mathbf{q}_i^{(\ell-1)},\, \mathbf{Z}_i\big),
\quad \ell \in \{1,2\}, \\
\mathbf{h}_i &= \mathbf{q}_i^{(2)}.
\end{aligned}
\end{equation}
In each block, linear projections of the query produce the attention queries, while projections of $\mathbf{Z}_i$ yield the keys and values.
An expansion factor of 1 in each feed-forward network (FFN) limits parameter count and curbs overfitting. The final embedding is forwarded to the prediction head.

\paragraph{Experimental setup.}
Both interval-based aggregators use AdamW, a learning rate of $10^{-4}$, and stochastic weight averaging (SWA) over the final five epochs, as in the RNN experiments. We increase weight decay to $10^{-1}$ for the interval models.

For each sampled query date, the training target is the disturbance class. The model receives all observations from the preceding 30 days and from a 30-day window centered one year earlier. We require at least one other observation in the recent window and at least one in the prior-year window, pooling available observations across input sensors. We sample eligible queries with weights proportional to $f_c^{-1/2}$, where $f_c$ counts eligible training observations of class $c$.

At validation and test time, the model processes one date at a time; the earliest alert it can issue is after 1 year and 15 days.

\subsection{kNN Probing Protocol}
\label{sec:suppl-knn}
Alongside the trained pipeline, we evaluate the encoder features with a probe that requires no parameter fitting or optimizer settings. In this subsection, we describe the implementation of our $k$-NN probing protocol.

\paragraph{Features.} The probe represents change at $t_i$ as the recent mean feature minus the prior-year mean feature. For each encoder, the output token at the location of interest is extracted independently for each image. The recent mean is computed by averaging features over the preceding 30 days, and the prior-year mean by averaging them over a 30-day interval centered on the same date one year earlier. For encoders that embed time series directly, we additionally use the difference between their embeddings of the two windows.

\paragraph{Reference bank.} Each training date receives the annotated disturbance class for 180 days after the end of a disturbance, and throughout the annotated interval for biotic disturbances. All other dates receive class $0$. This yields \KNNBANKMIN to \KNNBANKMAX million labeled training dates, depending on the fold.

\paragraph{Classification and alerts.} Features are classified by exact $k$-nearest-neighbor search under cosine distance with uniform votes. Detection uses the binary argmax and attribution the multiclass argmax. Each of these predictions feeds a counter that increases by one on a positive date and decreases by one otherwise, never below zero. An alert is issued when the counter reaches a fixed confirmation threshold of 3, the same for every class and fold.

\paragraph{Selection of $k$.} For each evaluation fold, we select $k \in \{1, 3, 5, 10, 25, 50\}$ on the next fold using a bank built from the three remaining folds, maximizing attribution macro F1 at \HORIZONLONG and breaking ties toward smaller $k$. We then rebuild the bank from all four non-evaluation folds and predict the evaluation fold. Counts are pooled over the \NFOLDS folds on the same \NSITESSCORED locations, as for our models.

\subsection{Image Encoders}
\label{sec:suppl-encoders}
\Cref{tab:suppl-model-metadata} reports the settings of our pretrained image encoders. We also describe the two raw-band encoders we train from scratch, an MLP and a U-Net.

\paragraph{MLP on raw bands.}
The multilayer perceptron (MLP) variant processes only the central pixel of each acquisition, without spatial context. A linear layer maps the raw bands to a 32-dimensional feature vector. The S2 bands-plus-indices variant appends the normalized difference vegetation, moisture and water indices (NDVI, NDMI and NDWI) before this projection. The GRU temporal aggregator then processes the sequence nonlinearly, and a prediction MLP follows, as described in the main paper; all components train jointly from scratch.

\paragraph{U-Net on raw bands.}
The U-Net encodes each $64\times64$ S2 acquisition independently. Three encoder stages use 16, 32 and 64 channels, with $2\times2$ max-pooling between stages and a 128-channel bottleneck. Each stage contains two $3\times3$ convolutions, each followed by single-group normalization and ReLU. Three decoder stages use $2\times2$ transposed convolutions and concatenated encoder skip connections. A final $1\times1$ convolution produces 32-dimensional features; only the central pixel feeds the GRU and prediction MLP. The full model trains from scratch, and normalization operates within each acquisition to prevent information leakage across dates.

\begin{table*}[t]
    \centering
    \caption{\textbf{Pretrained image encoders.} We list architecture, modality, temporal handling, input window, output-token spacing, feature dimension, inference batch size and implementation. Windows and token spacing use the \GSDRAW\,m DISFOR grid. Encoders are frozen, and downstream models use the output cell at the monitored location.}
    \label{tab:suppl-model-metadata}
    \tablesetup
    \scriptsize
    \setlength{\tabcolsep}{3pt}
    \begin{tabular*}{\textwidth}{@{\extracolsep{\fill}}lcccccccp{3.9cm}}
        \toprule
        \hdr{Model} & \hdr{Family} & \hdr{Modality} & \hdr{Temporal} & \hdr{Input patch} & \hdr{Output patch} & \hdr{Dim.} & \hdr{Batch} & \hdr{Other} \\
        \midrule
        SSL4EO-S12 & CNN (ResNet-50) & S2 & frame & $224^2$ (2.2\,km) & $7^2$ (320\,m) & 2048 & 64 &\\[1pt]
        DOFA & ViT-B/16 & S2 & frame & $224^2$ (2.2\,km) & $14^2$ (160\,m) & 768 & 64 & \\[1pt]
        BetaEarth & ViT (SegFormer) & S1, S2 & frame + DoY & $224^2$ (2.2\,km) & $224^2$ (10\,m) & 64 & 64 &\\[1pt]
        TerraMind v1-S & ViT-S & S1, S2, S1+S2 & frame & $224^2$ (2.2\,km) & $14^2$ (160\,m) & 384 & 64 & \\[1pt]
        SatMAE & ViT-B & S2 & frame & $96^2$ (960\,m) & $12^2$ (80\,m) & 768 & 64 & \\[1pt]
        UniverSat & ViT-B (UPE) & S1, S2, S1+S2 & frame (native $T$) & $64^2$ (640\,m) & $64^2$ (10\,m) & 768 & 64 & 40\,m latent patch  \\[1pt]
        OlmoEarth v1.2-B & ViT-B (FlexiViT) & S1, S2, S1+S2 & frame + date (native $T$) & $128^2$ (1.28\,km) & $32^2$ (40\,m) & 768 & 64 & \\[1pt]
        GCHM & CNN (Xception) & S2 + location & frame & $15^2$ (150\,m) & $15^2$ (10\,m) & 256 & 64 & supervised canopy-height pretraining \\
        \bottomrule
    \end{tabular*}
\end{table*}

\subsection{Assessment of Existing Models}
\label{sec:suppl-baselines}
\Cref{tab:baseline-search-spaces} specifies the hyperparameter search grids for each baseline model. We then describe DIST-HLS, the only baseline run on Harmonized Landsat Sentinel-2 (HLS) imagery.

\paragraph{DIST-HLS.} This baseline applies the OPERA DIST-ALERT vegetation disturbance algorithm~\cite{pickens2025distalertrapid} to HLS imagery, which combines Landsat and Sentinel-2 surface reflectance on a common 30\,m grid. 
Rather than sampling the operational product, we download all available HLS covering the spatial and temporal extent of our dataset, rerun the published algorithm on the HLS time series of each location, at the 30\,m cell that contains the annotated pixel. 
We score it on the same \NSITESSCORED locations and \NDISTSCORED disturbances as our models. 
Following the settings of the DIST-ALERT algorithm, the model is given three years of HLS imagery to warm up at each location, during which its alerts are ignored.
An alert is dated at the first image on which DIST-ALERT confirms a disturbance. 
Like all other near real-time detection models we evaluate, DIST-ALERT cannot do agent attribution, so we report detection only.
By design, DIST-HLS cannot flag a change before it has four clear baseline observations, but we consider this an operational limitation and do not adjust the recall to suit that requirement.
We tuned the anomaly threshold in $\{5, 10, 15, 20\}$ and the confirmation threshold in $\{100, 200, 400, 600, 800\}$ on each fold's training locations, maximizing detection F1 at \HORIZONSHORT. 
The search kept the published anomaly threshold of 10 in all five folds and lowered the confirmation threshold from 400 to 200 in four of them. This raised F1 at \HORIZONSHORT by only 0.1 points (31.9\% against 31.8\%) and lowered F1 at one year from 57.0\% to 56.1\%, so we report the published parameters.

\begin{table*}[t]
\centering
\caption{\textbf{Baseline hyperparameter search spaces.} All Cartesian-product combinations were evaluated on each fold's training split, and the selected configuration was then evaluated on the corresponding validation split. For EWMA, CUSUM, MOSUM, CCDC and IQR, the 20 inputs listed below constitute an additional grid-search axis. The RADD and FORDEAD inputs shown in parentheses are fixed. DIST-HLS is reported at its published values, 10 and 400, which our grid search also found to be optimal.}
\label{tab:baseline-search-spaces}
\tablesetup
\begin{tabular*}{\textwidth}{@{}l@{\extracolsep{\fill}}ll@{}}
\toprule
\hdr{Baseline} & \hdr{Optimized parameter} & \hdr{Candidate values} \\
\midrule
RADD (VV+VH)
 & \texttt{pnf\_min} & $\{0.70, 0.75\}$ \\
 & \texttt{confirmation\_threshold}
 & $\{0.95, 0.975, 0.99, 0.995\}$ \\
 & \texttt{confirmation\_window\_days}
 & $\{30, 60, 90, 120\}$ \\
\addlinespace
FORDEAD (CRSWIR)
 & \texttt{threshold} & $\{0.12, 0.16, 0.20, 0.28\}$ \\
 & \texttt{nmax\_anomaly} & $\{2, 3, 4, 6\}$ \\
\addlinespace
EWMA
 & \texttt{sensitivity} & $\{1.5, 2.0, 2.5, 3.5\}$ \\
CUSUM
 & \texttt{sensitivity} & $\{0.01, 0.025, 0.05, 0.10\}$ \\
MOSUM
 & \texttt{sensitivity} & $\{0.001, 0.01, 0.025, 0.05\}$ \\
\addlinespace
CCDC
 & \texttt{sensitivity} & $\{2.5, 3.0, 4.0, 5.0\}$ \\
 & \texttt{boundary} & $\{2, 3, 4, 6\}$ \\
\addlinespace
IQR
 & \texttt{sensitivity} & $\{1.0, 1.5, 2.0, 3.0\}$ \\
 & \texttt{boundary} & $\{2, 3, 4, 6\}$ \\
\addlinespace
COLD
 & \texttt{p\_cg} & $\{0.975, 0.99, 0.995, 0.999\}$ \\
 & \texttt{conse} & $\{4, 6, 8, 10\}$ \\
\addlinespace
S-CCD
 & \texttt{p\_cg} & $\{0.975, 0.99, 0.995, 0.999\}$ \\
 & \texttt{angle\_threshold\_degrees} & $\{20, 30, 45, 60\}$ \\
\addlinespace
DIST-S1
 & \texttt{low\_confidence\_threshold} & $\{2.0, 2.5, 3.0, 4.0\}$ \\
 & Operational accumulator threshold & $\{2, 3, 4, 6\}$ \\
\addlinespace
SITS-BERT (uniform sampling)
 & Operational accumulator threshold
 & $\{2, 4, 6, 8, 12, 16, 24, 32, 48, 64, 96\}$ \\
\addlinespace
DIST-HLS (HLS)
 & \texttt{low\_threshold} & $\{5, 10, 15, 20\}$ \\
 & \texttt{confirmation\_confidence} & $\{100, 200, 400, 600, 800\}$ \\
\bottomrule
\end{tabular*}

\vspace{0.6em}
\begin{tabular}{@{}p{0.16\textwidth}@{\hspace{1em}}p{\dimexpr0.84\textwidth-1em\relax}@{}}
\multicolumn{2}{@{}l@{}}{\hdr{Additional input axis for EWMA, CUSUM, MOSUM, CCDC and IQR}} \\
\hairrule
S1 bands (2) & VV, VH \\
S2 bands (12) & B01, B02, B03, B04, B05, B06, B07, B08, B8A, B09, B11, B12 \\
S2 indices (6) & NDVI, NDRE, NBR, NDMI, NDWI, MNDWI \\
\bottomrule
\end{tabular}
\end{table*}

\subsection{Assessment of Existing Products}
\label{sec:suppl-products}

\noindent Published disturbance maps were designed for a different task than ours, calibrated on different dataset samplings, so our assessments should be understood as reference points.
We first describe the products and how they differ from our setting, then the choices our protocol requires to score them: horizon, alert date, coverage, spatial tolerance and attribution. We end with how EFDA influenced our sampling.

\paragraph{Scope.} EFDA~\cite{vianasoto2025efda} and Hansen GFC~\cite{hansen2013global} map forest disturbance or loss once a year at 30\,m from Landsat, and RADD-Europe~\cite{vanderwoude2026raddeuropealerting} issues alerts from Sentinel-1.
All three products mainly target stand-replacing change, and none was built to detect a disturbance within weeks at \GSDRAW\,m.
Their minimum mapping units and spatial filters also omit subtle disturbances that make up much of our data, such as thinning or an ongoing bark beetle attack. 
The authors of EFDA attribute its omission errors mainly to low-intensity disturbances that only partially remove the canopy, with 22.5\% omission overall against 14.2\% for stand-replacing events~\cite{vianasoto2025efda}. 
Our setting therefore works against these products, and outperforming them here does not necessarily mean outperforming them at the task they were designed for.

\paragraph{Products.} The main paper reports EFDA v2 and Hansen GFC v1.13, we further include EFDA v3~\cite{vianasoto2026deeplearningbased} and RADD-Europe here in \cref{tab:suppl-products}, whose assessment we judged not sufficiently robust and is only communicated here for information. 
EFDA v3 uses composites of observations from year $Y+1$ to map year $Y$, so it cannot alert within one year of most disturbances, and as such, cannot be considered near real-time.
RADD-Europe, on the other hand, is a near real-time product but its temporal coverage does not allow a fair comparison with any other product or model in our benchmark.
Its record starts on 1 January 2020, after many of the disturbances annotated in \BENCHMARK, and its forest mask excludes about half of our locations.
The product reports predicted change dates but not the dates its alerts were actually issued, so we assume each alert was issued 36 days after the reported change, following statistics communicated in the RADD-Europe paper.
A fair and interesting comparison would require running the RADD-Europe method on our data, but to our knowledge, no open implementation could be found at the time of writing.

\begin{table}[h]
    \centering
    \caption{\textbf{Published products.} Scores at the 1-year horizon on \NSITESSCORED locations and \NDISTSCORED disturbances, with alerts dated 30 September. Coverage is the share of disturbances in scope; recall is reported on all and on in-scope disturbances; lag is the median. EFDA v3 and RADD-Europe appear only here. Hansen GFC, EFDA v2 and EFDA v3 use a 15\,m spatial tolerance, and RADD-Europe the annotated pixel.}
    \label{tab:suppl-products}
    \tablesetup
    \setlength{\tabcolsep}{1.9pt}
    \begin{tabular}{lS[table-format=2.1]*{5}{S[table-format=2.1]}S[table-format=3.0]}
        \toprule
        \hdr{Product} & \chdr{Cov.} & \chdr{Prec.} & \multicolumn{2}{c}{\hdr{Recall}} & \chdr{F1} & \chdr{Macro} & \chdr{Lag} \\
        \cmidrule(lr){4-5}
        & \cuhdr{\%} & \cuhdr{\%} & \cuhdr{all, \%} & \cuhdr{in sc., \%} & \cuhdr{\%} & \cuhdr{F1, \%} & \cuhdr{days} \\
        \midrule
        Hansen GFC & {${>}99.9$} & 82.5 & 51.8 & 51.8 & 63.6 & {--} & 195 \\
        \ZEBRAROW EFDA v2 & 93.5 & 62.9 & 42.5 & 45.5 & 50.7 & 29.9 & 228 \\
        EFDA v3 & 89.7 & 65.4 & 41.8 & 46.6 & 51.0 & 30.1 & 224 \\
        \ZEBRAROW RADD-Europe & 37.0 & 81.2 & 12.5 & 30.9 & 21.7 & {--} & 120 \\
        \bottomrule
    \end{tabular}
\end{table}

\begin{table}[h]
    \centering
    \caption{\textbf{Alert dating for annual maps.} F1@1y (\%) for four alert-date choices. All three maps use a 15\,m spatial tolerance.}
    \label{tab:suppl-products-date}
    \tablesetup
    \begin{tabular}{l*{4}{S[table-format=2.1]}}
        \toprule
        \hdr{Product} & \chdr{1 Jan} & \chdr{30 Sep} & \chdr{31 Dec} & \chdr{Release} \\
        \midrule
        Hansen GFC & 29.6 & 63.6 & 56.8 & 27.8 \\
        \ZEBRAROW EFDA v2 & 35.7 & 50.7 & 43.7 & 17.3 \\
        EFDA v3 & 36.7 & 51.0 & 43.7 & 16.5 \\
        \bottomrule
    \end{tabular}
\end{table}

\paragraph{Cohort and horizon.} Products are scored with the same evaluator, matching rules and cohort as the models, on \NSITESSCORED locations and \NDISTSCORED disturbances. We score them at the 1-year horizon only: an annual map cannot alert within two months of most disturbances, so a 2-month score would measure its release calendar rather than its detection.

\paragraph{Alert date.} Annual products indicate predicted years of disturbances, not predicted dates of events nor dates of alerts. 
However, \BENCHMARK metrics operate on \textit{alert issuance dates}.
In order to attach theoretical alert dates to each product, we use the date of the last observation used as input for making the prediction.
This is an generous choice of date which disregards the actual product computation and release delays.
We choose September 30 of the mapped year as the alert date for EFDA and Hansen GFC.
For EFDA, this choice is motivated by the paper which uses Landsat growing-season composite~\cite{vianasoto2025efda}.
Hansen GFC does not publish its compositing window, so we assume the same date. 
We explore the impact of alternative product alert dates in \cref{tab:suppl-products-date} and find our choice to be optimal: 1 January places alerts before most of the year's disturbances and adds false alarms, while 31 December and the release date make alerts later. 
Similar to other detector models evaluated, these annual maps raise at most one alert per location and year.

\paragraph{Coverage.} A product can only detect disturbances inside its mapped extent, forest mask and years. We count the other disturbances as out of scope.
\Cref{tab:suppl-products} reports coverage: the share of disturbances in scope, together with recall over all disturbances and over those in scope. 
Because the main paper computes recall over all \BENCHMARK disturbances, we recommend exercising caution when comparing scores.

\paragraph{Spatial tolerance.} Hansen GFC and EFDA map 30\,m cells, while our annotations are 10\,m Sentinel-2 pixels. At the edge of a disturbed stand, a 30\,m cell predicted as disturbed may cover part of the stand and still miss the annotated pixel. 
We therefore count a detection if any flagged cell lies within 15\,m of the annotation, measured to the nearest point of the cell. 
We use a tolerance radius of 15\,m, half a 30\,m cell, but explore the impact of this parameter below.
RADD-Europe and our models predict on 10\,m pixels and receive no tolerance, this asymmetry favors the three evaluated maps.

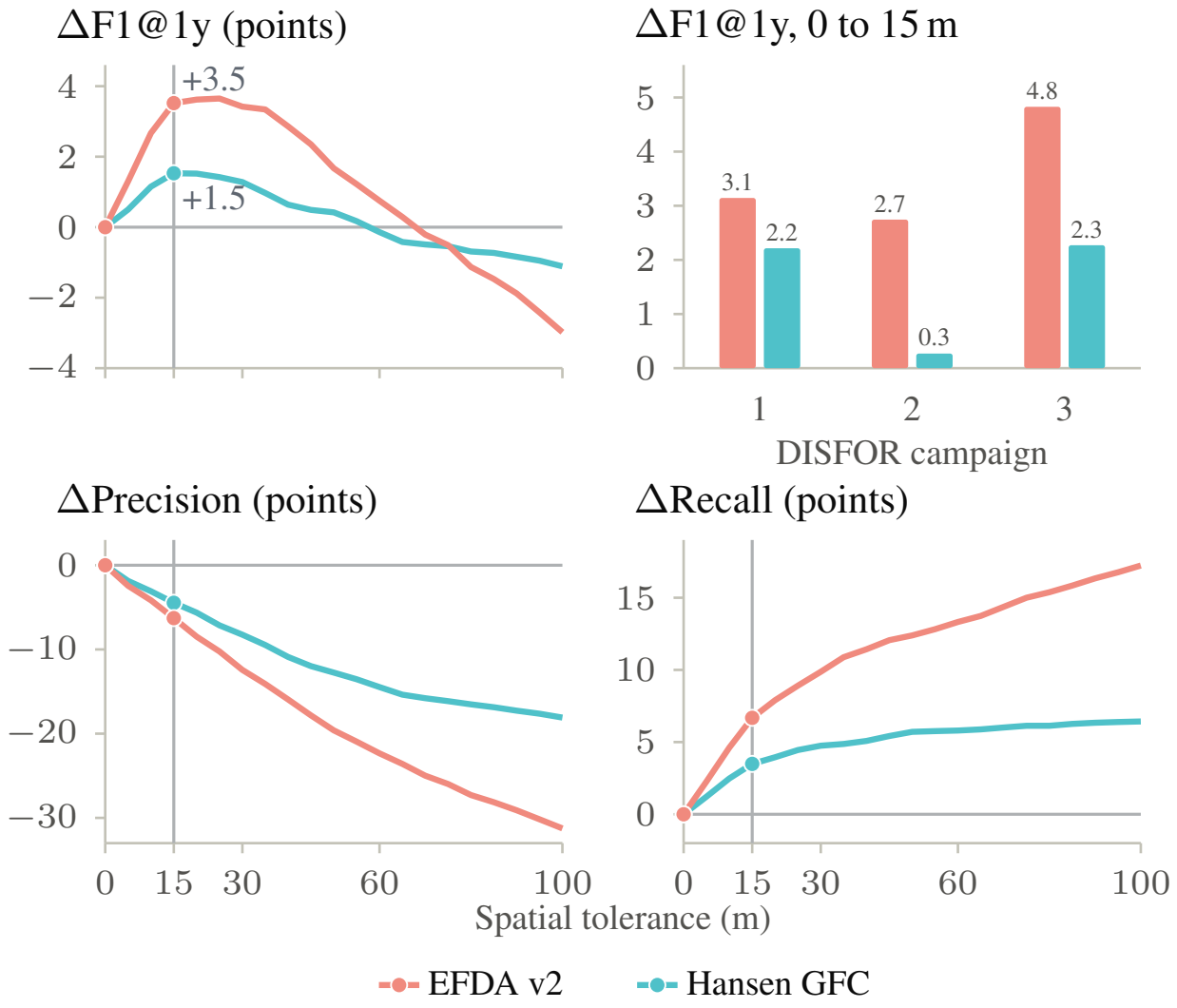
\begin{figure}[t]
    \centering
    \begin{tikzpicture}
\definecolor{PEfda}{HTML}{F08A7E}
\definecolor{PHansen}{HTML}{4FC1C9}
\definecolor{PRef}{HTML}{AEB1B3}
\definecolor{DText}{HTML}{5F6670}
\begin{axis}[axis lines=left, axis line style={draw=THair, line width=0.5pt, -},
  tick align=outside, major tick length=2pt, tick style={draw=THair, line width=0.5pt},
  tick label style={font=\scriptsize, text=TInkTwo},
  clip=false, enlargelimits=false, scale only axis, anchor=south west, at={(0pt,-60.0pt)}, width=90.5pt, height=60.0pt, ymin=-4, ymax=4.6, ytick={-4,-2,0,2,4}, xmin=0, xmax=100, xtick={0,15,30,60,100}, xticklabels={},]
\node[anchor=south west, inner sep=0pt, font=\footnotesize, text=TInk] at (axis description cs:0,1) [xshift=-10pt, yshift=3.5pt] {$\Delta$F1@1y (points)};
\draw[PRef, line width=0.6pt] (axis cs:15,-4) -- (axis cs:15,4.6);
\draw[PRef, line width=0.6pt] (axis cs:0,0) -- (axis cs:100,0);
\addplot[color=PHansen, line width=1.2pt, line join=round, forget plot] coordinates {(0,0.00) (5,0.50) (10,1.15) (15,1.53) (20,1.52) (25,1.42) (30,1.28) (35,0.97) (40,0.64) (45,0.49) (50,0.42) (55,0.17) (60,-0.14) (65,-0.42) (70,-0.49) (75,-0.54) (80,-0.69) (85,-0.73) (90,-0.84) (95,-0.95) (100,-1.11)};
\addplot[only marks, mark=*, mark size=1.6pt, color=PHansen, mark options={draw=white, line width=0.35pt}, forget plot] coordinates {(0,0.00) (15,1.53)};
\node[anchor=north west, inner sep=0, font=\scriptsize, text=DText] at ([xshift=1.5pt, yshift=-2.2pt]axis cs:15,1.53) {+1.5};
\addplot[color=PEfda, line width=1.2pt, line join=round, forget plot] coordinates {(0,0.00) (5,1.30) (10,2.67) (15,3.52) (20,3.62) (25,3.65) (30,3.42) (35,3.34) (40,2.86) (45,2.35) (50,1.67) (55,1.22) (60,0.75) (65,0.29) (70,-0.21) (75,-0.51) (80,-1.13) (85,-1.47) (90,-1.88) (95,-2.42) (100,-2.98)};
\addplot[only marks, mark=*, mark size=1.6pt, color=PEfda, mark options={draw=white, line width=0.35pt}, forget plot] coordinates {(0,0.00) (15,3.52)};
\node[anchor=south west, inner sep=0, font=\scriptsize, text=DText] at ([xshift=1.5pt, yshift=2.2pt]axis cs:15,3.52) {+3.5};
\end{axis}
\begin{axis}[axis lines=left, axis line style={draw=THair, line width=0.5pt, -},
  tick align=outside, major tick length=2pt, tick style={draw=THair, line width=0.5pt},
  tick label style={font=\scriptsize, text=TInkTwo},
  clip=false, enlargelimits=false, scale only axis, anchor=south west, at={(114.5pt,-60.0pt)}, width=90.5pt, height=60.0pt, ymin=0, ymax=5.6, ytick={0,1,2,3,4,5}, xmin=0.5, xmax=3.5, xtick={1,2,3}, xticklabels={1,2,3}, axis x line*=bottom, major x tick style={draw=none}]
\node[anchor=south west, inner sep=0pt, font=\footnotesize, text=TInk] at (axis description cs:0,1) [xshift=-10pt, yshift=3.5pt] {$\Delta$F1@1y, 0 to 15\,m};
\fill[PEfda, rounded corners=0.5pt] ([xshift=-8.0pt]axis cs:1,0) rectangle ([xshift=-0.8000000000000003pt]axis cs:1,3.144);
\node[anchor=south, inner sep=0, font=\tiny, text=TInkTwo] at ([xshift=-4.4pt, yshift=1.3pt]axis cs:1,3.144) {3.1};
\fill[PHansen, rounded corners=0.5pt] ([xshift=0.8000000000000003pt]axis cs:1,0) rectangle ([xshift=8.0pt]axis cs:1,2.215);
\node[anchor=south, inner sep=0, font=\tiny, text=TInkTwo] at ([xshift=4.4pt, yshift=1.3pt]axis cs:1,2.215) {2.2};
\fill[PEfda, rounded corners=0.5pt] ([xshift=-8.0pt]axis cs:2,0) rectangle ([xshift=-0.8000000000000003pt]axis cs:2,2.744);
\node[anchor=south, inner sep=0, font=\tiny, text=TInkTwo] at ([xshift=-4.4pt, yshift=1.3pt]axis cs:2,2.744) {2.7};
\fill[PHansen, rounded corners=0.5pt] ([xshift=0.8000000000000003pt]axis cs:2,0) rectangle ([xshift=8.0pt]axis cs:2,0.270);
\node[anchor=south, inner sep=0, font=\tiny, text=TInkTwo] at ([xshift=4.4pt, yshift=1.3pt]axis cs:2,0.270) {0.3};
\fill[PEfda, rounded corners=0.5pt] ([xshift=-8.0pt]axis cs:3,0) rectangle ([xshift=-0.8000000000000003pt]axis cs:3,4.828);
\node[anchor=south, inner sep=0, font=\tiny, text=TInkTwo] at ([xshift=-4.4pt, yshift=1.3pt]axis cs:3,4.828) {4.8};
\fill[PHansen, rounded corners=0.5pt] ([xshift=0.8000000000000003pt]axis cs:3,0) rectangle ([xshift=8.0pt]axis cs:3,2.271);
\node[anchor=south, inner sep=0, font=\tiny, text=TInkTwo] at ([xshift=4.4pt, yshift=1.3pt]axis cs:3,2.271) {2.3};
\end{axis}
\node[anchor=north, font=\scriptsize, text=TInkTwo, inner sep=0pt] at (159.75pt,-74.0pt) {\DISFOR campaign};
\begin{axis}[axis lines=left, axis line style={draw=THair, line width=0.5pt, -},
  tick align=outside, major tick length=2pt, tick style={draw=THair, line width=0.5pt},
  tick label style={font=\scriptsize, text=TInkTwo},
  clip=false, enlargelimits=false, scale only axis, anchor=south west, at={(0pt,-154.0pt)}, width=90.5pt, height=60.0pt, ymin=-33, ymax=3, ytick={-30,-20,-10,0}, xmin=0, xmax=100, xtick={0,15,30,60,100}, ]
\node[anchor=south west, inner sep=0pt, font=\footnotesize, text=TInk] at (axis description cs:0,1) [xshift=-10pt, yshift=3.5pt] {$\Delta$Precision (points)};
\draw[PRef, line width=0.6pt] (axis cs:15,-33) -- (axis cs:15,3);
\draw[PRef, line width=0.6pt] (axis cs:0,0) -- (axis cs:100,0);
\addplot[color=PHansen, line width=1.2pt, line join=round, forget plot] coordinates {(0,0.00) (5,-1.86) (10,-3.09) (15,-4.46) (20,-5.63) (25,-7.14) (30,-8.25) (35,-9.47) (40,-10.89) (45,-11.98) (50,-12.75) (55,-13.54) (60,-14.47) (65,-15.37) (70,-15.79) (75,-16.14) (80,-16.52) (85,-16.86) (90,-17.27) (95,-17.63) (100,-18.09)};
\addplot[only marks, mark=*, mark size=1.6pt, color=PHansen, mark options={draw=white, line width=0.35pt}, forget plot] coordinates {(0,0.00) (15,-4.46)};
\addplot[color=PEfda, line width=1.2pt, line join=round, forget plot] coordinates {(0,0.00) (5,-2.44) (10,-4.16) (15,-6.28) (20,-8.48) (25,-10.24) (30,-12.43) (35,-14.10) (40,-15.94) (45,-17.83) (50,-19.61) (55,-20.95) (60,-22.34) (65,-23.59) (70,-24.99) (75,-25.98) (80,-27.29) (85,-28.14) (90,-29.10) (95,-30.17) (100,-31.25)};
\addplot[only marks, mark=*, mark size=1.6pt, color=PEfda, mark options={draw=white, line width=0.35pt}, forget plot] coordinates {(0,0.00) (15,-6.28)};
\end{axis}
\begin{axis}[axis lines=left, axis line style={draw=THair, line width=0.5pt, -},
  tick align=outside, major tick length=2pt, tick style={draw=THair, line width=0.5pt},
  tick label style={font=\scriptsize, text=TInkTwo},
  clip=false, enlargelimits=false, scale only axis, anchor=south west, at={(114.5pt,-154.0pt)}, width=90.5pt, height=60.0pt, ymin=-2, ymax=19, ytick={0,5,10,15}, xmin=0, xmax=100, xtick={0,15,30,60,100}, ]
\node[anchor=south west, inner sep=0pt, font=\footnotesize, text=TInk] at (axis description cs:0,1) [xshift=-10pt, yshift=3.5pt] {$\Delta$Recall (points)};
\draw[PRef, line width=0.6pt] (axis cs:15,-2) -- (axis cs:15,19);
\draw[PRef, line width=0.6pt] (axis cs:0,0) -- (axis cs:100,0);
\addplot[color=PHansen, line width=1.2pt, line join=round, forget plot] coordinates {(0,0.00) (5,1.22) (10,2.48) (15,3.49) (20,3.95) (25,4.45) (30,4.75) (35,4.87) (40,5.08) (45,5.42) (50,5.71) (55,5.76) (60,5.80) (65,5.88) (70,6.01) (75,6.13) (80,6.13) (85,6.26) (90,6.34) (95,6.39) (100,6.43)};
\addplot[only marks, mark=*, mark size=1.6pt, color=PHansen, mark options={draw=white, line width=0.35pt}, forget plot] coordinates {(0,0.00) (15,3.49)};
\addplot[color=PEfda, line width=1.2pt, line join=round, forget plot] coordinates {(0,0.00) (5,2.27) (10,4.62) (15,6.68) (20,7.90) (25,8.91) (30,9.87) (35,10.88) (40,11.43) (45,12.06) (50,12.39) (55,12.82) (60,13.32) (65,13.74) (70,14.37) (75,15.00) (80,15.38) (85,15.84) (90,16.34) (95,16.76) (100,17.23)};
\addplot[only marks, mark=*, mark size=1.6pt, color=PEfda, mark options={draw=white, line width=0.35pt}, forget plot] coordinates {(0,0.00) (15,6.68)};
\end{axis}
\node[anchor=north, font=\scriptsize, text=TInkTwo, inner sep=0pt] at (102.50pt,-166.0pt) {Spatial tolerance (m)};
\node[anchor=north, font=\scriptsize, text=TInk, inner sep=0pt] at (102.50pt,-179.0pt) {\tikz[baseline=-0.6ex]{\draw[PEfda, line width=1.2pt] (0,0) -- (8pt,0);\fill[PEfda, draw=white, line width=0.35pt] (4pt,0) circle[radius=1.6pt];}\,EFDA v2\hspace{14pt}\tikz[baseline=-0.6ex]{\draw[PHansen, line width=1.2pt] (0,0) -- (8pt,0);\fill[PHansen, draw=white, line width=0.35pt] (4pt,0) circle[radius=1.6pt];}\,Hansen GFC};
\end{tikzpicture}%
\caption{\textbf{Spatial tolerance for 30\,m maps.} 
Our annotations describe 10\,m Sentinel-2 pixels, but the evaluated disturbance maps span 30\,m resolution grids.
Counting map predictions within a tolerance radius from our annotations increases both true and false positives. F1@1y peaks near 15\,m for Hansen GFC and EFDA v2. Curves: change from 0\,m on \NSITESSCORED locations and \NDISTSCORED disturbances, alerts dated 30 September. Bars: gain at 15\,m per \DISFOR campaign.}
    \label{fig:suppl-product-tolerance}
\end{figure}

A larger tolerance recovers missed disturbances but also adds false alarms (\cref{fig:suppl-product-tolerance}). Compared with no tolerance, 15\,m raises F1@1y by 3.5 points for EFDA v2, 3.9 for EFDA v3 and 1.5 for Hansen GFC. Hansen GFC reaches its best F1 at 15\,m, and EFDA v2 at 25\,m, only 0.2 points above our setting. Coverage is still decided at the annotated pixel, so the in-scope denominator is the same at every tolerance.

\paragraph{Attribution.} EFDA is the only product that provides agent attribution, among three classes: fire, wind-or-bark-beetle, and harvest. 
We map our \BENCHMARK classes to the three classes that EFDA captures to assess its predicted attributions.
We map Wildfire to fire, Wind and Biotic to wind or bark beetle, and Clear cut and Thinning to harvest. 
Salvage logging follows a natural disturbance, so we map it to wind or bark beetle. 
We find this mapping to be the most favorable to EFDA: mapping Salvage to harvest leaves its mF1 at one year unchanged, and excluding Salvage lowers it by 2.8 points.
Each EFDA detection takes the agent of its nearest flagged cell, and we treat EFDA's mixed-agent label as an abstention.
Importantly, this three-class attribution is an easier task than our benchmark \NCLASSES classes. 
To compare one of our near real-time attribution models on equal terms with EFDA, we relabel the alerts of our best attribution model, OlmoEarth S2, into the same three classes, which raises its mF1 at one year from 67.6\% to 75.0\%, 45.1 points above EFDA v2.

\paragraph{Sampling.} EFDA predictions guided the selection of \NSITESEFDACAMPAIGN of our \NSITES locations, in the second \DISFOR campaign. Locations at the center of a predicted disturbance favor EFDA, and locations in the buffer around it penalize EFDA, so the net effect is unknown. The spatial tolerance tests the buffer effect: it recovers matches near prediction borders, so campaign 2 should gain the most from it. We compare gains rather than scores because the campaigns sampled different class mixes. However, campaign 2 gains the least, for EFDA v2 as for Hansen GFC, which played no role in sampling (\cref{fig:suppl-product-tolerance}, bars). The border effect is therefore undetectable in this test, and all EFDA scores should be read with this sampling in mind.

\section{Extended Results}
\label{sec:suppl-results}

\noindent This section extends the main-paper comparison across temporal aggregators, training-set sizes and disturbance classes (\cref{sec:detailed-results}). It then examines alert filtering and illustrates detection and attribution at one monitored location. Finally, we test the sensitivity of our scores to the evaluation protocol (\cref{sec:suppl-sensitivity}) and estimate the cost of mapping European forests (\cref{sec:suppl-compute}).

\begin{table}[!tp]
    \centering
    \caption{\textbf{Temporal aggregators comparison.} We compare three families of models for learning temporal aggregation. RNN aggregators achieve the best detection and attribution performance at both horizons. Scores are in \%, with bold and shading as in the main paper. \frozen~Frozen pretrained encoder.
    }
    \label{tab:suppl-main-results}
    \footnotesize
    \tablenumsetup
    \setlength{\groupindent}{\frozenindent}
    \renewcommand{\arraystretch}{0.92}
    \begin{tabularx}{\columnwidth}{@{}Xl*{4}{N}L}
        \toprule
        Model & Input & \multicolumn{2}{c}{Detection F1} & \multicolumn{2}{c}{Attrib.\ mF1} & \multicolumn{1}{c}{Lag (d)} \\
        \cmidrule(lr){3-4} \cmidrule(lr){5-6} \cmidrule(l){7-7}
        & & \multicolumn{1}{c}{@60d} & \multicolumn{1}{c}{@1y} & \multicolumn{1}{c}{@60d} & \multicolumn{1}{c}{@1y} & \multicolumn{1}{c}{@1y} \\
        \midrule
        \multicolumn{7}{@{}l}{\grouplabel{Moment-based (ours)}} \\
        \frozenrow{}TerraMind~\cite{jakubik2025terramind} & S1 & \DetMo{24.6} & \DetYr{44.6} & \AttMo{15.1} & \AttYr{28.1} & \LagYr{79} \\
        \frozenrow{}UniverSat~\cite{perron2026universat} & S1 & \DetMo{24.9} & \DetYr{49.3} & \AttMo{16.3} & \AttYr{34.1} & \LagYr{95} \\
        \frozenrow{}OlmoEarth~\cite{herzog2026olmoearth} & S1 & \DetMo{29.2} & \DetYr{52.2} & \AttMo{19.0} & \AttYr{36.4} & \LagYr{81} \\
        \hairrule
        \frozenrow{}TerraMind~\cite{jakubik2025terramind} & S1+S2 & \DetMo{45.0} & \DetYr{66.2} & \AttMo{40.3} & \AttYr{54.7} & \LagYr{39} \\
        \frozenrow{}UniverSat~\cite{perron2026universat} & S1+S2 & \DetMo{53.2} & \DetYr{72.7} & \AttMo{49.4} & \AttYr{62.5} & \LagYr{31} \\
        \frozenrow{}OlmoEarth~\cite{herzog2026olmoearth} & S1+S2 & \DetMo{50.3} & \DetYr{72.5} & \AttMo{48.0} & \AttYr{60.7} & \LagYr{37} \\
        \hairrule
        \frozenrow{}SSL4EO-S12~\cite{wang2023ssl4eos12} & S2 & \DetMo{18.9} & \DetYr{36.8} & \AttMo{13.1} & \AttYr{23.6} & \LagYr{110} \\
        \frozenrow{}DOFA~\cite{xiong2024neural} & S2 & \DetMo{33.7} & \DetYr{56.1} & \AttMo{27.4} & \AttYr{42.7} & \LagYr{65} \\
        \frozenrow{}BetaEarth~\cite{czerkawski2026betaearth,brown2025alphaearth} & S2 & \DetMo{45.6} & \DetYr{68.0} & \AttMo{35.3} & \AttYr{51.2} & \LagYr{52} \\
        \frozenrow{}TerraMind~\cite{jakubik2025terramind} & S2 & \DetMo{45.0} & \DetYr{64.2} & \AttMo{40.6} & \AttYr{53.9} & \LagYr{37} \\
        \hspace{\groupindent}MLP on raw & S2 & \DetMo{50.5} & \DetYr{71.8} & \AttMo{42.2} & \AttYr{56.4} & \LagYr{37} \\
        \frozenrow{}GCHM~\cite{lang2023canopyheight} & S2 & \DetMo{50.2} & \DetYr{70.4} & \AttMo{44.5} & \AttYr{59.0} & \LagYr{37} \\
        \frozenrow{}SatMAE~\cite{cong2022satmae} & S2 & \DetMo{47.8} & \DetYr{67.4} & \AttMo{41.8} & \AttYr{55.4} & \LagYr{30} \\
        \frozenrow{}OlmoEarth~\cite{herzog2026olmoearth} & S2 & \DetMo{50.0} & \DetYr{69.7} & \AttMo{49.6} & \AttYr{61.7} & \LagYr{27} \\
        \frozenrow{}UniverSat~\cite{perron2026universat} & S2 & \DetMo{53.3} & \DetYr{73.2} & \AttMo{47.8} & \AttYr{62.1} & \LagYr{30} \\
        \midrule
        \multicolumn{7}{@{}l}{\grouplabel{Cross-attention (ours)}} \\
        \frozenrow{}TerraMind~\cite{jakubik2025terramind} & S1 & \DetMo{24.5} & \DetYr{42.3} & \AttMo{15.2} & \AttYr{28.7} & \LagYr{81} \\
        \frozenrow{}UniverSat~\cite{perron2026universat} & S1 & \DetMo{25.6} & \DetYr{51.2} & \AttMo{16.1} & \AttYr{34.1} & \LagYr{96} \\
        \frozenrow{}OlmoEarth~\cite{herzog2026olmoearth} & S1 & \DetMo{29.4} & \DetYr{48.6} & \AttMo{19.2} & \AttYr{34.3} & \LagYr{69} \\
        \hairrule
        \frozenrow{}TerraMind~\cite{jakubik2025terramind} & S1+S2 & \DetMo{46.8} & \DetYr{67.1} & \AttMo{42.4} & \AttYr{57.4} & \LagYr{38} \\
        \frozenrow{}UniverSat~\cite{perron2026universat} & S1+S2 & \DetMo{52.2} & \DetYr{71.3} & \AttMo{49.6} & \AttYr{61.4} & \LagYr{26} \\
        \frozenrow{}OlmoEarth~\cite{herzog2026olmoearth} & S1+S2 & \DetMo{52.1} & \DetYr{71.8} & \AttMo{50.4} & \AttYr{62.8} & \LagYr{30} \\
        \hairrule
        \frozenrow{}SSL4EO-S12~\cite{wang2023ssl4eos12} & S2 & \DetMo{21.3} & \DetYr{39.7} & \AttMo{16.5} & \AttYr{28.3} & \LagYr{78} \\
        \frozenrow{}DOFA~\cite{xiong2024neural} & S2 & \DetMo{34.6} & \DetYr{57.4} & \AttMo{29.2} & \AttYr{44.3} & \LagYr{65} \\
        \frozenrow{}BetaEarth~\cite{czerkawski2026betaearth,brown2025alphaearth} & S2 & \DetMo{45.0} & \DetYr{65.3} & \AttMo{34.7} & \AttYr{50.3} & \LagYr{40} \\
        \frozenrow{}TerraMind~\cite{jakubik2025terramind} & S2 & \DetMo{47.9} & \DetYr{68.7} & \AttMo{44.0} & \AttYr{58.1} & \LagYr{35} \\
        \hspace{\groupindent}MLP on raw & S2 & \DetMo{49.0} & \DetYr{69.1} & \AttMo{40.8} & \AttYr{56.7} & \LagYr{30} \\
        \frozenrow{}GCHM~\cite{lang2023canopyheight} & S2 & \DetMo{52.9} & \DetYr{72.9} & \AttMo{47.5} & \AttYr{62.8} & \LagYr{30} \\
        \frozenrow{}SatMAE~\cite{cong2022satmae} & S2 & \DetMo{53.1} & \DetYr{71.9} & \AttMo{45.3} & \AttYr{58.6} & \LagYr{25} \\
        \frozenrow{}OlmoEarth~\cite{herzog2026olmoearth} & S2 & \DetMo{53.8} & \DetYr{73.9} & \AttMo{53.7} & \AttYr{64.6} & \LagYr{25} \\
        \frozenrow{}UniverSat~\cite{perron2026universat} & S2 & \DetMo{55.0} & \DetYr{73.9} & \AttMo{49.8} & \AttYr{64.1} & \LagYr{28} \\
        \midrule
        \multicolumn{7}{@{}l}{\grouplabel{RNN-based (ours)}} \\
        \hspace{\groupindent}MLP on raw & S1 & \DetMo{19.1} & \DetYr{39.1} & \AttMo{14.1} & \AttYr{24.1} & \LagYr{125} \\
        \frozenrow{}TerraMind~\cite{jakubik2025terramind} & S1 & \DetMo{28.9} & \DetYr{46.0} & \AttMo{20.1} & \AttYr{36.2} & \LagYr{56} \\
        \frozenrow{}UniverSat~\cite{perron2026universat} & S1 & \DetMo{32.6} & \DetYr{50.7} & \AttMo{26.6} & \AttYr{39.9} & \LagYr{61} \\
        \frozenrow{}OlmoEarth~\cite{herzog2026olmoearth} & S1 & \DetMo{35.4} & \DetYr{50.5} & \AttMo{28.0} & \AttYr{39.7} & \LagYr{41} \\
        \hairrule
        \frozenrow{}TerraMind~\cite{jakubik2025terramind} & S1+S2 & \DetMo{51.1} & \DetYr{64.8} & \AttMo{44.7} & \AttYr{56.4} & \LagYr{27} \\
        \frozenrow{}UniverSat~\cite{perron2026universat} & S1+S2 & \DetMo{58.6} & \DetYr{70.5} & \AttMo{55.7} & \AttYr{64.8} & \LagYr{15} \\
        \frozenrow{}OlmoEarth~\cite{herzog2026olmoearth} & S1+S2 & \DetMo{57.5} & \DetYr{69.6} & \AttMo{55.5} & \AttYr{64.6} & \LagYr{21} \\
        \hairrule
        \frozenrow{}SSL4EO-S12~\cite{wang2023ssl4eos12} & S2 & \DetMo{21.4} & \DetYr{40.5} & \AttMo{16.3} & \AttYr{30.1} & \LagYr{80} \\
        \hspace{\groupindent}U-Net on raw~\cite{ronneberger2015unet} & S2 & \DetMo{25.1} & \DetYr{52.6} & \AttMo{6.2} & \AttYr{16.9} & \LagYr{98} \\
        \frozenrow{}DOFA~\cite{xiong2024neural} & S2 & \DetMo{41.7} & \DetYr{59.5} & \AttMo{35.1} & \AttYr{50.4} & \LagYr{47} \\
        \frozenrow{}BetaEarth~\cite{czerkawski2026betaearth,brown2025alphaearth} & S2 & \DetMo{48.8} & \DetYr{65.0} & \AttMo{39.8} & \AttYr{55.0} & \LagYr{32} \\
        \frozenrow{}TerraMind~\cite{jakubik2025terramind} & S2 & \DetMo{51.4} & \DetYr{68.3} & \AttMo{47.4} & \AttYr{60.1} & \LagYr{22} \\
        \hspace{\groupindent}MLP on raw & S2 & \DetMo{53.0} & \DetYr{70.4} & \AttMo{45.8} & \AttYr{60.6} & \LagYr{30} \\
        \hspace{\groupindent}MLP on raw + indices & S2 & \DetMo{53.8} & \DetYr{70.8} & \AttMo{43.9} & \AttYr{59.3} & \LagYr{25} \\
        \frozenrow{}GCHM~\cite{lang2023canopyheight} & S2 & \DetMo{53.5} & \DetYr{71.7} & \AttMo{49.0} & \AttYr{63.8} & \LagYr{20} \\
        \frozenrow{}SatMAE~\cite{cong2022satmae} & S2 & \DetMo{57.2} & \DetYr{73.3} & \AttMo{52.6} & \AttYr{63.8} & \LagYr{15} \\
        \frozenrow{}OlmoEarth~\cite{herzog2026olmoearth} & S2 & \DetMo{57.2} & \DetYr{71.5} & \AttMo{56.9} & \AttYr{67.6} & \LagYr{10} \\
        \frozenrow{}UniverSat~\cite{perron2026universat} & S2 & \DetMo{58.5} & \DetYr{74.3} & \AttMo{56.5} & \AttYr{67.4} & \LagYr{13} \\
        \bottomrule
    \end{tabularx}
\end{table}

\input{figure/suppl_low_data}

\subsection{Detailed Analysis of Model Results}
\label{sec:detailed-results}
\paragraph{Temporal aggregation.}
The best recurrent models lead both detection and attribution at the two-month and one-year horizons in \cref{tab:suppl-main-results}. For UniverSat S2, the recurrent model reaches 58.5\% detection F1 at two months, compared with 55.0\% for cross-attention and 53.3\% for moment-based aggregation. At one year, detection F1 for the same three models spans 73.2\% to 74.3\%, a spread of 1.1 percentage points. For encoders available with both single-sensor inputs, S2 alone outperforms S1. Adding S1 to S2 yields no consistent improvement across encoders and aggregators.

\paragraph{Training with fewer annotations.}
We assess how sensitive the pipeline is to the number of annotated training locations, using both frozen UniverSat features and an MLP trained from scratch on raw bands. We sample class-proportion-preserving subsets of 200, 400, 800 and 1600 of the \NSITESFOLDZEROTRAIN fold-0 training locations (7\% to 52\%). We draw five subsets per size and train one model on each, then train five models on the full split. All runs use the same fold-0 validation split. The U-Net is not retrained on fewer locations because, even with the full training set, it lags far behind the MLP (25.1\% against 53.0\% detection F1 at \HORIZONSHORT in the main paper).

Pretrained features are most beneficial when annotations are scarce (\cref{fig:suppl-low-data}). With up to 1600 training locations, UniverSat improves detection F1 by 10.9 to 13.2 percentage points and attribution mF1 by 10.6 to 15.0 points at \HORIZONSHORT. At that horizon, it matches the full-data MLP using 3.6 times fewer training locations for detection F1 and 2.0 times fewer for attribution mF1. With the full split, the gains at \HORIZONSHORT narrow to 4.0 and 6.1 points, respectively, and disappear for detection at one year (69.4\% versus 69.5\%). These results indicate that pretrained representations lower the annotation burden for early detection and attribution, while \BENCHMARK contains enough annotations for a model trained from scratch to match the pretrained encoder in detection at one year.
\begin{figure}[t]
    \centering
    \begingroup
    \definecolor{PRrnn}{HTML}{33409A}
    \definecolor{PRquery}{HTML}{D8A31A}
    \definecolor{PRmoment}{HTML}{6FB3E0}
    \definecolor{PRbase}{HTML}{7D7C76}
    \definecolor{PRbaseText}{HTML}{5F5E59}
    \definecolor{PRkey}{HTML}{4B5157}
    \definecolor{PRInk}{HTML}{1F2328}
    \definecolor{PRMute}{HTML}{5F6670}
    \definecolor{PRAxis}{HTML}{8C8B85}
    \definecolor{PRIso}{HTML}{DAD9D2}
    \definecolor{PRIsoText}{HTML}{A3A29B}
    \definecolor{PRDiag}{HTML}{A9A8A0}
    \definecolor{PRLink}{HTML}{B5B3AB}
    \def\PRfont{\fontsize{7.5}{9}\selectfont}
    \newcommand{\PRsone}[1]{\fill[white] (0,0) circle[radius=3.2pt];
        \draw[#1, line width=1.25pt] (0,0) circle[radius=2.15pt];}
    \newcommand{\PRstwo}[1]{\filldraw[fill=#1, draw=white, line width=0.7pt] (0,0) circle[radius=2.7pt];}
    \newcommand{\PRboth}[1]{\fill[white] (0,0) circle[radius=4.2pt];
        \draw[#1, line width=1pt] (0,0) circle[radius=3.55pt];
        \fill[#1] (0,0) circle[radius=1.7pt];}
    \newcommand{\PRload}[5]{%
        \pgfplotstablegetelem{#3}{#4}\of#2%
        \pgfmathsetmacro{\PRtmp}{100*\pgfplotsretval}%
        \expandafter\let\csname PRr#1\endcsname\PRtmp
        \pgfplotstablegetelem{#3}{#5}\of#2%
        \pgfmathsetmacro{\PRtmp}{100*\pgfplotsretval}%
        \expandafter\let\csname PRp#1\endcsname\PRtmp}
    \newcommand{\PRat}[1]{axis cs:\csname PRr#1\endcsname,\csname PRp#1\endcsname}
    \newcommand{\PRpoint}[3]{\begin{scope}[shift={(\PRat{#3})}]#1{#2}\end{scope}}
    \newcommand{\PRlabel}[6]{\node[anchor=#2, fill=white, inner sep=0.7pt, rounded corners=1pt,
        font=\PRfont, text=#5, xshift=#3, yshift=#4] at (\PRat{#1}) {#6};}
    \newcommand{\PRfan}[3]{\node[anchor=west, fill=white, inner sep=0.7pt, rounded corners=1pt,
        font=\PRfont, text=PRbaseText] (PRfan#1) at (axis cs:23.5,#2) {#3};
        \draw[PRbase, line width=0.4pt, shorten <=3.9pt, shorten >=0.5pt]
            (\PRat{#1}) to[out=0, in=180] (PRfan#1.west);}
    \newcommand{\PRlink}[3]{\draw[PRLink, line width=0.6pt, line join=round]
        (\PRat{#1}) -- (\PRat{#2}) -- (\PRat{#3});}
    \newcommand{\PRiso}[2]{\addplot[PRIso, line width=0.45pt, smooth, forget plot,
        variable=\t, domain=0:1, samples=50]
        ({#2+(80-#2)*\t^1.6}, {#1*(#2+(80-#2)*\t^1.6)/(2*(#2+(80-#2)*\t^1.6)-#1)});}
    \tikzset{PRisolabel/.style={anchor=south east, inner sep=0.8pt, fill=white, outer sep=0pt, yshift=-0.4pt,
        font=\fontsize{6.5}{7.5}\selectfont, text=PRIsoText}}
    \pgfplotstableread[col sep=comma]{data/baseline_results_20261028.csv}\PRbaseTab
    \pgfplotstableread[col sep=comma]{data/rnn_results_20261105.csv}\PRrnnTab
    \pgfplotstableread[col sep=comma]{data/ca2_five_fold_operational_results.csv}\PRqueryTab
    \pgfplotstableread[col sep=comma]{data/moment_results_all_folds.csv}\PRmomentTab
    \pgfplotstableread[col sep=comma]{data/dist_hls_results.csv}\PRhlsTab
    \PRload{Disthls}{\PRhlsTab}{0}{recall_2m}{precision_2m}
    \PRload{Fordead}{\PRbaseTab}{0}{recall_2m}{precision_2m}
    \PRload{Iqr}{\PRbaseTab}{1}{recall_2m}{precision_2m}
    \PRload{Ccdc}{\PRbaseTab}{2}{recall_2m}{precision_2m}
    \PRload{Sccd}{\PRbaseTab}{3}{recall_2m}{precision_2m}
    \PRload{Dists}{\PRbaseTab}{4}{recall_2m}{precision_2m}
    \PRload{Mosum}{\PRbaseTab}{5}{recall_2m}{precision_2m}
    \PRload{Cusum}{\PRbaseTab}{6}{recall_2m}{precision_2m}
    \PRload{Radd}{\PRbaseTab}{7}{recall_2m}{precision_2m}
    \PRload{Sitsbert}{\PRbaseTab}{8}{recall_2m}{precision_2m}
    \PRload{Cold}{\PRbaseTab}{9}{recall_2m}{precision_2m}
    \PRload{Ewma}{\PRbaseTab}{10}{recall_2m}{precision_2m}
    \PRload{RnnU}{\PRrnnTab}{0}{recall_2m}{precision_2m}
    \PRload{RnnR}{\PRrnnTab}{6}{recall_2m}{precision_2m}
    \PRload{RnnO}{\PRrnnTab}{13}{recall_2m}{precision_2m}
    \PRload{RnnB}{\PRrnnTab}{7}{recall_2m}{precision_2m}
    \PRload{QueryU}{\PRqueryTab}{1}{binary_recall_2m}{binary_precision_2m}
    \PRload{QueryR}{\PRqueryTab}{9}{binary_recall_2m}{binary_precision_2m}
    \PRload{QueryO}{\PRqueryTab}{3}{binary_recall_2m}{binary_precision_2m}
    \PRload{QueryB}{\PRqueryTab}{5}{binary_recall_2m}{binary_precision_2m}
    \PRload{MomentU}{\PRmomentTab}{15}{recall_2m}{precision_2m}
    \PRload{MomentR}{\PRmomentTab}{7}{recall_2m}{precision_2m}
    \PRload{MomentO}{\PRmomentTab}{3}{recall_2m}{precision_2m}
    \PRload{MomentB}{\PRmomentTab}{4}{recall_2m}{precision_2m}
    \begin{tikzpicture}
    \begin{axis}[
        scale only axis, width=\columnwidth-24pt, height=0.9\columnwidth-21.6pt,
        xmin=0, xmax=80, ymin=0, ymax=72, clip=false,
        xtick={0,20,...,80}, ytick={0,20,...,60},
        axis lines=left, axis line style={draw=PRAxis, line width=0.5pt, -},
        tick align=outside, major tick length=2pt, tick style={draw=PRAxis, line width=0.5pt},
        tick label style={font=\fontsize{7}{8}\selectfont, text=PRMute},
        xlabel={Recall (\%)}, xlabel style={font=\fontsize{8}{9.6}\selectfont, text=PRInk, yshift=4pt},
    ]
    \PRiso{10}{5.373}\PRiso{20}{11.613}\PRiso{30}{18.947}
    \PRiso{40}{27.692}\PRiso{50}{38.298}\PRiso{60}{51.429}
    \node[PRisolabel] at (axis cs:80,5.333) {$10$};
    \node[PRisolabel] at (axis cs:80,11.429) {$20$};
    \node[PRisolabel] at (axis cs:80,18.462) {$30$};
    \node[PRisolabel] at (axis cs:80,26.667) {$40$};
    \node[PRisolabel] at (axis cs:80,36.364) {$50$};
    \node[PRisolabel] at (axis cs:80,48) {$\mathrm{F1@60d}\!=\!60$};
    \draw[PRDiag, line width=0.5pt] (axis cs:0,0) -- (axis cs:72,72);
    \node[anchor=south east, inner sep=1pt, font=\fontsize{6.5}{7.5}\selectfont\itshape, text=PRMute]
        at (axis cs:71.5,72) {precision $=$ recall};
    \node[anchor=north west, fill=white, inner sep=0.8pt, xshift=3pt, yshift=1.5pt,
        font=\fontsize{8}{9.6}\selectfont, text=PRInk] at (axis cs:0,72) {Precision (\%)};
    \PRlabel{Fordead}{east}{-3.6pt}{-0.4pt}{PRbaseText}{FORDEAD}
    \PRlabel{Iqr}{west}{3.6pt}{0pt}{PRbaseText}{IQR}
    \PRlabel{Ccdc}{west}{3.6pt}{0pt}{PRbaseText}{CCDC}
    \PRlabel{Sccd}{north west}{2.5pt}{-2.5pt}{PRbaseText}{S-CCD}
    \PRlabel{Dists}{south west}{1pt}{4pt}{PRbaseText}{DIST-S1}
    \PRlabel{Radd}{south west}{0.3pt}{4.7pt}{PRbaseText}{RADD}
    \PRlabel{Disthls}{north east}{-1.8pt}{-2.2pt}{PRbaseText}{DIST-HLS}
    \PRfan{Mosum}{15.5}{MOSUM}
    \PRfan{Cusum}{12}{CUSUM}
    \PRfan{Ewma}{8.5}{EWMA}
    \PRfan{Cold}{5}{COLD}
    \PRfan{Sitsbert}{1.5}{SITS-BERT}
    \PRlink{MomentO}{QueryO}{RnnO}
    \PRlink{MomentU}{QueryU}{RnnU}
    \PRlink{MomentB}{QueryB}{RnnB}
    \PRlink{QueryR}{MomentR}{RnnR}
    \PRlabel{RnnO}{east}{-3.6pt}{0pt}{PRInk}{OlmoEarth}
    \PRlabel{RnnU}{west}{3.6pt}{0pt}{PRInk}{UniverSat}
    \PRlabel{RnnB}{west}{5pt}{0.6pt}{PRInk}{OlmoEarth}
    \PRlabel{RnnR}{east}{-3.6pt}{0pt}{PRInk}{MLP on raw}
    \PRpoint{\PRstwo}{PRbase}{Fordead}\PRpoint{\PRstwo}{PRbase}{Iqr}\PRpoint{\PRstwo}{PRbase}{Ccdc}
    \PRpoint{\PRstwo}{PRbase}{Sccd}\PRpoint{\PRsone}{PRbase}{Dists}\PRpoint{\PRstwo}{PRbase}{Mosum}
    \PRpoint{\PRstwo}{PRbase}{Cusum}\PRpoint{\PRsone}{PRbase}{Radd}\PRpoint{\PRstwo}{PRbase}{Sitsbert}
    \PRpoint{\PRstwo}{PRbase}{Cold}\PRpoint{\PRsone}{PRbase}{Ewma}\PRpoint{\PRstwo}{PRbase}{Disthls}
    \PRpoint{\PRsone}{PRmoment}{MomentO}\PRpoint{\PRstwo}{PRmoment}{MomentR}
    \PRpoint{\PRstwo}{PRmoment}{MomentU}\PRpoint{\PRboth}{PRmoment}{MomentB}
    \PRpoint{\PRsone}{PRquery}{QueryO}\PRpoint{\PRstwo}{PRquery}{QueryR}
    \PRpoint{\PRstwo}{PRquery}{QueryU}\PRpoint{\PRboth}{PRquery}{QueryB}
    \PRpoint{\PRsone}{PRrnn}{RnnO}\PRpoint{\PRstwo}{PRrnn}{RnnR}
    \PRpoint{\PRstwo}{PRrnn}{RnnU}\PRpoint{\PRboth}{PRrnn}{RnnB}
    \end{axis}
    \node[anchor=north, inner sep=0, font=\PRfont, text=PRInk] at (current axis.outer south) {%
        \begin{tabular}{@{}r@{\hspace{5pt}}l@{}}
        \textcolor{PRMute}{\itshape model} &
            \tikz[baseline=-0.6ex]{\PRstwo{PRrnn}}\,RNN-based\hspace{7pt}%
            \tikz[baseline=-0.6ex]{\PRstwo{PRquery}}\,Cross-attention\hspace{7pt}%
            \tikz[baseline=-0.6ex]{\PRstwo{PRmoment}}\,Moment-based\hspace{12pt}%
            \tikz[baseline=-0.6ex]{\PRstwo{PRbase}}\,Baselines \\[1.5pt]
        \textcolor{PRMute}{\itshape input} &
            \tikz[baseline=-0.6ex]{\PRsone{PRkey}}\,S1\hspace{7pt}%
            \tikz[baseline=-0.6ex]{\PRstwo{PRkey}}\,S2\hspace{7pt}%
            \tikz[baseline=-0.6ex]{\PRboth{PRkey}}\,S1+S2
        \end{tabular}};
    \end{tikzpicture}
    \endgroup
    \caption{\textbf{Precision--recall.} Precision and recall of several models at the 60-day horizon. Because the alert filter parametrization protocol optimizes F1, all models lie near the identity line. RNN-based models consistently outperform cross-attention and moment-based alternatives.}
    \label{fig:precision-recall}
\end{figure}
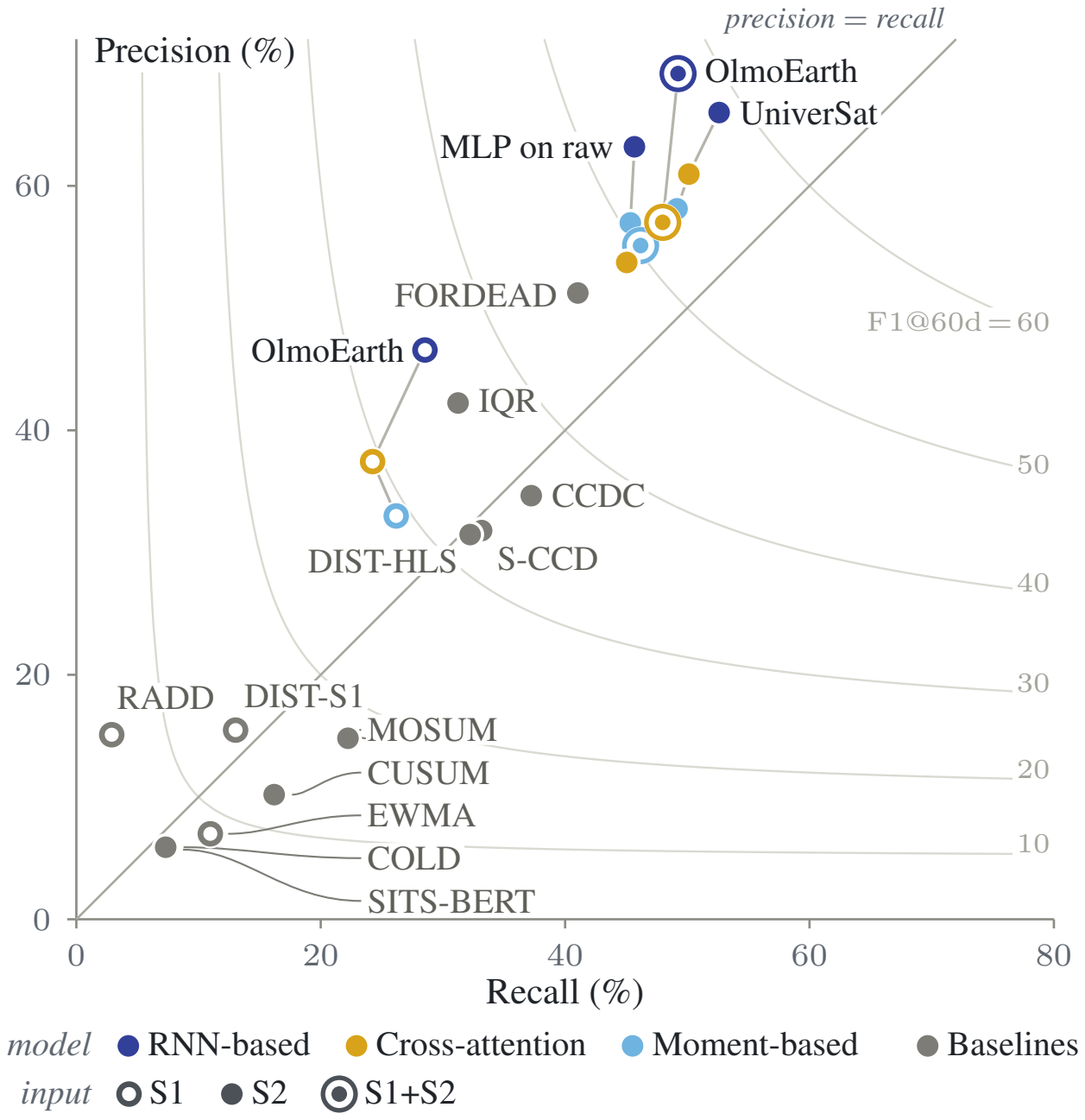

\begingroup
\usepgfplotslibrary{groupplots}
\definecolor{PRrnn}{HTML}{33409A}
\definecolor{PRquery}{HTML}{D8A31A}
\definecolor{PRmoment}{HTML}{6FB3E0}
\definecolor{PRkey}{HTML}{4B5157}
\definecolor{PRInk}{HTML}{1F2328}
\definecolor{PRMute}{HTML}{5F6670}
\definecolor{PRAxis}{HTML}{8C8B85}
\definecolor{PRIso}{HTML}{DAD9D2}
\definecolor{PRIsoText}{HTML}{A3A29B}
\definecolor{PRDiag}{HTML}{A9A8A0}
\definecolor{PRLink}{HTML}{B5B3AB}
\def\PRfont{\fontsize{7.5}{9}\selectfont}
\newcommand{\PRsone}[1]{\fill[white] (0,0) circle[radius=3.2pt];
    \draw[#1, line width=1.25pt] (0,0) circle[radius=2.15pt];}
\newcommand{\PRstwo}[1]{\filldraw[fill=#1, draw=white, line width=0.7pt] (0,0) circle[radius=2.7pt];}
\newcommand{\PRboth}[1]{\fill[white] (0,0) circle[radius=4.2pt];
    \draw[#1, line width=1pt] (0,0) circle[radius=3.55pt];
    \fill[#1] (0,0) circle[radius=1.7pt];}
\newcommand{\SPRload}[4]{%
    \pgfplotstablegetelem{#3}{class_recall_#4_2m}\of#2%
    \pgfmathsetmacro{\PRtmp}{100*\pgfplotsretval}%
    \expandafter\global\expandafter\let\csname PRr#1\endcsname\PRtmp
    \pgfplotstablegetelem{#3}{class_precision_#4_2m}\of#2%
    \pgfmathsetmacro{\PRtmp}{100*\pgfplotsretval}%
    \expandafter\global\expandafter\let\csname PRp#1\endcsname\PRtmp}
\newcommand{\PRat}[1]{axis cs:\csname PRr#1\endcsname,\csname PRp#1\endcsname}
\newcommand{\PRpoint}[3]{\begin{scope}[shift={(\PRat{#3})}]#1{#2}\end{scope}}
\newcommand{\PRlabel}[5]{\node[anchor=#2, fill=white, inner sep=0.7pt, rounded corners=1pt,
    font=\PRfont, text=PRInk, xshift=#3, yshift=#4] at (\PRat{#1}) {#5};}
\newcommand{\PRline}[3]{\draw[PRLink, line width=0.6pt, line join=round]
    (\PRat{#1}) -- (\PRat{#2}) -- (\PRat{#3});}
\newcommand{\PRlink}[3]{%
    \pgfmathtruncatemacro{\PRmid}{((\csname PRp#1\endcsname)-(\csname PRp#2\endcsname))*((\csname PRp#1\endcsname)-(\csname PRp#3\endcsname)) <= 0 ? 1 :
        (((\csname PRp#2\endcsname)-(\csname PRp#1\endcsname))*((\csname PRp#2\endcsname)-(\csname PRp#3\endcsname)) <= 0 ? 2 : 3)}%
    \ifcase\PRmid\or\PRline{#2}{#1}{#3}\or\PRline{#1}{#2}{#3}\else\PRline{#1}{#3}{#2}\fi}
\pgfplotstableread[col sep=comma]{data/rnn_results_20261105.csv}\PRrnnTab
\pgfplotstableread[col sep=comma]{data/ca2_five_fold_operational_results.csv}\PRqueryTab
\pgfplotstableread[col sep=comma]{data/moment_results_all_folds.csv}\PRmomentTab
\pgfplotsforeachungrouped \c/\C in {clear_cut/ClearCut, thinning/Thinning, salvage/Salvage,
        wildfire/Wildfire, wind/Wind, biotic/Biotic}{%
    \SPRload{RnnU\C}{\PRrnnTab}{0}{\c}\SPRload{RnnR\C}{\PRrnnTab}{6}{\c}%
    \SPRload{RnnO\C}{\PRrnnTab}{13}{\c}\SPRload{RnnB\C}{\PRrnnTab}{7}{\c}%
    \SPRload{QueryU\C}{\PRqueryTab}{1}{\c}\SPRload{QueryR\C}{\PRqueryTab}{9}{\c}%
    \SPRload{QueryO\C}{\PRqueryTab}{3}{\c}\SPRload{QueryB\C}{\PRqueryTab}{5}{\c}%
    \SPRload{MomentU\C}{\PRmomentTab}{15}{\c}\SPRload{MomentR\C}{\PRmomentTab}{7}{\c}%
    \SPRload{MomentO\C}{\PRmomentTab}{3}{\c}\SPRload{MomentB\C}{\PRmomentTab}{4}{\c}%
}
\newcommand{\SPRiso}[1]{\addplot[PRIso, line width=0.45pt, smooth, forget plot,
    variable=\t, domain=0:1, samples=50]
    ({#1*100/(200-#1)+(100-#1*100/(200-#1))*\t^1.6},
     {#1*(#1*100/(200-#1)+(100-#1*100/(200-#1))*\t^1.6)/(2*(#1*100/(200-#1)+(100-#1*100/(200-#1))*\t^1.6)-#1)});}
\tikzset{PRisolabel/.style={anchor=south east, inner sep=0.8pt, fill=white, outer sep=0pt, yshift=-0.4pt,
    font=\fontsize{6.5}{7.5}\selectfont, text=PRIsoText}}
\newcommand{\SPRbody}[2]{%
    \SPRiso{20}\SPRiso{40}\SPRiso{60}\SPRiso{80}
    \node[PRisolabel] at (axis cs:100,11.111) {$20$};
    \node[PRisolabel] at (axis cs:100,25) {$40$};
    \node[PRisolabel] at (axis cs:100,42.857) {$60$};
    \node[PRisolabel] at (axis cs:100,66.667) {$\mathrm{F1@60d}\!=\!80$};
    \draw[PRDiag, line width=0.5pt] (axis cs:0,0) -- (axis cs:100,100);
    \node[anchor=south west, inner sep=0, xshift=-1pt, yshift=4pt, font=\PRfont, text=PRInk]
        at (axis cs:0,100) {\classtag{#1}{#2}};
    \PRlink{MomentO#1}{QueryO#1}{RnnO#1}\PRlink{MomentU#1}{QueryU#1}{RnnU#1}
    \PRlink{MomentB#1}{QueryB#1}{RnnB#1}\PRlink{MomentR#1}{QueryR#1}{RnnR#1}
    \PRpoint{\PRsone}{PRmoment}{MomentO#1}\PRpoint{\PRstwo}{PRmoment}{MomentR#1}
    \PRpoint{\PRstwo}{PRmoment}{MomentU#1}\PRpoint{\PRboth}{PRmoment}{MomentB#1}
    \PRpoint{\PRsone}{PRquery}{QueryO#1}\PRpoint{\PRstwo}{PRquery}{QueryR#1}
    \PRpoint{\PRstwo}{PRquery}{QueryU#1}\PRpoint{\PRboth}{PRquery}{QueryB#1}
    \PRpoint{\PRsone}{PRrnn}{RnnO#1}\PRpoint{\PRstwo}{PRrnn}{RnnR#1}
    \PRpoint{\PRstwo}{PRrnn}{RnnU#1}\PRpoint{\PRboth}{PRrnn}{RnnB#1}}
\def\SPRrO{3.4pt}\def\SPRrS{3.2pt}\def\SPRrB{4.4pt}
\definecolor{PRLead}{HTML}{8C8B85}
\newcommand{\SPRname}[6]{\node[anchor=#3, fill=white, inner sep=0.7pt, rounded corners=1pt,
        font=\PRfont, text=PRInk, xshift=#4*1.295pt, yshift=#5*1.295pt] (SPRn) at (\PRat{#1}) {#6};
    \draw[PRLead, line width=0.4pt, shorten <=#2, shorten >=0.4pt] (\PRat{#1}) -- (SPRn.#3);}
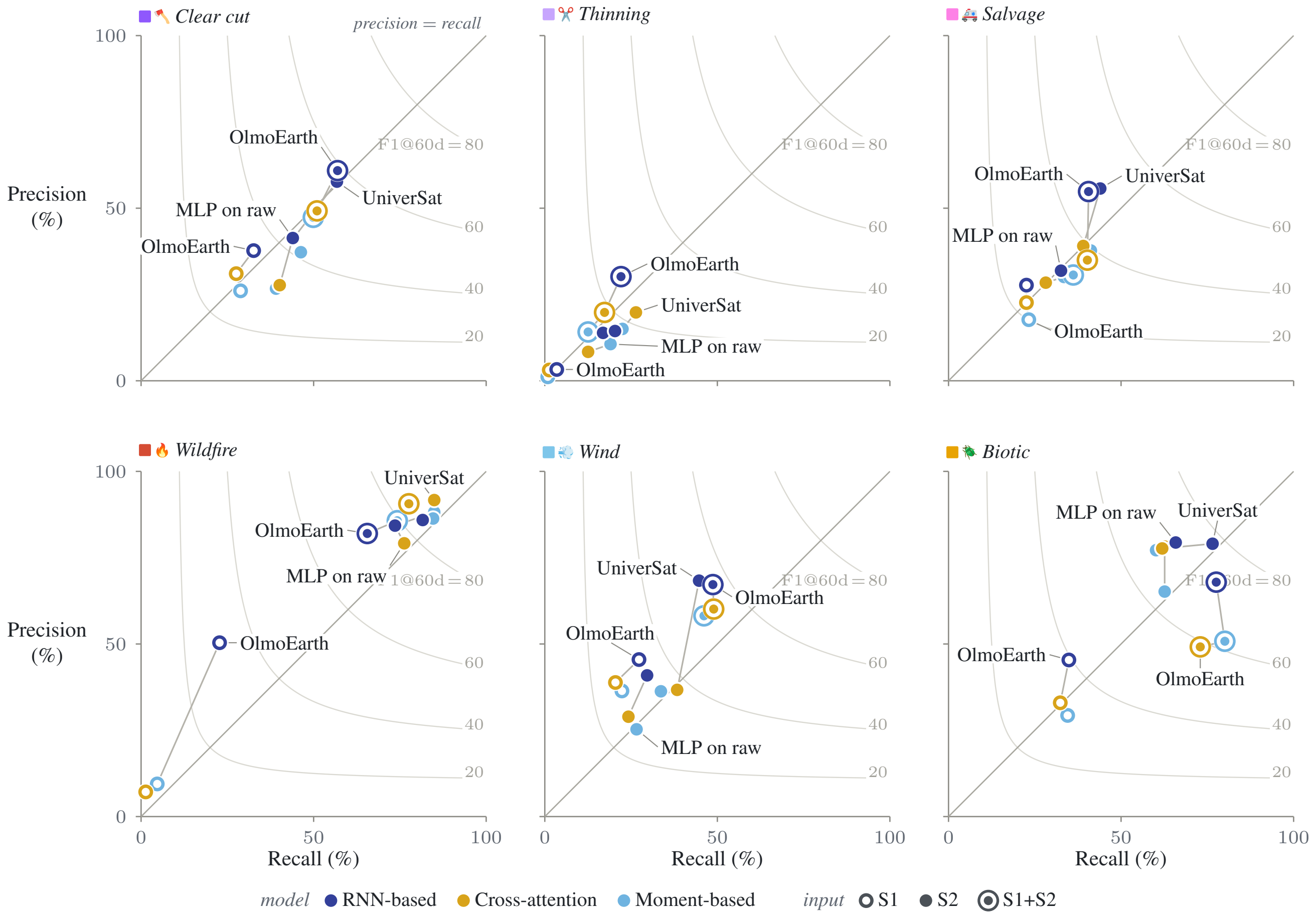
\begin{figure*}[!tp]
    \centering
    \begin{tikzpicture}
    \begin{groupplot}[
        group style={group size=3 by 2, horizontal sep=22pt, vertical sep=34pt,
            xticklabels at=edge bottom, yticklabels at=edge left},
        scale only axis, width=129.5pt, height=129.5pt,
        xmin=0, xmax=100, ymin=0, ymax=100, clip=false,
        xtick={0,50,100}, ytick={0,50,100},
        axis lines=left, axis line style={draw=PRAxis, line width=0.5pt, -},
        tick align=outside, major tick length=2pt, tick style={draw=PRAxis, line width=0.5pt},
        tick label style={font=\fontsize{7}{8}\selectfont, text=PRMute},
    ]
    \nextgroupplot
    \SPRbody{ClearCut}{Clear cut}
    \SPRname{RnnBClearCut}{\SPRrB}{south east}{-4.9}{7.1}{OlmoEarth}
    \SPRname{RnnUClearCut}{\SPRrS}{west}{6.6}{-4.6}{UniverSat}
    \SPRname{RnnRClearCut}{\SPRrS}{south east}{-4}{5.6}{MLP on raw}
    \SPRname{RnnOClearCut}{\SPRrO}{east}{-6.1}{1.3}{OlmoEarth}
    \node[anchor=south east, inner sep=1pt, font=\fontsize{6.5}{7.5}\selectfont\itshape, text=PRMute]
        at (axis cs:99.5,100) {precision $=$ recall};
    \node[anchor=east, align=center, font=\fontsize{8}{9.6}\selectfont, text=PRInk]
        at (axis description cs:-0.13,0.5) {Precision\\(\%)};
    \nextgroupplot
    \SPRbody{Thinning}{Thinning}
    \SPRname{RnnBThinning}{\SPRrB}{west}{7.9}{3.8}{OlmoEarth}
    \SPRname{QueryUThinning}{\SPRrS}{west}{6.6}{2.2}{UniverSat}
    \SPRname{MomentRThinning}{\SPRrS}{west}{14}{-0.6}{MLP on raw}
    \SPRname{RnnOThinning}{\SPRrO}{west}{5}{0}{OlmoEarth}
    \nextgroupplot
    \SPRbody{Salvage}{Salvage}
    \SPRname{RnnBSalvage}{\SPRrB}{east}{-6.6}{5.2}{OlmoEarth}
    \SPRname{RnnUSalvage}{\SPRrS}{west}{6.5}{3.8}{UniverSat}
    \SPRname{RnnRSalvage}{\SPRrS}{south east}{-1.6}{7.6}{MLP on raw}
    \SPRname{MomentOSalvage}{\SPRrO}{west}{6.7}{-3.2}{OlmoEarth}
    \nextgroupplot[xlabel={Recall (\%)}, xlabel style={font=\fontsize{8}{9.6}\selectfont, text=PRInk, yshift=4pt}]
    \SPRbody{Wildfire}{Wildfire}
    \SPRname{RnnBWildfire}{\SPRrB}{east}{-6.1}{1}{OlmoEarth}
    \SPRname{QueryRWildfire}{\SPRrS}{north east}{-4.3}{-6.7}{MLP on raw}
    \SPRname{QueryUWildfire}{\SPRrS}{south}{-2.9}{3.8}{UniverSat}
    \SPRname{RnnOWildfire}{\SPRrO}{west}{5.3}{0}{OlmoEarth}
    \node[anchor=east, align=center, font=\fontsize{8}{9.6}\selectfont, text=PRInk]
        at (axis description cs:-0.13,0.5) {Precision\\(\%)};
    \nextgroupplot[xlabel={Recall (\%)}, xlabel style={font=\fontsize{8}{9.6}\selectfont, text=PRInk, yshift=4pt}]
    \SPRbody{Wind}{Wind}
    \SPRname{RnnUWind}{\SPRrS}{east}{-5.7}{3.7}{UniverSat}
    \SPRname{RnnBWind}{\SPRrB}{west}{5.8}{-3.7}{OlmoEarth}
    \SPRname{RnnOWind}{\SPRrO}{south}{-8.3}{5}{OlmoEarth}
    \SPRname{MomentRWind}{\SPRrS}{west}{6.4}{-5.3}{MLP on raw}
    \nextgroupplot[xlabel={Recall (\%)}, xlabel style={font=\fontsize{8}{9.6}\selectfont, text=PRInk, yshift=4pt}]
    \SPRbody{Biotic}{Biotic}
    \SPRname{RnnUBiotic}{\SPRrS}{south}{1.5}{7}{UniverSat}
    \SPRname{RnnRBiotic}{\SPRrS}{south east}{-4.8}{6.1}{MLP on raw}
    \SPRname{QueryBBiotic}{\SPRrB}{north}{0}{-6.5}{OlmoEarth}
    \SPRname{RnnOBiotic}{\SPRrO}{east}{-5.9}{1.6}{OlmoEarth}
    \end{groupplot}
    \node[anchor=north, inner sep=0, font=\PRfont, text=PRInk, yshift=-4pt] at (current bounding box.south) {%
        \textcolor{PRMute}{\itshape model}\hspace{5pt}%
        \tikz[baseline=-0.6ex]{\PRstwo{PRrnn}}\,RNN-based\hspace{7pt}%
        \tikz[baseline=-0.6ex]{\PRstwo{PRquery}}\,Cross-attention\hspace{7pt}%
        \tikz[baseline=-0.6ex]{\PRstwo{PRmoment}}\,Moment-based\hspace{18pt}%
        \textcolor{PRMute}{\itshape input}\hspace{5pt}%
        \tikz[baseline=-0.6ex]{\PRsone{PRkey}}\,S1\hspace{7pt}%
        \tikz[baseline=-0.6ex]{\PRstwo{PRkey}}\,S2\hspace{7pt}%
        \tikz[baseline=-0.6ex]{\PRboth{PRkey}}\,S1+S2};
    \end{tikzpicture}
    \caption{\textbf{Class-wise precision--recall.} Precision and recall of benchmarked models at the two-month horizon, by disturbance class. Most approaches confidently detect fire and biotic disturbances, but thinning, salvage and windthrow remain challenging.}
    \label{fig:suppl-precision-recall}
\end{figure*}
\endgroup

\paragraph{Precision and recall.}
We tune all methods for two-month detection F1. At this operating point, all our models produce fewer false alarms than missed disturbances, while 8 of the 12 baselines show the opposite pattern (\cref{fig:precision-recall}).
S1-only models perform worse across all agents and are particularly weak on Thinning and Wildfire (\cref{fig:suppl-precision-recall}).

\begin{table*}[t]
    \centering
    \caption{\textbf{Per-class attribution.} Recurrent models evaluated on \NSITESSCORED locations and pooled over \NFOLDS folds. Each class reports F1 (\%) at two months (2m) and one year (1y), and the median correct-agent alert lag in days among its one-year matches. Early lags retain negative values; lag is undefined for Biotic.}
    \label{tab:suppl-attribution-lag}
    \footnotesize
    \tablenumsetup
    \settowidth{\TLagW}{\textbf{44.5}}
    \setlength{\groupindent}{\frozenindent}
    \renewcommand{\arraystretch}{0.92}
    \begin{tabularx}{\textwidth}{@{}Xl*{5}{NNL}NN@{}}
        \toprule
        Model & Input
        & \multicolumn{3}{c}{Clear cut} & \multicolumn{3}{c}{Thinning}
        & \multicolumn{3}{c}{Salvage} & \multicolumn{3}{c}{Wildfire}
        & \multicolumn{3}{c}{Wind} & \multicolumn{2}{c}{Biotic} \\
        \cmidrule(lr){3-5} \cmidrule(lr){6-8} \cmidrule(lr){9-11}
        \cmidrule(lr){12-14} \cmidrule(lr){15-17} \cmidrule(l){18-19}
        & & \chdr{@60d} & \chdr{@1y} & \chdr{Lag (d)}
          & \chdr{@60d} & \chdr{@1y} & \chdr{Lag (d)}
          & \chdr{@60d} & \chdr{@1y} & \chdr{Lag (d)}
          & \chdr{@60d} & \chdr{@1y} & \chdr{Lag (d)}
          & \chdr{@60d} & \chdr{@1y} & \chdr{Lag (d)}
          & \chdr{@60d} & \chdr{@1y} \\
        \midrule
        \hspace{\groupindent}MLP on raw & S2 & 42.6 & 61.0 & 25 & 15.2 & 34.8 & 77 & 32.2 & 48.7 & 30 & 78.6 & 86.8 & 12 & 34.4 & 57.0 & 50 & 72.0 & 75.3 \\
        \ZEBRAROW \frozenrow{}UniverSat & S2 & 57.2 & 69.6 & 5 & 16.9 & 38.4 & 68 & \textbf{49.1} & \textbf{62.2} & 21 & 83.7 & \textbf{89.5} & 7 & 54.1 & 63.4 & \textbf{12} & \textbf{77.8} & \textbf{81.0} \\
        \frozenrow{}OlmoEarth & S2 & \textbf{62.6} & \textbf{72.7} & \textbf{2} & \textbf{21.8} & \textbf{40.8} & \textbf{44.5} & 44.3 & 59.2 & \textbf{20} & \textbf{84.8} & 88.7 & \textbf{5} & \textbf{54.9} & \textbf{66.8} & \textbf{12} & 73.3 & 77.7 \\
        \ZEBRAROW \frozenrow{}OlmoEarth & S1 & 35.0 & 52.0 & 33 & 3.4 & 10.5 & 104 & 24.9 & 39.1 & 40 & 31.3 & 52.1 & 49 & 34.1 & 41.5 & 22 & 39.4 & 43.2 \\
        \bottomrule
    \end{tabularx}
\end{table*}

\paragraph{Per-class attribution.}
\Cref{tab:suppl-attribution-lag} reports class-wise attribution F1 and correct-agent alert lag for the raw-band model and three frozen-encoder models. Wildfire has the highest two-month F1 within each of the three S2 models, whereas Thinning records the lowest F1 at both horizons for every model. Both frozen S2 encoders raise two-month attribution F1 above raw S2 bands for every class, and have shorter median correct-agent alert lags than OlmoEarth S1 for every point-event class. Lags reflect only matched attribution alerts at \HORIZONLONG. Biotic segments are excluded because their onset is gradual. Each model's lag is computed from its own matched events, so lags should be read together with F1.

\begin{figure*}[t]
    \centering
    \begingroup
\pgfplotstableread[col sep=comma]{data/attribution_confusion_1y.csv}\confusiondata
\definecolor{confusionamber}{RGB}{228,145,42}
\definecolor{confusionteal}{RGB}{30,114,113}
\definecolor{confusiongrid}{HTML}{E3E9EE}
\definecolor{confusionrule}{HTML}{8997A6}

\def\confusionmax{430}
\begin{tikzpicture}[x=\dimexpr\textwidth/19\relax,y=12pt,
    every node/.style={font=\footnotesize,text=black,inner sep=0pt}]
    \foreach \offset/\firstrow/\model in {0/0/UniverSat S2,8/7/OlmoEarth S1} {
        \begin{scope}[shift={(\offset,0)}]
            \foreach \row in {0,...,6} {
                \pgfmathtruncatemacro{\csvrow}{\firstrow+\row}
                \foreach \col in {0,...,6} {
                    \ifnum\numexpr\row+\col\relax=12\relax
                        \def\cellcount{\textendash}
                        \def\cellfill{black!7}
                    \else
                        \pgfmathtruncatemacro{\csvcol}{\col+2}
                        \pgfplotstablegetelem{\csvrow}{[index]\csvcol}\of\confusiondata
                        \edef\cellcount{\pgfplotsretval}
                        \pgfmathsetmacro{\strength}{76*sqrt(\cellcount/\confusionmax)}
                        \edef\cellfill{confusionamber!\strength}
                    \fi
                    \ifnum\row=\col\relax
                        \ifnum\row<6\relax
                            \def\cellfill{confusionteal!16}
                            \edef\cellcount{\noexpand\textbf{\cellcount}}
                        \fi
                    \fi
                    \fill[\cellfill] (\col,-\row) rectangle +(1,-1);
                    \node at ({\col+0.5},{-\row-0.5}) {\cellcount};
                }
            }
            \foreach \edge in {0,...,7} {
                \draw[confusiongrid,line width=0.3pt]
                    (\edge,0) -- (\edge,-7) (0,-\edge) -- (7,-\edge);
            }
            \draw[confusionrule,line width=0.6pt] (6,0) -- (6,-7) (0,-6) -- (7,-6);
            \node[font=\small\bfseries] at (3.5,2) {\model};
            \foreach \col/\key in {0/ClearCut,1/Thinning,2/Salvage,3/Wildfire,4/Wind,5/Biotic} {
                \node at ({\col+0.5},0.68) {\classicon{\key}};
            }
            \node[font=\scriptsize] at (6.5,0.68) {No alert};
        \end{scope}
    }
    \foreach \row/\key/\agent in {0/ClearCut/Clear cut,1/Thinning/Thinning,2/Salvage/Salvage,
        3/Wildfire/Wildfire,4/Wind/Wind,5/Biotic/Biotic} {
        \node at (-0.45,{-\row-0.5}) {\classicon{\key}};
        \node[anchor=east] at (-0.85,{-\row-0.5}) {\agent};
    }
    \node[anchor=east] at (-0.18,-6.5) {No matched event};
    \node[rotate=90] at (-3.65,-3.5) {Annotated class};
    \node at (7.5,-8) {Alert class};
\end{tikzpicture}
\endgroup
    \caption{\textbf{One-year attribution confusion.} Counts pooled over \NFOLDS folds using class-agnostic matching of attributed alerts. Each matched disturbance contributes once per predicted class. The last column counts missed disturbances and the last row counts unmatched alerts.}
    \label{fig:suppl-attribution-confusion}
\end{figure*}

\Cref{fig:suppl-attribution-confusion} reports one-year confusion counts for UniverSat S2 and OlmoEarth S1. Both models sometimes label Wind and Biotic disturbances as Salvage: OlmoEarth S1 misassigns 90 disturbances of each class, compared with 49 Wind and 48 Biotic for UniverSat S2. OlmoEarth S1 also leaves more Thinning and Salvage disturbances without a matched attributed alert. A disturbance can receive multiple predicted classes, so row totals can exceed the disturbance count.

\begin{figure}[t]
    \centering
    \pgfplotsset{colormap/viridis}
    \begin{tikzpicture}
    \begin{axis}[
        width=\columnwidth+12.6pt, height=0.8933\columnwidth,
        xmin=0, xmax=82, ymin=44, ymax=78,
        xlabel={Median detection lag (days)}, ylabel={F1@1y (\%)},
        xtick={0,20,...,80}, ytick={45,50,...,75},
        tick label style={font=\scriptsize}, label style={font=\small},
        axis line style={draw=THair}, tick style={draw=THair},
        grid=major, grid style={draw=TBand},
        legend style={font=\scriptsize, at={(0.98,0.04)},
            anchor=south east, draw=none, fill=white, legend columns=2,
            cells={anchor=west}},
    ]
    \pgfplotscolormapaccess[0:1000]{0}{viridis}
    \definecolor{Filter01}{rgb}{\pgfmathresult}
    \addplot[color=Filter01, thick, draw opacity=0.2, mark=*, mark size=2pt,
        mark options={opacity=0.2}] coordinates {
        (10.0,46.616742444504)
        (15,55.457227138643)
        (28,63.178145440554)
        (42.0,67.714225853761)
        (70,71.617312072893)
    };
    \addlegendentry{$\eta_c=0.1$}
    \pgfplotscolormapaccess[0:1000]{250}{viridis}
    \definecolor{Filter03}{rgb}{\pgfmathresult}
    \addplot[color=Filter03, thick, draw opacity=0.2, mark=*, mark size=2pt,
        mark options={opacity=0.2}] coordinates {
        (7,60.964285714286)
        (15.0,66.285013289716)
        (30,71.02552619794)
        (45,72.276764843385)
        (72,73.058013765978)
    };
    \addlegendentry{$\eta_c=0.3$}
    \pgfplotscolormapaccess[0:1000]{500}{viridis}
    \definecolor{Filter05}{rgb}{\pgfmathresult}
    \addplot[color=Filter05, thick, draw opacity=0.2, mark=*, mark size=2pt,
        mark options={opacity=0.2}] coordinates {
        (8,66.127728375101)
        (15,70.381100958324)
        (30,72.658467360454)
        (45.0,73.532992451911)
        (73,72.639593908629)
    };
    \addlegendentry{$\eta_c=0.5$}
    \pgfplotscolormapaccess[0:1000]{750}{viridis}
    \definecolor{Filter07}{rgb}{\pgfmathresult}
    \addplot[color=Filter07, thick, draw opacity=0.2, mark=*, mark size=2pt,
        mark options={opacity=0.2}] coordinates {
        (10,70.846256092158)
        (17.0,72.654218860789)
        (30.0,73.518564052127)
        (45.0,72.887767969735)
        (73,71.417343463453)
    };
    \addlegendentry{$\eta_c=0.7$}
    \definecolor{Filter09}{HTML}{E69F00}
    \addplot[color=Filter09, thick, draw opacity=0.2, mark=*, mark size=2pt,
        mark options={opacity=0.2}] coordinates {
        (12,72.806592341251)
        (20.0,72.078411661221)
        (34.5,71.302083333333)
        (50.0,70.27027027027)
        (75.0,67.469879518072)
    };
    \addlegendentry{$\eta_c=0.9$}
    \addplot[only marks, color=Filter03, mark=*, mark size=2pt, forget plot]
        coordinates {(7,60.964285714286)};
    \addplot[only marks, color=Filter05, mark=*, mark size=2pt, forget plot]
        coordinates {(8,66.127728375101) (45,73.532992451911)};
    \addplot[only marks, color=Filter07, mark=*, mark size=2pt, forget plot]
        coordinates {(10,70.846256092158) (30,73.518564052127)};
    \addplot[only marks, color=Filter09, mark=*, mark size=2pt, forget plot]
        coordinates {(12,72.806592341251)};
    \addplot[red, thick, no marks] coordinates {
        (7,60.964285714286)
        (8,66.127728375101)
        (10,70.846256092158)
        (12,72.806592341251)
        (30.0,73.518564052127)
        (45.0,73.532992451911)
    };
    \addlegendentry{Pareto front}
    \addplot[only marks, red, thick, mark=o, mark size=4pt]
        coordinates {(12,72.806592341251)};
    \addlegendentry{Selected filter}
    \node[font=\scriptsize, text=Filter01,
        fill=white, inner sep=0.5pt, xshift=0pt, yshift=-9pt]
        at (axis cs:10.0,46.616742444504) {1};
    \node[font=\scriptsize, text=Filter01,
        fill=white, inner sep=0.5pt, xshift=0pt, yshift=-9pt]
        at (axis cs:15,55.457227138643) {2};
    \node[font=\scriptsize, text=Filter01,
        fill=white, inner sep=0.5pt, xshift=0pt, yshift=-9pt]
        at (axis cs:28,63.178145440554) {4};
    \node[font=\scriptsize, text=Filter01,
        fill=white, inner sep=0.5pt, xshift=0pt, yshift=-9pt]
        at (axis cs:42.0,67.714225853761) {6};
    \node[font=\scriptsize, text=Filter01,
        fill=white, inner sep=0.5pt, xshift=0pt, yshift=-9pt]
        at (axis cs:70,71.617312072893) {10};
    \node[font=\scriptsize, text=Filter03,
        fill=white, inner sep=0.5pt, xshift=-7pt, yshift=5pt]
        at (axis cs:7,60.964285714286) {1};
    \node[font=\scriptsize, text=Filter03,
        fill=white, inner sep=0.5pt, xshift=-7pt, yshift=5pt]
        at (axis cs:15.0,66.285013289716) {2};
    \node[font=\scriptsize, text=Filter03,
        fill=white, inner sep=0.5pt, xshift=-7pt, yshift=5pt]
        at (axis cs:30,71.02552619794) {4};
    \node[font=\scriptsize, text=Filter03,
        fill=white, inner sep=0.5pt, xshift=-7pt, yshift=5pt]
        at (axis cs:45,72.276764843385) {6};
    \node[font=\scriptsize, text=Filter03,
        fill=white, inner sep=0.5pt, xshift=-8pt, yshift=3pt]
        at (axis cs:72,73.058013765978) {10};
    \node[font=\scriptsize, text=Filter05,
        fill=white, inner sep=0.5pt, xshift=0pt, yshift=10pt]
        at (axis cs:8,66.127728375101) {1};
    \node[font=\scriptsize, text=Filter05,
        fill=white, inner sep=0.5pt, xshift=0pt, yshift=-7pt]
        at (axis cs:15,70.381100958324) {2};
    \node[font=\scriptsize, text=Filter05,
        fill=white, inner sep=0.5pt, xshift=0pt, yshift=10pt]
        at (axis cs:30,72.658467360454) {4};
    \node[font=\scriptsize, text=Filter05,
        fill=white, inner sep=0.5pt, xshift=0pt, yshift=10pt]
        at (axis cs:45.0,73.532992451911) {6};
    \node[font=\scriptsize, text=Filter05,
        fill=white, inner sep=0.5pt, xshift=9pt, yshift=6pt]
        at (axis cs:73,72.639593908629) {10};
    \node[font=\scriptsize, text=Filter07,
        fill=white, inner sep=0.5pt, xshift=-6pt, yshift=-4pt]
        at (axis cs:10,70.846256092158) {1};
    \node[font=\scriptsize, text=Filter07,
        fill=white, inner sep=0.5pt, xshift=1pt, yshift=10pt]
        at (axis cs:17.0,72.654218860789) {2};
    \node[font=\scriptsize, text=Filter07,
        fill=white, inner sep=0.5pt, xshift=8pt, yshift=0pt]
        at (axis cs:30.0,73.518564052127) {4};
    \node[font=\scriptsize, text=Filter07,
        fill=white, inner sep=0.5pt, xshift=7pt, yshift=-6pt]
        at (axis cs:45.0,72.887767969735) {6};
    \node[font=\scriptsize, text=Filter07,
        fill=white, inner sep=0.5pt, xshift=7pt, yshift=-6pt]
        at (axis cs:73,71.417343463453) {10};
    \node[font=\scriptsize, text=Filter09,
        fill=white, inner sep=0.5pt, xshift=-2pt, yshift=10pt]
        at (axis cs:12,72.806592341251) {1};
    \node[font=\scriptsize, text=Filter09,
        fill=white, inner sep=0.5pt, xshift=0pt, yshift=-10pt]
        at (axis cs:20.0,72.078411661221) {2};
    \node[font=\scriptsize, text=Filter09,
        fill=white, inner sep=0.5pt, xshift=0pt, yshift=-10pt]
        at (axis cs:34.5,71.302083333333) {4};
    \node[font=\scriptsize, text=Filter09,
        fill=white, inner sep=0.5pt, xshift=0pt, yshift=-10pt]
        at (axis cs:50.0,70.27027027027) {6};
    \node[font=\scriptsize, text=Filter09,
        fill=white, inner sep=0.5pt, xshift=0pt, yshift=-10pt]
        at (axis cs:75.0,67.469879518072) {10};
    \end{axis}
    \end{tikzpicture}
    \caption{\textbf{Filter calibration.} One-year performance of UniverSat S2 GRU on fold-0 validation data. Curves group configurations by probability threshold $\eta_c$, and point labels give counter thresholds $\mu_c$. The filter is selected to maximize F1@60d (red outline).}
    \label{fig:filter-calibration-curves}
\end{figure}
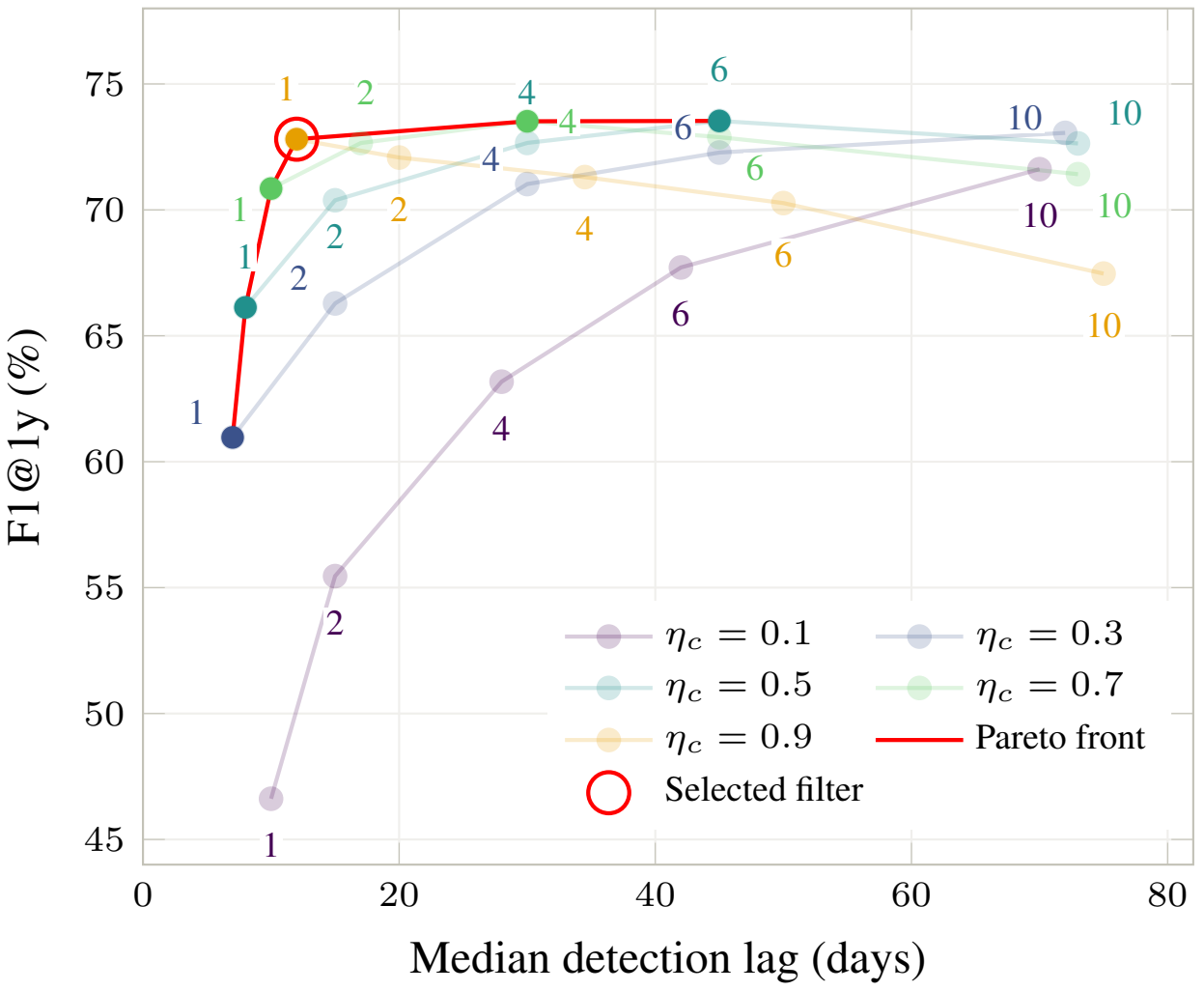

\begingroup
\begin{figure}[t]
    \centering
    \newsavebox{\filterfoldkey}
    \begin{lrbox}{\filterfoldkey}
        \begin{tikzpicture}[x=1pt,y=1pt,font=\scriptsize]
            \pgfmathsetmacro{\foldkeyx}{0}
            \foreach \folds in {1,2,3,4,5} {
                \pgfmathsetmacro{\foldkeyr}{2*sqrt(\folds)}
                \filldraw[draw=white, fill=gray!55, line width=0.3pt]
                    (\foldkeyx+\foldkeyr,0) circle[radius=\foldkeyr pt];
                \node[anchor=west, inner sep=1.2pt] at (\foldkeyx+2*\foldkeyr,0)
                    {\folds};
                \pgfmathparse{\foldkeyx+2*\foldkeyr+9}
                \xdef\foldkeyx{\pgfmathresult}
            }
            \node[anchor=south, inner sep=1pt] at (18pt,6.5pt) {Folds};
        \end{tikzpicture}
    \end{lrbox}
    \begin{tikzpicture}
        \newcommand{\filterbubble}[5]{%
            \filldraw[fill=cls#1, draw=white, line width=0.4pt,
                shift={(#5pt,0pt)}]
                (axis cs:#2,#3) circle[radius=#4pt];}
        \begin{axis}[
            width=\columnwidth-33.7pt,
            height=0.6416\columnwidth,
            scale only axis,
            font=\footnotesize,
            xlabel={Probability threshold $\eta_c$},
            ylabel={Confirmation threshold $\mu_c$},
            xmin=0.04, xmax=0.97,
            ymin=0.5, ymax=10.8,
            xtick={0.1,0.3,0.5,0.7,0.9},
            ytick={1,2,4,6,10},
            axis lines*=left,
            tick align=outside,
            grid=major,
            grid style={THair, thin},
            legend style={
                at={(0.03,0.97)}, anchor=north west,
                draw=none, fill=white, fill opacity=0.85,
                text opacity=1, font=\scriptsize,
                legend columns=2, legend cell align=left,
                column sep=6pt, row sep=2pt, inner sep=2pt},
        ]
            \addlegendimage{only marks, mark=*, mark size=1.8pt,
                mark options={fill=clsClearCut, draw=white, line width=0.3pt}}
            \addlegendentry{Clear cut}
            \addlegendimage{only marks, mark=*, mark size=1.8pt,
                mark options={fill=clsThinning, draw=white, line width=0.3pt}}
            \addlegendentry{Thinning}
            \addlegendimage{only marks, mark=*, mark size=1.8pt,
                mark options={fill=clsSalvage, draw=white, line width=0.3pt}}
            \addlegendentry{Salvage}
            \addlegendimage{only marks, mark=*, mark size=1.8pt,
                mark options={fill=clsWildfire, draw=white, line width=0.3pt}}
            \addlegendentry{Wildfire}
            \addlegendimage{only marks, mark=*, mark size=1.8pt,
                mark options={fill=clsWind, draw=white, line width=0.3pt}}
            \addlegendentry{Wind}
            \addlegendimage{only marks, mark=*, mark size=1.8pt,
                mark options={fill=clsBiotic, draw=white, line width=0.3pt}}
            \addlegendentry{Biotic}

            \filterbubble{ClearCut}{0.9}{1}{3.46}{-8.83}  %
            \filterbubble{ClearCut}{0.7}{1}{2.83}{-11.00}  %
            \filterbubble{Thinning}{0.7}{1}{4.00}{-2.17}  %
            \filterbubble{Thinning}{0.7}{2}{2.00}{-6.83}  %
            \filterbubble{Salvage}{0.9}{1}{2.83}{-0.54}  %
            \filterbubble{Salvage}{0.7}{1}{2.00}{5.83}  %
            \filterbubble{Salvage}{0.7}{2}{2.83}{0.00}  %
            \filterbubble{Wildfire}{0.9}{1}{4.00}{8.29}  %
            \filterbubble{Wildfire}{0.9}{2}{2.00}{0.00}  %
            \filterbubble{Wind}{0.7}{1}{2.00}{11.83}  %
            \filterbubble{Wind}{0.7}{2}{2.00}{6.83}  %
            \filterbubble{Wind}{0.5}{2}{3.46}{0.00}  %
            \filterbubble{Biotic}{0.9}{6}{4.47}{0.00}  %

            \node[anchor=north west, inner sep=2pt]
                at (axis description cs:0.03,0.53) {\usebox{\filterfoldkey}};
        \end{axis}
    \end{tikzpicture}
    \caption{\textbf{Per-class filter parameters.} For UniverSat S2 GRU, we maximize per class F1@60d by grid search on each fold's training split. Bubble area counts folds choosing the same pair, and classes with a common pair appear side by side. Parameters vary little across folds. Only Biotic uses a confirmation threshold above two.}
    \label{fig:suppl-filter-parameters}
\end{figure}
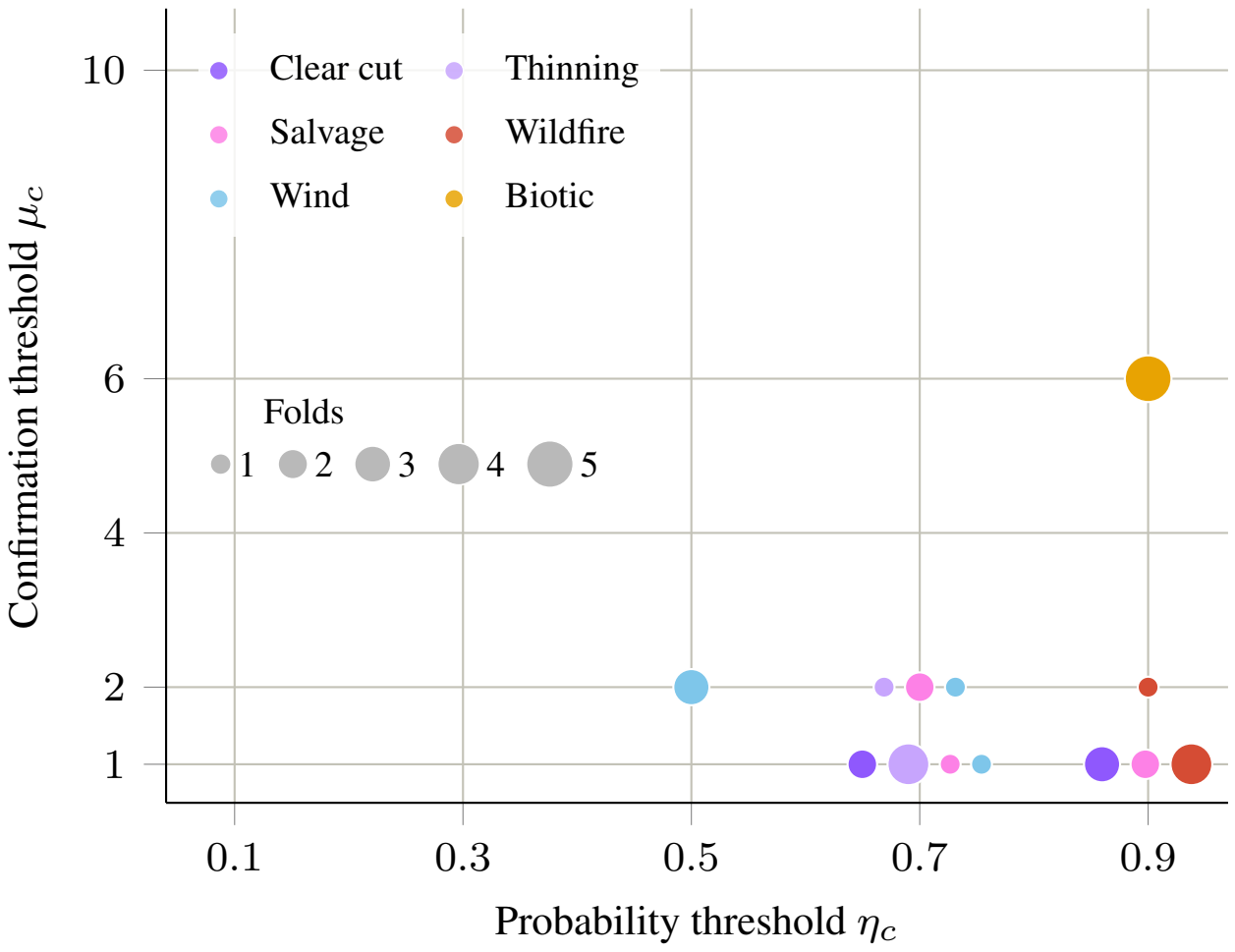
\endgroup

\paragraph{Alert filtering.}
On fold-0 validation data, higher counter confirmation thresholds $\mu_c$ delay detection for the UniverSat S2 GRU, while their impact on one-year binary F1 depends on the probability threshold $\eta_c$ (\cref{fig:filter-calibration-curves}).
The configuration chosen by two-month F1 therefore does not necessarily maximize one-year F1.
Across folds, the selected per-class thresholds are stable; only Biotic needs a confirmation threshold above two (\cref{fig:suppl-filter-parameters}), consistent with its gradual onset.

\begin{figure*}[!tp]
    \centering
    \begingroup \input{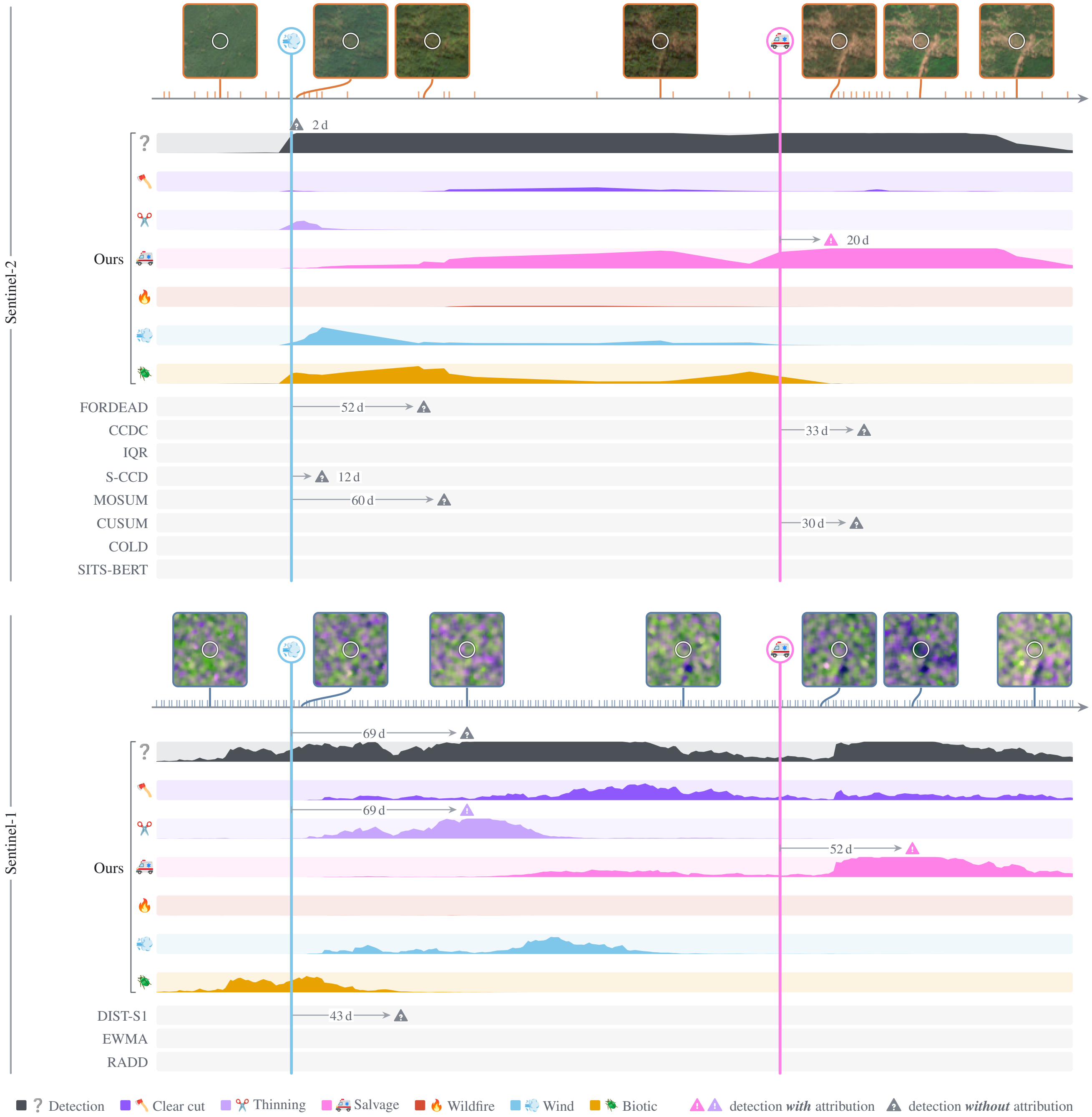}\endgroup
    \caption{\textbf{Detection and attribution in a two-event sequence.} Windthrow (23 Aug 2019) triggers a detection after 2 days for the UniverSat S2 GRU, with no class reaching its threshold, and a Thinning alert after 69 days for the OlmoEarth S1 GRU. Salvage logging (2 Mar 2020) is correctly attributed after 20 and 52 days, respectively. Ridges plot probabilities relative to $\eta_c$, with filled lanes indicating threshold exceedance. The top lane gives any-disturbance probability $1-p_{i,0}$.}
    \label{fig:suppl-timelines}
\end{figure*}

\begin{table*}[t]
    \centering
    \caption{\textbf{Metric design sensitivity.} Frozen-encoder GRUs, pooled over \NFOLDS folds; scores in \%. The two-year cohort has \NSITESTWOYEAR locations and \NDISTLONG disturbances. Single-alert variants retain the default cohort, with existing or train-refitted thresholds.}
    \label{tab:suppl-metric-sensitivity}
    \footnotesize
    \tablenumsetup
    \setlength{\tabcolsep}{9pt}
    \setlength{\groupindent}{\frozenindent}
    \renewcommand{\arraystretch}{0.92}
    \begin{tabularx}{\textwidth}{@{}X*{8}{N}Lr@{}}
        \toprule
        Protocol & \multicolumn{4}{c}{Two months} & \multicolumn{6}{c}{One year} \\
        \cmidrule(lr){2-5} \cmidrule(l){6-11}
        & \chdr{P} & \chdr{R} & \chdr{F1} & \chdr{mF1}
        & \chdr{P} & \chdr{R} & \chdr{F1} & \chdr{mF1} & \chdr{Lag (d)} & \chdr{$n$} \\
        \midrule
        \multicolumn{11}{@{}l}{\frozenrow{}\grouplabel{UniverSat (S2)}} \\
        \hspace{\groupindent}Official & 66.0 & 52.6 & 58.5 & 56.5 & 84.4 & 66.3 & 74.3 & 67.4 & 13 & 1319 \\
        \ZEBRAROW \hspace{\groupindent}Two-year cohort & 67.6 & \textbf{55.5} & \textbf{60.9} & \textbf{58.5} & 84.3 & \textbf{68.1} & \textbf{75.3} & \textbf{68.2} & 10 & 1115 \\
        \hspace{\groupindent}Single, fixed & \textbf{73.6} & 48.7 & 58.6 & 57.0 & \textbf{85.8} & 56.7 & 68.3 & 67.4 & \textbf{8} & 1140 \\
        \ZEBRAROW \hspace{\groupindent}Single, refitted & \textbf{73.6} & 48.7 & 58.6 & 57.3 & \textbf{85.8} & 56.7 & 68.3 & 67.5 & \textbf{8} & 1140 \\
        \midrule
        \multicolumn{11}{@{}l}{\frozenrow{}\grouplabel{OlmoEarth (S1)}} \\
        \hspace{\groupindent}Official & 46.6 & 28.5 & 35.4 & 28.0 & 66.6 & 40.7 & 50.5 & 39.7 & 41 & 777 \\
        \ZEBRAROW \hspace{\groupindent}Two-year cohort & 48.1 & \textbf{30.4} & \textbf{37.3} & \textbf{29.2} & 67.3 & \textbf{42.5} & \textbf{52.1} & \textbf{39.8} & 38 & 667 \\
        \hspace{\groupindent}Single, fixed & 50.3 & 25.0 & 33.4 & 27.9 & 69.3 & 34.5 & 46.1 & 39.0 & \textbf{35} & 691 \\
        \ZEBRAROW \hspace{\groupindent}Single, refitted & \textbf{53.8} & 23.9 & 33.1 & 28.0 & \textbf{75.8} & 33.6 & 46.6 & 38.8 & 40 & 663 \\
        \bottomrule
    \end{tabularx}
\end{table*}

\paragraph{Qualitative monitoring example.}
\Cref{fig:suppl-timelines} illustrates one validation location affected by a windthrow followed by salvage logging. The UniverSat S2 GRU detects the windthrow 2 days after the annotated date. Yet, it fails to name an agent, because its probability is spread across Biotic, Thinning and Wind without any class exceeding its threshold. The same model attributes the salvage logging 20 days after the annotated date. Here, the one-year rest period of our approach prevents a second binary detection. The OlmoEarth S1 GRU produces a Thinning alert 69 days after the windthrow and attributes the salvage logging after 52 days. Among the baselines, S-CCD detects the windthrow first, after 12 days.

\subsection{Sensitivity of the Evaluation Protocol}
\label{sec:suppl-sensitivity}

\noindent The evaluation protocol (\cref{sec:suppl-metrics}) determines which disturbances are scored and how alerts are matched. We assess sensitivity to the monitoring cohort, repeated alerts and early matching.

\paragraph{Monitoring cohort.}
To test cohort sensitivity, we delay evaluation from one to two calendar years after the first S2 observation and exclude locations disturbed before the new start. We reuse the saved predictions and fold-specific alert filters (\cref{tab:suppl-metric-sensitivity}). Detection F1 increases for both models at both horizons. At two months, it rises by 2.4 percentage points for UniverSat S2 and by 1.9 for OlmoEarth S1. Attribution mF1 rises by 2.1 and 1.2 percentage points at two months, respectively.

\paragraph{Single-alert constraint.}
This variant tests whether repeated alerts advantage our models over baselines restricted to one alert per filter. We replace the one-year rest period with a limit of one alert per location, applied separately to each class filter and to the binary detection filter, so different class filters may still alert at the same location. Predicted probabilities, evaluation cohorts and matching rules stay fixed. \Cref{tab:suppl-metric-sensitivity} reports the original thresholds alongside thresholds refitted on each fold's training predictions using the original grid and two-month F1 objective.

With fixed thresholds, the single-alert constraint improves one-year detection precision at the cost of recall. UniverSat S2 precision rises from 84.4\% to 85.8\%, recall falls from 66.3\% to 56.7\%, and F1 falls from 74.3\% to 68.3\%. Its median lag falls from 13 to 8 days because the matched point-event set shrinks from 1319 to 1140. The retained events show no earlier detections. OlmoEarth S1 shows the same trade-off, with one-year F1 falling from 50.5\% to 46.1\%. Refitting leaves UniverSat S2's detection scores unchanged and improves OlmoEarth S1's one-year F1 by only 0.5 percentage points.

At one year, the single-alert constraint costs UniverSat S2 229 detection matches without adding any, including losses of 143 Salvage and 50 Biotic events. The lost matches include 163 second or later disturbances at a location and 66 first disturbances. In 142 cases, the retained alert matches an earlier event. In the other 87, it is a false positive before the lost event's matching window. Independent matching within each class loses 20 correct attributions. Of these, 17 follow an earlier false positive of the same class and 3 follow an earlier correct alert of that class. Thus, both correct alerts and false alarms can prevent later detections, and false alarms account for most attribution losses. Without refitting, single-alert UniverSat S2 still reaches 58.6\% detection F1 at two months, compared with 45.6\% for FORDEAD.

\paragraph{Early matching.}
To count early matches, we run the separate binary detection filter with saved thresholds and unaltered alerts, matching at the one-year horizon across \NDISTSCOREDPOINT point events. Biotic segments stay in the matching procedure but are omitted from lag statistics because their onset is gradual. Under the default rule, UniverSat S2 records 32 early matches among 1319 matched point events (2.4\%), and OlmoEarth S1 records 55 among 777 (7.1\%).

\usepgfplotslibrary{groupplots}
\usetikzlibrary{calc}
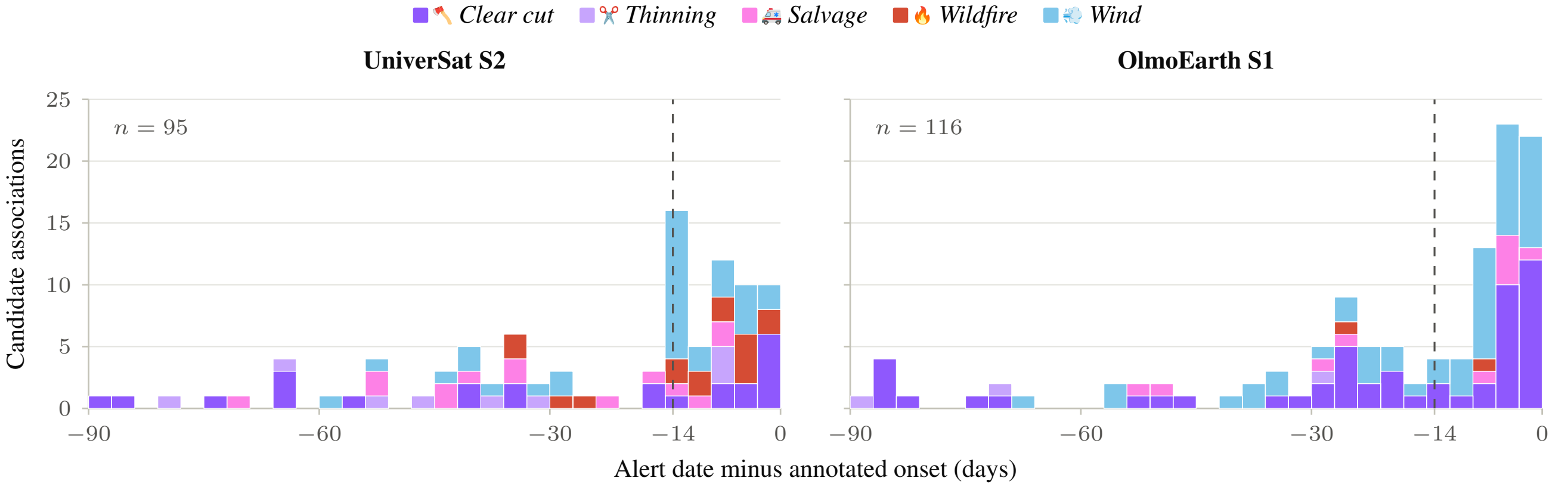
\begin{figure*}[t]
    \centering
    {\footnotesize
        \classtag{ClearCut}{Clear cut}\quad
        \classtag{Thinning}{Thinning}\quad
        \classtag{Salvage}{Salvage}\quad
        \classtag{Wildfire}{Wildfire}\quad
        \classtag{Wind}{Wind}\par}
    \smallskip
    \begin{tikzpicture}
        \pgfplotstableread[col sep=comma]{data/binary_early_matching_bins.csv}\earlybins
        \newcommand{\earlybars}[2]{%
            \pgfplotsforeachungrouped \disturbance in {ClearCut,Thinning,Salvage,Wildfire,Wind}{%
                \edef\earlyplot{\noexpand\addplot[
                    fill=cls\disturbance, draw=white, line width=0.25pt
                ] table[x=bin_center,y=#1\disturbance] {\noexpand\earlybins};}%
                \earlyplot
            }%
            \coordinate (early-#1-bottom) at (axis cs:-\WINDOWBRAW,0);
            \coordinate (early-#1-top) at (axis cs:-\WINDOWBRAW,25);
            \node[anchor=north west, font=\scriptsize, text=TInkTwo]
                at (rel axis cs:0.02,0.97) {$n = #2$};
        }
        \begin{groupplot}[
            group style={group size=2 by 1, horizontal sep=22pt, yticklabels at=edge left},
            scale only axis, width=(\textwidth-60pt)/2, height=1.35in,
            ybar stacked, /tikz/bar width=3,
            xmin=-90, xmax=0, ymin=0, ymax=25, enlargelimits=false,
            xtick={-90,-60,-30,-\WINDOWBRAW,0},
            ytick={0,5,...,25},
            axis lines=left, axis line style={draw=THair, line width=0.5pt, -},
            tick align=outside, major tick length=2pt,
            tick style={draw=THair, line width=0.5pt},
            ymajorgrids, grid style={draw=THair!45, line width=0.4pt},
            tick label style={font=\scriptsize, text=TInkTwo},
            title style={font=\footnotesize\bfseries, text=TInk},
            ylabel style={font=\footnotesize, text=TInk},
        ]
            \nextgroupplot[title={UniverSat S2}, ylabel={Candidate associations}]
                \earlybars{S2}{95}
            \nextgroupplot[title={OlmoEarth S1}]
                \earlybars{S1}{116}
        \end{groupplot}
        \foreach \sensor in {S2,S1}{%
            \draw[TInkTwo, dashed, line width=0.6pt]
                (early-\sensor-bottom) -- (early-\sensor-top);
        }
        \node[anchor=north, font=\footnotesize, text=TInk, inner sep=0pt]
            at ($(group c1r1.south west)!0.5!(group c2r1.south east)+(0,-16pt)$)
            {Alert date minus annotated onset (days)};
    \end{tikzpicture}
    \caption{\textbf{Early binary alert timing.} Fixed UniverSat S2 and OlmoEarth S1 filters, pooled over \NFOLDS held-out folds at the one-year horizon. Each point event contributes its earliest matched alert; Biotic remains in matching but has no lag. Bins are three days wide. The dashed boundary marks onset minus \WINDOWB.}
    \label{fig:suppl-binary-early-matching}
\end{figure*}

To show which earlier alerts the default rule excludes, a second matching pass opens each point-event window 90 days before onset, keeping its end and all Biotic windows unchanged. This produces 95 early candidate associations for UniverSat S2 and 116 for OlmoEarth S1. Of these, 47 and 52 precede onset by more than \WINDOWB; another 16 and 9 lie within \WINDOWB but precede the last cloud-free S2 observation. These counts describe the timing of candidate associations, not verified early detections or changes in F1. \Cref{fig:suppl-binary-early-matching} shows signed lags for the wider-window candidates by annotated disturbance class. Wind and Clear cut account for 50 of the 55 early S1 matches, whereas the 32 early S2 matches span all five point-event classes, including 8 Wildfire events.

\subsection{Computational Cost of S2 Mapping}
\label{sec:suppl-compute}

\noindent This subsection estimates the computational and data-transfer costs of updating a European forest disturbance map. The comparison covers recurrent and interval-based models, including the recurrent states that enable reuse of past computation. 

\paragraph{Benchmark setup.}
We extrapolate the cost of one UniverSat S2 map update to 160 million hectares of European forest. The RNN encodes the query and its nearest valid prior-year image and advances each from its stored predecessor state. Each interval model encodes 11 images, the rounded dataset average, including five clear observations per window and the query. On one A100 80\,GB, we time encoding, prediction and alert filtering using $128\times128$ inputs and $64\times64$ output images at 10\,m (50\% overlap). A spatial batch of 64 gives the fastest updates for all three models. Recurrent and filter states are resident during timing. We exclude raster I/O and imagery and state transfers, and assume that overlapping windows reuse pixels and require only one read per image date.

\paragraph{Results.}
One full European forest update costs an estimated 55 GPU-hours for the RNN, or 2.3 days on one A100, and 304--308 GPU-hours for the interval models (\cref{tab:suppl-mapping-cost}). The roughly $5.5\times$ speedup comes mainly from encoding two images per RNN update versus 11 for each interval model. All three require about 1.8\,MB/s of decoded S2 reads for native resolution bands or 7.7\,MB/s for aligned float32 inputs. By retaining predecessor states, the RNN trades GPU time for storage and read bandwidth. At the measured throughput, reading and writing two 256-channel FP16 states per 10\,m pixel requires 82.3\,MB/s per GPU in each direction. One FP16 state per pixel takes 8.2\,TB across European forests, so two snapshots take 16.4\,TB before compression.

\begin{table}[t]
    \centering
    \caption{\textbf{UniverSat S2 update cost.} Timings on one A100 80\,GB are scaled to GPU-hours for 160 million hectares. We report S2 bandwidth per GPU for raw uint16 bands at native resolution and float32 shards aligned at 10\,m. Hidden-state bandwidth gives estimated FP16 reads and writes. The FP16 hidden-state rate applies to each direction.}
    \label{tab:suppl-mapping-cost}
    \tablesetup
    \setlength{\tabcolsep}{3.5pt}
    \begin{tabularx}{\columnwidth}{@{}Xrrrrr@{}}
        \toprule
        & \chdr{Images} & \chdr{GPU-h} & \multicolumn{2}{c}{\hdr{S2 read, MB/s}} & \chdr{State} \\
        \cmidrule(lr){4-5}
        \hdr{Aggregator} & \cuhdr{/ update} & \cuhdr{/ pass} & \cuhdr{native} & \cuhdr{aligned} & \cuhdr{MB/s} \\
        \midrule
        RNN (GRU) & 2 & 55.3 & 1.79 & 7.72 & 82.3 \\
        \ZEBRAROW Moment-based & 11 & 303.5 & 1.79 & 7.73 & -- \\
        Cross-attention & 11 & 307.8 & 1.77 & 7.63 & -- \\
        \bottomrule
    \end{tabularx}
\end{table}

\section{Limitations \& Perspectives}
\label{sec:suppl-limitations}

\noindent We discuss the limitations of \BENCHMARK and the research directions they open. We first consider the data and their annotations, then the models, and finally their deployment for operational monitoring.

\subsection{Data and Annotations}

\paragraph{Low-data regime.} Expert interpretation is costly, so \BENCHMARK holds \NDIST disturbances, and its smallest classes, Thinning and Biotic, hold only \NDISTTHINNING and \NDISTBIOTIC. Per-class scores therefore rest on few events, and some on few sites: about two thirds of Wildfire disturbances come from a single fire. Differences between models can also be small. The three UniverSat S2 aggregators span 1.1 points of one-year detection F1 (\cref{tab:suppl-main-results}), close to the standard deviation of 1.4 points that the main paper's ablation measures across 10 training seeds on a single fold. Confidence intervals, obtained for instance by resampling the location groups of our folds, could make such comparisons more reliable. 
Nevertheless, this low-data regime is also what makes \BENCHMARK suited to evaluating pretrained representations: for two-month detection, frozen UniverSat features match a model trained from scratch on raw bands with 3.6 times fewer training locations (\cref{fig:suppl-low-data}). 
Self-supervised pretraining on unlabeled forest imagery would be another interesting direction to explore for learning expressive representations for our task.

\paragraph{Geographic coverage.} Our locations follow the \DISFOR sampling campaigns, which concentrate each class in a few regions (\cref{fig:suppl-spatial-distribution}). Most Biotic and Salvage disturbances lie in Germany and Czechia, and most Clear cut and Thinning disturbances in Sweden and Finland. We expect models trained on \BENCHMARK to transfer less well to forests that strongly differ from those we sample, for example in mountainous terrain or outside Europe, but we have not measured this. Extending the dataset with regional experts would be an interesting direction.

\paragraph{Single-pixel supervision.} Each annotation labels a single pixel, so our models receive no spatial supervision. The pretrained encoders see the patch around each location, but the extent and shape of a disturbance never enter the loss. We hypothesize that these spatial patterns, such as the regular outline of a clear cut, would help both detection and attribution. Delineating the disturbed area around each annotation on a single post-event image would densify the labels at moderate cost for expert interpreters.

\paragraph{Annotation noise.} Our annotation dates remain uncertain: interpreters dated each disturbance on the first cloud-free S2 image on which they were confident of the change (\cref{sec:suppl-annotations}). Our re-annotation moved \NDISTEARLIER dates earlier, but the true onset can still precede the annotated date, especially under persistent clouds. Under our default matching rule, OlmoEarth S1 issues 55 early matches, alerts that precede the annotated onset, and 50 of them concern Wind or Clear cut disturbances (\cref{sec:suppl-sensitivity}). Some disturbances may also remain unannotated, so a correct alert there counts as a false alarm. These errors make the labels noisy targets for training and evaluation alike. Since S1 observes through clouds, we hope it could help interpreters narrow the interval in which a disturbance occurred.

\paragraph{Disturbance classes.} Our \NCLASSES classes do not cover every possible disturbance agent. We could not use the too-few drought, flood, and generic disturbance annotations from \DISFOR , so scoring stops at the first such annotation at \NSITESSTOPPED locations (\cref{sec:suppl-label-codes}). 
Rarer agents, such as avalanches or landslides, are not represented in our data. Besides, agents that cause a similar gradual decline are also hard to separate: we merge bark beetle, gypsy moth and unspecified biotic decline into Biotic, and drought is consistently linked to excess forest mortality across Europe~\cite{senf2020excess}. We expect the gradual decline caused by drought to be hard to tell from biotic damage in imagery alone.
Further more, our per-class results show where modeling effort is most needed. Thinning has the lowest attribution F1 for each of the four models in \cref{tab:suppl-attribution-lag}, and both models in \cref{fig:suppl-attribution-confusion} label some Wind and Biotic disturbances as Salvage, the logging that often follows them.

\subsection{Models}

\paragraph{Multimodal fusion.} Adding S1 streams to S2 yields no consistent improvement across encoders and aggregators (\cref{tab:suppl-main-results}), although S1 should in theory allow earlier detection because it is not affected by clouds. We hypothesize that the pretrained encoders map S1 and S2 images to separate regions of their feature space. In a stream that alternates between the two sensors, the change between consecutive features would then reflect the sensor switch more than the forest. Comparing the distance between S1 and S2 features of the same location and date with the change caused by a disturbance would test this hypothesis. Encoders or fusion schemes that align the two modalities are an open research direction.

\paragraph{Other inputs.} Further inputs could also help. HLS, which we use only for the DIST-HLS baseline (\cref{sec:suppl-baselines}), would add optical revisits, and the Landsat archive would extend the history of each location. Weather, soil and topographic rasters could inform attribution, for instance between drought stress and biotic decline.

\paragraph{Clouds, shadows and snow.} Our current pipeline delegates clouds, shadows and snow masking to Sen2Cor~\cite{main2017sen2cor}. Its scene classification layer decides which S2 images keep their bands (\cref{sec:suppl-observations}), and our models receive no mask as input. An image that passes this filter can still be cloudy at the annotated pixel, and Sen2Cor errors propagate to the models. We did not compare Sen2Cor with other cloud masks. Ideally, an operational forest disturbance model would learn end to end to use, ignore, or segment each observation of the stream, including snowy and cloudy images (\cref{fig:reannotation}).

\subsection{Deployment}

\paragraph{Forest mask.} Forest disturbance monitoring systems are typically not deployed at every location of the landmass.
Instead, these models only track changes within a pre-defined forest mask, and this choice sets where and what the system can detect.
Some of our figures use a broad union of tree cover layers (\cref{sec:suppl-forest-mask}), which defines treed areas rather than forest land use, but this design may not necessarily be in line with the needs of downstream users.
An operational forest mask should also stay up to date with the disturbances it monitors.

\paragraph{From benchmark scores to maps.} Our scores compare methods at annotated locations and do not estimate map accuracy, which requires a probability sample~\cite{olofsson2014good} and spatially representative validation~\cite{senf2026aeuropean}. Our sampling also over-represents disturbed forest: the \DISFOR campaigns targeted known or predicted disturbances~\cite{viehweger2026disfor}, so \NSITESDIST of our \NSITES locations (\PCTSITESDIST) contain one. Models may therefore be miscalibrated where disturbances are rarer, and the same false-alarm rate would give a lower precision there. Deployment also involves choices that our protocol fixes. We tune the methods for two-month detection F1, whereas forest services may prefer fewer false alarms or fewer missed disturbances, and a map needs a minimum mapping unit. These choices call for close work with forest experts and end users.

\paragraph{Operational deployment.} Operational monitoring adds constraints on computation, storage and data transfer. We chose a recurrent model for this reason: each new observation updates a compact state at constant cost. One update of a European forest map costs an estimated 55 GPU-hours with our RNN, against 304 to 308 for the interval-based models, but storing one state per 10\,m pixel of European forest takes 8.2\,TB (\cref{sec:suppl-compute}). An operational system would also need to ingest new images as they are acquired and deliver alerts to forest services. We release precise geolocations to support these extensions.

\clearpage

\end{document}